\documentclass[review]{elsarticle}
\usepackage{lineno,hyperref}
\hypersetup{hidelinks}
\modulolinenumbers[5]

\journal{Stochastics and Dynamics}

\usepackage{amsmath}
\usepackage{booktabs}
\usepackage{siunitx}
\usepackage{amsthm}
\usepackage{dsfont}
\usepackage{amssymb}
\usepackage{graphicx,color}
\usepackage{extarrows}
\usepackage{mathrsfs}
\usepackage{multirow}
\usepackage[justification=raggedright]{caption}
\usepackage{threeparttable}
\usepackage[misc]{ifsym}
\usepackage{array}
\usepackage{subfig}
\usepackage{setspace}
\usepackage{bm}
\usepackage{float}
\usepackage{needspace}
\usepackage{placeins}
\usepackage{CJKutf8}

\newcommand{\trajectorypanellabel}[1]{%
	\rule[-3pt]{0pt}{15pt}\smash{\raisebox{-3bp}{%
			\includegraphics[page=\number\numexpr`#1-`a+1\relax]{figure-labels.pdf}}}%
	\par\nobreak\vspace{1pt}%
}
\newcommand{\trajectorypanel}[4][]{%
	\begin{minipage}[t]{#2\linewidth}%
		\vspace{0pt}\raggedright
		\trajectorypanellabel{#3}%
		\centering\includegraphics[width=\linewidth,#1]{#4}%
	\end{minipage}%
}
\newcommand{\errorpanels}[3]{%
	\includegraphics[width=\linewidth]{#1_legend.png}\par
	\nointerlineskip
	\noindent\makebox[\linewidth][l]{%
		\makebox[0.047619\linewidth][c]{%
			\rotatebox[origin=c]{90}{\includegraphics[page=#3]{figure-labels.pdf}}}%
		\begin{minipage}[c]{0.952381\linewidth}%
			\setlength{\parskip}{0pt}%
			\noindent
			\includegraphics[width=0.25\linewidth]{#1_a.png}%
			\includegraphics[width=0.25\linewidth]{#1_b.png}%
			\includegraphics[width=0.25\linewidth]{#1_c.png}%
			\includegraphics[width=0.25\linewidth]{#1_d.png}\par
			\nointerlineskip
			\noindent
			\includegraphics[width=0.25\linewidth]{#1_e.png}%
			\includegraphics[width=0.25\linewidth]{#1_f.png}%
			\includegraphics[width=0.25\linewidth]{#1_g.png}\par
		\end{minipage}%
	}\par
	\vspace{1mm}%
	\includegraphics[page=#2]{figure-labels.pdf}\par%
}

\newtheorem{assumption}{Assumption}[section]
\newtheorem{theorem}{Theorem}[section]
\newtheorem{lemma}[theorem]{Lemma}

\newtheorem{corollary}{Corollary}
\newtheorem{definition}{Definition}[section]

\newtheorem{remark}{Remark}

\makeatletter
\@addtoreset{equation}{section}
\makeatother

\renewcommand{\arraystretch}{0.7}

\begin{document}
	\begin{frontmatter}
		\title{\bf Discovering Hidden Dynamics and Reconstructing Continuous-time Evolution of Black-box Systems from Endpoint-only Observations}
		
		\author[addr1]{Jiaqi Li}
		
		\author[addr1]{Yuhe Bai}
		
		\author[addr1]{Xiangjun Wang}
		
		\author[addr2]{Zhikun Zhang\corref{mycorrespondingauthor}}
		\cortext[mycorrespondingauthor]{Corresponding author}
		\ead{zhikunzhang@nwpu.edu.cn}
		
		\address[addr1]{School of Mathematics and Statistics,\\ Huazhong University of Science and Technology, Wuhan, 430074, China}
		
		\address[addr2]{School of Mathematics and Statistics,\\ Northwestern Polytechnical University, Xi'an, 710072, China}
		
		\begin{abstract}
			
			When observations of a black-box system consist only of initial and terminal state pairs collected under different initial conditions over a fixed interval, fitting the endpoints generally does not uniquely determine the intervening continuous-time dynamics. We propose a continuous-time surrogate modeling method using these pairs. Given an initial state and a query time, the surrogate directly predicts the corresponding system state. To constrain the unobserved evolution, we combine numerical integration with sparse regression to identify a sparse ordinary differential equation model using a prescribed library of candidate functions. With the selected equation structure fixed, we jointly estimate the equation coefficients and surrogate parameters using endpoint data and equation residuals. We then hold the identified equations and their coefficients fixed and use equation residuals at additional unlabeled collocation points in extended domains to constrain surrogate training. This enables separate extrapolation in initial conditions and time without additional terminal observations. The method recovered the governing equation structure in all seven benchmark problems with analytical solutions, and joint estimation reduced coefficient errors in six cases. The surrogate reconstructed continuous trajectories over the observation interval and, with additional collocation points, extrapolated accurately within the tested extensions of the initial-condition and time domains. Under low levels of additive or multiplicative noise in the terminal observations, the surrogate maintained accurate trajectory reconstruction without updating the identified dynamics. In five nonlinear examples, including the Lorenz system and the circular restricted three-body problem, the surrogate reconstructed trajectories over the observation interval for previously unseen initial conditions.
			
		\end{abstract}
		
		\begin{keyword}
			Dynamical systems \sep
			Scarce observations \sep
			Machine learning \sep
			System identification \sep
			Surrogate modeling \sep
			Trajectory reconstruction
		\end{keyword}
		
	\end{frontmatter}
	
	\section{Introduction}\label{sec1}
	Models of dynamical systems are often built from measurements collected under a limited set of experimental conditions \cite{ljung2010perspectives,schoukens2019nonlinear,duan2025causal}. Such models support prediction, mechanistic analysis, and control in areas including fluid mechanics and engineering \cite{brunton2020machine,lagemann2026hydrogym}. When governing equations are unknown or incomplete, black-box modeling provides a practical approach to predicting system behavior, while scientific machine learning integrates measurements with model structure and domain knowledge to infer the underlying dynamics \cite{karniadakis2021physics,willard2022integrating,wang2023scientific}. However, even when black-box predictors reproduce observed outputs accurately, the underlying dynamical mechanisms can remain difficult to interpret \cite{rudin2019stop}. This challenge becomes more pronounced when observations are limited to initial and terminal states over a prescribed time interval, leaving the intermediate continuous-time evolution unobserved.
	
	A common approach to black-box modeling is to train a surrogate to predict observed outputs from inputs. Residual networks can approximate evolution maps from sampled states \cite{qin2019data}, and neural operators such as DeepONet learn solution maps between function spaces \cite{lu2021learning,kovachki2023neural}. In the endpoint setting, a surrogate trained directly on state pairs learns a map from initial to terminal states at the prescribed duration. However, accurate endpoint predictions do not necessarily determine the intermediate trajectories or reveal the underlying governing equations. Explicit functional expressions can provide insight into these relationships, and symbolic regression offers one approach to discovering them from data \cite{schmidt2009distilling,cranmer2020discovering}.
	
	To describe the underlying state evolution in continuous time, ordinary differential equations (ODEs) specify the instantaneous rate of change through a vector field \cite{brunton2022data,strogatz2024nonlinear}. When the observed variables form a complete finite-dimensional state and the dynamics are deterministic, this vector field governs how the system evolves from a given initial condition. Neural ODEs parameterize the vector field with a neural network \cite{chen2018neural}, while Koopman-based identification describes the evolution of observables through a linear operator \cite{mauroy2019koopman,brunton2022modern}. However, identifying the underlying dynamics from limited observations remains challenging, particularly when only endpoint states are available.
	
	Recovering an explicit vector field from endpoint observations is an inverse problem whose identifiability depends on the available data and the assumed model class \cite{stuart2010inverse,arridge2019solving}. Different continuous-time dynamics can generate the same sampled evolution map, a phenomenon known as system aliasing in linear and certain nonlinear settings \cite{yue2020system,zeng2024sampling}. In the endpoint setting, observations from multiple initial states provide constraints on a common vector field, while a prescribed function library and a sparsity assumption narrow the set of candidate equations.
	
	Sparse identification of nonlinear dynamics (SINDy) seeks a governing equation with a small number of active terms drawn from a candidate function library \cite{brunton2016discovering}. Extensions have addressed the discovery of state coordinates, partial differential equations, and implicit dynamics \cite{rudy2017data,champion2019data,kaheman2020sindy}, as well as identification from limited and noisy data \cite{fasel2022ensemble}. The original formulation regresses state derivatives against candidate functions. Integral and weak formulations reduce the need for pointwise derivatives by integrating along observed trajectories \cite{schaeffer2017sparse,messenger2021weak}. When the intermediate states are unobserved, numerical integration can instead be used to produce state transitions from candidate dynamics. Neural networks and other time-stepping approaches use numerical integration constraints to learn dynamics from discrete observations \cite{rudy2019deep,de2024physics,fabiani2023parsimonious}. In sparse identification, the Runge--Kutta approach of Goyal and Benner uses a numerical step to relate an observed state to its successor while selecting terms from the candidate library \cite{goyal2022discovery}. This formulation connects the measured state transitions to the choice of governing terms.
	
	An ordinary differential equation (ODE) can constrain the trajectory between observation times and thereby link trajectory reconstruction to parameter estimation. Generalized smoothing estimates ODE parameters by fitting a continuous trajectory to observations and penalizing its mismatch with the differential equation \cite{ramsay2007parameter}. Joint estimation of states and dynamics has also been studied through sparse estimation with unknown initial conditions and through variational inference for systems with unknown equation terms \cite{wei2022sparse,course2023state}. Neural trial solutions and physics-informed neural networks (PINNs) provide differentiable trajectory representations for evaluating equation residuals at interior points \cite{lagaris1998artificial,raissi2019physics,cuomo2022scientific}. Deep Hidden Physics Models learn solution and dynamics representations together \cite{raissi2018deep}, and DeepMoD and PINN-SR combine continuous solution representations with sparse equation discovery \cite{both2021deepmod,chen2021physics}.
	Equation constraints can also help reveal changes that are not directly observed. For example, Zhang et al. combined PINNs with change-point analysis to infer hidden changes in systems governed by partial differential equations with spatiotemporally varying coefficients \cite{zhang2026data,zhang2026inverse}.
	Optimization can be sensitive to imbalances between the data and residual gradients and to the differential operator in the residual \cite{wang2021understanding,krishnapriyan2021characterizing}. With a governing equation specified, residuals can also supervise learning at unlabeled collocation points. Physics-informed DeepONets use this principle to approximate families of solutions across inputs \cite{wang2021learning}.
	
	Despite these advances, endpoint-only observations present a fundamental challenge: the available data constrain the finite-time evolution map but provide no direct information about the intermediate states or their time derivatives. Recovering the governing equations and reconstructing the unobserved continuous-time evolution are therefore closely related tasks. The challenge is to identify an interpretable dynamical model from endpoint pairs while ensuring that the reconstructed evolution is consistent with both the observed endpoints and the identified equations. A further question is whether the recovered dynamics can support predictions for unseen initial conditions and beyond the observation interval without additional observations.
	
	For black-box systems with only paired initial and terminal state observations and unobserved internal evolution, this work proposes a continuous-time surrogate modeling framework that combines sparse dynamical identification with ODE-constrained learning. The framework selects the equation structure through sparse identification and then jointly estimates the parameters and continuous trajectories using endpoint data and ODE residuals, with the selected structure held fixed. We further investigate continuous trajectory reconstruction over extended initial-state and time domains by introducing unlabeled collocation points in these regions, while keeping the identified dynamics fixed and using no additional endpoint observations.
	
	The remainder of this paper is organized as follows. Section~\ref{sec2} introduces the proposed endpoint-driven modeling framework. Section~\ref{sec3} evaluates equation structure recovery, parameter estimation, and reconstruction of unobserved trajectories using test problems with analytical solutions. Section~\ref{sec4} examines the surrogate model's ability to reconstruct continuous trajectories over extended initial-state and time domains. Section~\ref{sec5} assesses the model's robustness to noisy data with the identified dynamics held fixed. Section~\ref{sec6} demonstrates trajectory reconstruction for representative nonlinear systems with prescribed governing equations and parameters. Finally, Section~\ref{sec7} summarizes the main findings, discusses the limitations of the proposed framework, and outlines directions for future work.
	
	\section{Methodology}\label{sec2}
\begin{figure}[t]
		\centering
		\includegraphics[width=\linewidth]{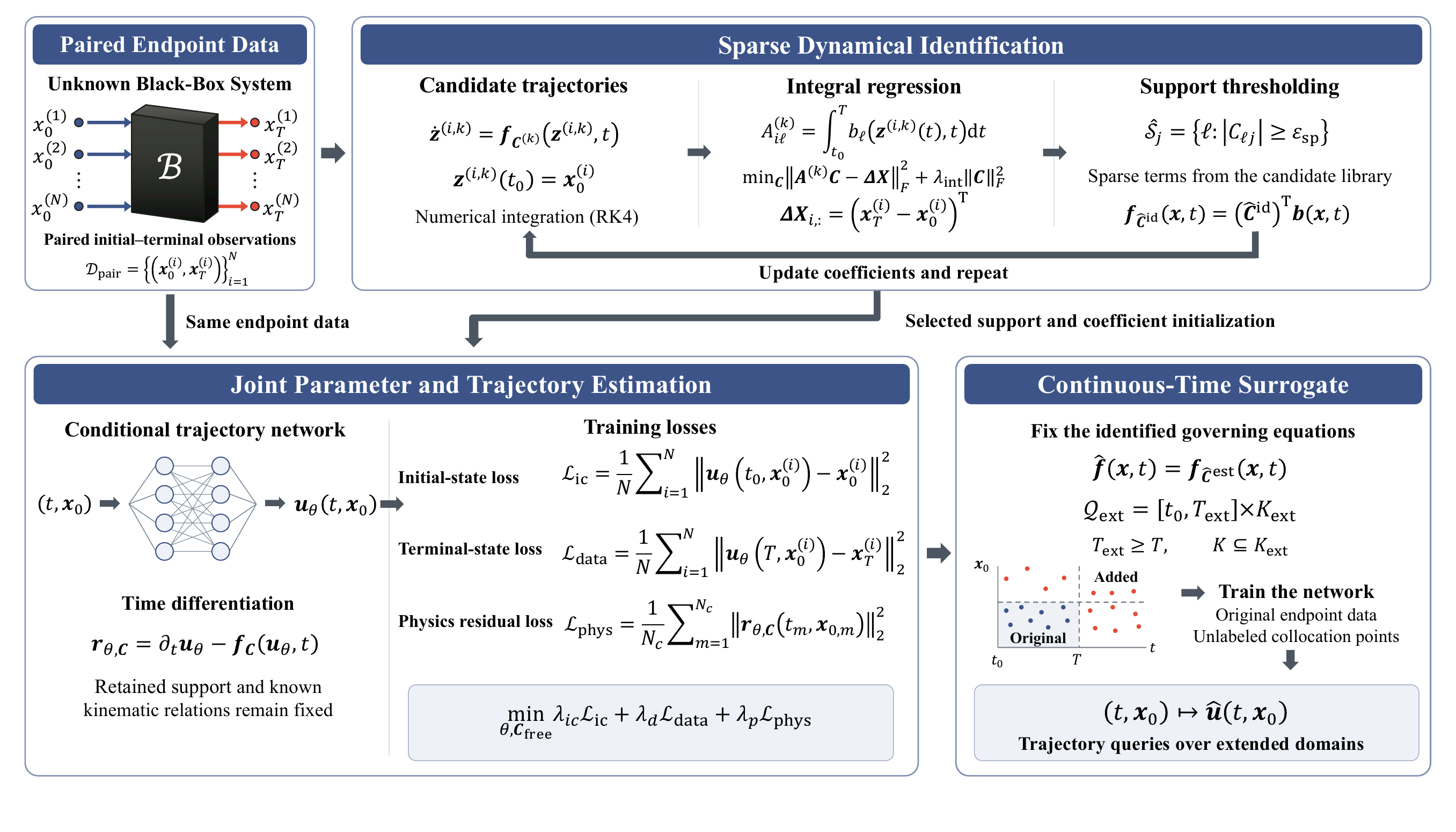}
		\caption{Modeling framework for sparse dynamical identification, joint parameter and trajectory estimation, and continuous-time surrogate construction.}
		\label{fig:framework}
	\end{figure}

	This study proposes a framework for reconstructing black-box dynamics and developing continuous-time surrogate models from paired observations of initial and terminal states (Figure~\ref{fig:framework}). Section~\ref{sec2.1} uses ODEs to model the continuous evolution of black-box systems observed only through paired initial and terminal states. Section~\ref{sec2.2} selects governing equation terms from a candidate function library and obtains preliminary coefficient estimates. Section~\ref{sec2.3} jointly estimates coefficients and continuous trajectories with the selected terms held fixed. Section~\ref{sec2.4} trains a continuous-time surrogate over extended initial-state and time domains with the identified dynamics held fixed. Section~\ref{sec2.5} establishes the network's ability to uniformly approximate the solution map of the identified ODE and derives a bound on the discrepancy between the surrogate and true trajectories.
	
	\subsection{Black-box dynamical modeling}\label{sec2.1}
	Consider a black-box system that returns an output for a given input, while its internal evolution remains unobserved. Over a fixed observation interval $[t_0,T]$, with $T>t_0$, let $\mathcal B:K\to\mathbb R^d$ denote its endpoint response, where $K\subset\mathbb R^d$ is a compact set of initial states. The observed data are
	\begin{equation}\label{eq:method_pairs}
		\mathcal D_{\mathrm{pair}}
		=\left\{\left(\mathbf x_0^{(i)},\mathbf x_T^{(i)}\right)\right\}_{i=1}^{N},
		\qquad
		\mathbf x_T^{(i)}=\mathcal B\!\left(\mathbf x_0^{(i)}\right),
		\qquad \mathbf x_0^{(i)}\in K,
	\end{equation}
	with no observations between the endpoints.
	
	To describe the unobserved evolution of the black box, we assume that the observed variables constitute the complete state of a deterministic system and model their shared dynamics by
	\begin{equation}\label{eq:method_ode}
		\displaystyle \frac{\mathrm{d}}{\mathrm{d}t}\mathbf x(t)=\mathbf f(\mathbf x(t),t),
		\qquad \mathbf x(t_0)=\mathbf x_0.
	\end{equation}
	The vector field $\mathbf f$ is continuous and locally Lipschitz in the state, uniformly in time, on the domain of interest. For each $\mathbf x_0\in K$, we assume that the unique solution $\mathbf x(t;\mathbf x_0)$ of the initial-value problem exists throughout $[t_0,T]$. The observed pairs impose the constraints
	\begin{equation}\label{eq:method_endpoint_constraints}
		\mathbf x\!\left(T;\:\mathbf x_0^{(i)}\right)=\mathbf x_T^{(i)},
		\qquad i=1,\ldots,N.
	\end{equation}
	Higher-order systems are written in first-order form by state augmentation. Their endpoint observations are assumed to include all components of the augmented state.
	
	\subsection{Sparse dynamical identification}\label{sec2.2}
	
	Since only endpoint observations are available, the intermediate trajectories remain unknown. We therefore alternate candidate trajectory generation, coefficient updates, and thresholding to identify a sparse dynamical structure from the endpoint observations.
	
	Following the sparse-library representation of SINDy~\cite{brunton2016discovering}, we define
	\begin{equation}\label{eq:method_library}
		\mathbf b(\mathbf x,t)=\bigl(b_1(\mathbf x,t),\ldots,b_p(\mathbf x,t)\bigr)^\top,
		\qquad
		\mathbf f_{\mathbf C}(\mathbf x,t)=\mathbf C^\top\mathbf b(\mathbf x,t),
		\qquad \mathbf C\in\mathbb R^{p\times d},
	\end{equation}
	where $p$ is the number of candidate functions, each continuously differentiable on the domain of use. Let $S_j^{(0)}$ be the index set of allowed terms for component $j$, and let $\Delta\mathbf X\in\mathbb R^{N\times d}$ have $i$th row $(\mathbf x_T^{(i)}-\mathbf x_0^{(i)})^\top$. We use endpoint-quadrature initialization or, for selected homogeneous
	linear benchmarks, matrix-logarithm initialization. For endpoint
	quadrature, applying the trapezoidal rule to the observed endpoints gives
	\begin{equation}
		A_{i\ell}^{\mathrm{trap}}
		= \frac{T-t_0}{2}
		\left[b_\ell(\mathbf x_0^{(i)},t_0)
		+ b_\ell(\mathbf x_T^{(i)},T)\right].
	\end{equation}
	For matrix-logarithm initialization, let $\mathbf X_0$ and $\mathbf X_T$
	contain the observed initial and terminal states as rows, respectively. We estimate the endpoint map $\widehat{\mathbf M}$ by minimizing $\|\mathbf X_0\mathbf M-\mathbf X_T\|_F^2$ over $\mathbf M\in\mathbb R^{d\times d}$ and compute
	\begin{equation}
		\mathbf G_0 =
		\frac{\operatorname{Re}\!\left[\log(\widehat{\mathbf M})\right]}{T-t_0}.
	\end{equation}
	For endpoint quadrature, we obtain $\mathbf C^{(0)}$ by solving
	Eq.~\eqref{eq:method_integral_regression} with $\mathbf A^{(k)}$
	replaced by $\mathbf A^{\mathrm{trap}}$. For matrix-logarithm
	initialization, we assign the rows of $\mathbf G_0$ to the corresponding
	linear library terms in $\mathbf C^{(0)}$ and set all other coefficients
	to zero. In both cases, we enforce $C_{\ell j}^{(0)}=0$ for $\ell\notin S_j^{(0)}$.
	
	At iteration $k$, the current dynamics generate paths
	\begin{equation}\label{eq:method_paths}
		\dot{\mathbf z}^{(i,k)}(t)
		=\mathbf f_{\mathbf C^{(k)}}\!\left(\mathbf z^{(i,k)}(t),t\right),
		\qquad \mathbf z^{(i,k)}(t_0)=\mathbf x_0^{(i)}.
	\end{equation}
	The paths are computed by fourth-order Runge--Kutta (RK4), and numerical quadrature evaluates the library integrals
	\begin{equation}\label{eq:method_integral_matrix}
		A_{i\ell}^{(k)}
		=\int_{t_0}^{T}b_\ell\!\left(\mathbf z^{(i,k)}(t),t\right)\,\mathrm dt.
	\end{equation}
	
	Holding the paths fixed, we update the coefficients by
	\begin{equation}\label{eq:method_integral_regression}
		\widetilde{\mathbf C}^{(k+1)}
		=\underset{C_{\ell j}=0\;(\ell\notin S_j^{(k)})}{\operatorname{arg\,min}}
		\left\{
		\left\|\mathbf A^{(k)}\mathbf C-\Delta\mathbf X\right\|_F^2
		+\lambda_{\mathrm{int}}\|\mathbf C\|_F^2
		\right\},
		\qquad \lambda_{\mathrm{int}}\geq 0,
	\end{equation}
	and retain the terms
	\begin{equation}\label{eq:method_threshold}
		S_j^{(k+1)}
		=\left\{\ell\in S_j^{(k)}:
		\left|\widetilde C_{\ell j}^{(k+1)}\right|\geq\varepsilon_{\mathrm{sp}}\right\},
		\qquad \varepsilon_{\mathrm{sp}}>0.
	\end{equation}
	Setting the removed coefficients to zero gives $\mathbf C^{(k+1)}$ for the next trajectory update. Repeating these steps for a prescribed number of iterations yields the selected supports $\widehat S_j$ and preliminary coefficients $\widehat{\mathbf C}^{\mathrm{id}}$.
	
	\subsection{Joint parameter and trajectory estimation}\label{sec2.3}
	
	With the candidate structure selected, we use the same endpoint observations to jointly refine the coefficients and the trajectory network $\mathbf u_\theta(t,\mathbf x_0)$ under the ODE constraints. Initial conditions may be imposed through a loss term or enforced exactly by the output transformation~\cite{lagaris1998artificial}
	\begin{equation}\label{eq:method_hard_ic}
		\mathbf u_\theta(t,\mathbf x_0)
		=\mathbf x_0+(t-t_0)\mathbf n_\theta(t,\mathbf x_0),
	\end{equation}
	where $\mathbf n_\theta$ is a smooth neural network parameterized by $\theta$. This hard initial-condition representation satisfies $\mathbf u_\theta(t_0,\mathbf x_0)=\mathbf x_0$ for every initial state. Sections~\ref{sec3}--\ref{sec5} use this representation, whereas Section~\ref{sec6} uses soft initial-condition constraints. For homogeneous linear systems, we may use $\mathbf n_\theta(t,\mathbf x_0)=\mathbf M_\theta(t)\mathbf x_0$, with a matrix-valued network $\mathbf M_\theta$.
	
	During joint estimation, the selected supports remain fixed, known kinematic coefficients take their prescribed values, and the remaining selected coefficients are initialized from $\widehat{\mathbf C}^{\mathrm{id}}$. Define the ODE residual as
	\begin{equation}\label{eq:method_residual}
		\mathbf r_{\theta,\mathbf C}(t,\mathbf x_0)
		=\partial_t\mathbf u_\theta(t,\mathbf x_0)
		-\mathbf f_{\mathbf C}\!\left(\mathbf u_\theta(t,\mathbf x_0),t\right).
	\end{equation}
	On $Q=[t_0,T]\times K$, let $\mathcal P=\{(t_m,\mathbf x_{0,m})\}_{m=1}^{N_c}\subset Q$ be a set of collocation inputs. Following the physics-informed formulation~\cite{raissi2019physics}, define
	\begin{equation}\label{eq:method_losses}
		\begin{aligned}
			\mathcal L_{\mathrm{ic}}(\theta)
			&=\frac1N\sum_{i=1}^{N}
			\left\|\mathbf u_\theta\!\left(t_0,\mathbf x_0^{(i)}\right)
			-\mathbf x_0^{(i)}\right\|_2^2,\\
			\mathcal L_{\mathrm{data}}(\theta)
			&=\frac1N\sum_{i=1}^{N}
			\left\|\mathbf u_\theta\!\left(T,\mathbf x_0^{(i)}\right)
			-\mathbf x_T^{(i)}\right\|_2^2,\\
			\mathcal L_{\mathrm{phys}}(\theta,\mathbf C;\mathcal P)
			&=\frac1{N_c}\sum_{m=1}^{N_c}
			\left\|\mathbf r_{\theta,\mathbf C}(t_m,\mathbf x_{0,m})\right\|_2^2.
		\end{aligned}
	\end{equation}
	The three terms penalize initial-state mismatch, terminal-state mismatch, and ODE residuals, respectively. Under the hard representation~\eqref{eq:method_hard_ic}, $\mathcal L_{\mathrm{ic}}\equiv0$. The general joint estimation problem is
	\begin{equation}\label{eq:method_joint_objective}
		\min_{\theta,\mathbf C_{\mathrm{free}}}
		\lambda_{\mathrm{ic}}\mathcal L_{\mathrm{ic}}(\theta)
		+\lambda_d\mathcal L_{\mathrm{data}}(\theta)
		+\lambda_p\mathcal L_{\mathrm{phys}}(\theta,\mathbf C;\mathcal P),
		\qquad \lambda_{\mathrm{ic}},\lambda_d,\lambda_p>0,
	\end{equation}
	where $\mathbf C_{\mathrm{free}}$ contains the unknown coefficients on the selected supports, $\lambda_{\mathrm{ic}}$, $\lambda_d$, and $\lambda_p$ are the positive weights assigned to the initial-condition, endpoint-data, and physics-residual losses, respectively. The resulting estimate $\widehat{\mathbf C}^{\mathrm{est}}$ defines the identified vector field
	\begin{equation}\label{eq:method_identified_field}
		\widehat{\mathbf f}(\mathbf x,t)
		=\bigl(\widehat{\mathbf C}^{\mathrm{est}}\bigr)^\top\mathbf b(\mathbf x,t).
	\end{equation}
	
	\subsection{Continuous-time surrogate construction}\label{sec2.4}
	
	We use the identified ODE as a fixed constraint to train the trajectory network over an extended range of initial states or times.
	With $\widehat{\mathbf C}^{\mathrm{est}}$ fixed, define
	\begin{equation}\label{eq:method_extended_domain}
		Q_{\mathrm{ext}}=[t_0,T_{\mathrm{ext}}]\times K_{\mathrm{ext}},
		\qquad T_{\mathrm{ext}}\geq T,\qquad K\subseteq K_{\mathrm{ext}},
	\end{equation}
	where $K_{\mathrm{ext}}$ is compact and $Q_{\mathrm{ext}}\setminus Q$ is nonempty. Initial-condition extrapolation uses $T_{\mathrm{ext}}=T$, whereas temporal extension uses $K_{\mathrm{ext}}=K$.
	
	The hard initial-condition representation~\eqref{eq:method_hard_ic} is retained during surrogate training. We initialize the surrogate network with the parameters obtained from joint estimation and select nonempty collocation sets $\mathcal P_o\subset Q$ and $\mathcal P_a\subset Q_{\mathrm{ext}}\setminus Q$. We then optimize only the network parameters by solving
	\begin{equation}\label{eq:method_surrogate_objective}
		\min_\theta\;
		\lambda_{\mathrm{ic}}\mathcal L_{\mathrm{ic}}(\theta)
		+\lambda_d\mathcal L_{\mathrm{data}}(\theta)
		+\lambda_p\left[
		\mathcal L_{\mathrm{phys}}\!\left(\theta,\widehat{\mathbf C}^{\mathrm{est}};\mathcal P_o\right)
		+\mathcal L_{\mathrm{phys}}\!\left(\theta,\widehat{\mathbf C}^{\mathrm{est}};\mathcal P_a\right)
		\right].
	\end{equation}
	The original endpoint observations remain in the training objective, and the identified ODE provides the constraints at the added collocation inputs. With trained parameters $\widehat\theta$, the continuous-time surrogate is defined by
	\begin{equation}\label{eq:method_surrogate_map}
		\widehat{\mathbf u}:Q_{\mathrm{ext}}\to\mathbb R^d,
		\qquad
		\widehat{\mathbf u}(t,\mathbf x_0)=\mathbf u_{\widehat\theta}(t,\mathbf x_0).
	\end{equation}
	Given an initial state and a query time, the surrogate returns the corresponding state; repeated queries in time reconstruct its trajectory.
	
	\subsection{Theoretical analysis and convergence}\label{sec2.5}
	
	In this section, we establish conditions under which the proposed framework recovers the underlying dynamics from endpoint observations and its surrogate converges uniformly to the true solution map on the extended domain. We first analyze sparse support recovery, then use network approximation and residual estimates to bound the coefficient and trajectory errors in turn. Together, these results yield a conditional convergence theorem for the full framework. Proofs are provided in \ref{app:method_theory}.
	
	Let $\tau=T-t_0$, $H=T_{\mathrm{ext}}-t_0$, and define
	\begin{equation}\label{eq:method_G}
		G_L(s)=\int_0^s e^{Lr}\,\mathrm dr
		=\begin{cases}(e^{Ls}-1)/L,&L \ne  0,\\ s,&L=0.\end{cases}
	\end{equation}
	We use $\|\cdot\|_{\infty,\Omega}$ for the supremum of the Euclidean norm over a domain $\Omega$, $\|\cdot\|_F$ for the Frobenius norm, and $\|\cdot\|_{\mathrm{op}}$ for the matrix operator norm induced by the Euclidean norm.
	
	\begin{assumption}[Well-posedness and sparse representability]\label{ass:method_regular}
		The library $\mathbf b$ is continuously differentiable on an open neighborhood of $D\times[t_0,T_{\mathrm{ext}}]$, where $D$ is a compact state set. The true vector field and the candidate fields have unique solutions on the time intervals under consideration, for all relevant initial states. The exact solution maps take values in the interior of $D$, and the surrogate trajectories under consideration take values in $D$. The candidate coefficients belong to a bounded admissible parameter set containing a relative neighborhood of the true coefficients in the space of allowed terms. On $D\times[t_0,T_{\mathrm{ext}}]$, assume that
		\begin{equation}\label{eq:method_library_bounds}
			\|\mathbf b(\mathbf x,t)\|_2\leq B_b,\qquad
			\|\mathbf b(\mathbf x,t)-\mathbf b(\mathbf y,t)\|_2
			\leq L_b\|\mathbf x-\mathbf y\|_2.
		\end{equation}
		The true vector field has the representation $\mathbf f=\mathbf f_{\mathbf C^\star}=(\mathbf C^\star)^\top\mathbf b$ on this domain, with $S_j^\star=\{\ell:C_{\ell j}^\star\neq0\}\subseteq S_j^{(0)}$. Any prescribed coefficients in joint estimation agree with their true values.
	\end{assumption}
	
	Under Assumption~\ref{ass:method_regular}, the candidate fields have a common state Lipschitz constant $L\geq0$. We first consider exact initial observations and allow terminal observations of the form $\mathbf x_{T,\mathrm{obs}}^{(i)}=\mathbf x(T;\mathbf x_0^{(i)})+\boldsymbol\xi^{(i)}$. Define $\eta_N=(N^{-1}\sum_{i=1}^N\|\boldsymbol\xi^{(i)}\|_2^2)^{1/2}$, which is zero in the noiseless case. The original loss functions are understood to use the observed terminal states.
	
	\begin{definition}[Endpoint map and local stable identifiability]\label{def:method_endpoint}
		Let $\Phi_{\mathbf C}(t,\mathbf x_0)$ be the solution of the initial-value problem with vector field $\mathbf f_{\mathbf C}$ and initial state $\mathbf x_0$ at $t_0$. The discrete endpoint map is
		\begin{equation}\label{eq:method_endpoint_map}
			\mathcal E_N(\mathbf C)=\frac{1}{\sqrt N}
			\begin{pmatrix}
				\Phi_{\mathbf C}(T,\mathbf x_0^{(1)})\\ \vdots\\
				\Phi_{\mathbf C}(T,\mathbf x_0^{(N)})
			\end{pmatrix}.
		\end{equation}
		The coefficients $\mathbf C^\star$ are locally stably identifiable on the admissible coefficient class for joint estimation if there exist a neighborhood $\mathcal V$ of $\mathbf C^\star$ and a constant $\kappa>0$ such that, for every admissible $\mathbf C\in\mathcal V$,
		\begin{equation}\label{eq:method_identifiability}
			\|\mathcal E_N(\mathbf C)-\mathcal E_N(\mathbf C^\star)\|_2
			\geq\kappa\|\mathbf C-\mathbf C^\star\|_F.
		\end{equation}
	\end{definition}
	
	\begin{remark}[A sufficient condition for local endpoint identifiability]
		Fix an admissible support and let $\mathbf c$ collect its free coefficients. The Jacobian $D_{\mathbf c}\mathcal E_N(\mathbf c^\star)$ is obtained by stacking the terminal sensitivities with respect to these coefficients and dividing by $\sqrt N$. If this Jacobian has full column rank with smallest singular value $\sigma_\star>0$, a first-order expansion of $\mathcal E_N$ at $\mathbf c^\star$ gives \eqref{eq:method_identifiability} with $\kappa=\sigma_\star/2$ in a sufficiently small neighborhood of $\mathbf c^\star$.
	\end{remark}
	The preceding remark gives a sufficient condition for bounding coefficient differences in terms of differences in the terminal states. The following lemma quantifies how perturbations in the coefficients affect the solution trajectories.
	\begin{lemma}[Continuous dependence on the coefficients]\label{lem:method_dependence}
		Under Assumption~\ref{ass:method_regular}, for any two admissible coefficient matrices and any $(t,\mathbf x_0)\in Q_{\mathrm{ext}}$ for which their solutions are defined,
		\begin{equation}\label{eq:method_dependence}
			\|\Phi_{\mathbf C_1}(t,\mathbf x_0)-\Phi_{\mathbf C_2}(t,\mathbf x_0)\|_2
			\leq B_bG_L(t-t_0)\|\mathbf C_1-\mathbf C_2\|_F.
		\end{equation}
	\end{lemma}
	
	The integral regression matrix is evaluated along trajectories generated by the current coefficients. Lemma~\ref{lem:method_dependence} therefore allows us to bound the change in this matrix in terms of the current coefficient error. The proof of Theorem~\ref{thm:method_sparse_convergence} combines this bound with the stability of the regression step to control the error in the next coefficient update. Define the exact integral matrix $\mathbf A(\mathbf C)$ by
	\begin{equation}\label{eq:method_exact_integral_matrix}
		A_{i\ell}(\mathbf C)=\int_{t_0}^T b_\ell(\Phi_{\mathbf C}(t,\mathbf x_0^{(i)}),t)\,\mathrm dt.
	\end{equation}
	In particular, $\mathbf A(\mathbf C^\star)\mathbf C^\star=\Delta\mathbf X$, where $\Delta\mathbf X$ denotes the clean state increments. Let $\mathbf A_h(\mathbf C)$ be its numerical approximation, with maximum integration step size $h$.
	
	\begin{assumption}[Numerical consistency and regression stability]\label{ass:method_regression}
		For some $R>0$, the closed radius-$R$ ball about $\mathbf C^\star$ in the initial allowed coefficient space is admissible. On this ball, assume
		\begin{equation}\label{eq:method_integral_consistency}
			\|\mathbf A_h(\mathbf C)-\mathbf A(\mathbf C)\|_F\leq C_Ah^q,
			\qquad q>0,
		\end{equation}
		where $C_A$ is independent of $h$ and $\mathbf C$. For every nonempty support $S_j^\star\subseteq S_j\subseteq S_j^{(0)}$, assume
		\begin{equation}\label{eq:method_integral_rank}
			\sigma_{\min}(\mathbf A_{h,S_j}(\mathbf C))\geq\sigma_A>0,
		\end{equation}
		where $\sigma_{\min}$ denotes the smallest singular value in the full-column-rank sense, and $\sigma_A$ is uniform for the considered step sizes, coefficients and supports.
	\end{assumption}
	
	\begin{theorem}[Local convergence of sparse identification]\label{thm:method_sparse_convergence}
		Suppose Assumptions~\ref{ass:method_regular} and~\ref{ass:method_regression} hold, and $\mathbf C^\star$ has at least one nonzero entry. Let $c_{\min}$ be the minimum magnitude of its nonzero entries. Set
		\begin{equation}\label{eq:method_sparse_constants}
			\begin{aligned}
				L_A&=\sqrt N L_bB_b\int_0^\tau G_L(s)\,\mathrm ds,\qquad
				\rho=\frac{L_A\|\mathbf C^\star\|_F}{\sigma_A},\\
				\beta&=\frac{C_Ah^q\|\mathbf C^\star\|_F+\sqrt N\eta_N}{\sigma_A}
				+\frac{\lambda_{\mathrm{int}}\|\mathbf C^\star\|_F}
				{\sigma_A^2+\lambda_{\mathrm{int}}}.
			\end{aligned}
		\end{equation}
		Assume that $0\leq\rho<1$, $e_0:=\|\mathbf C^{(0)}-\mathbf C^\star\|_F\leq R$, $0<\varepsilon_{\mathrm{sp}}<c_{\min}$, and
		\begin{equation}\label{eq:method_sparse_invariance}
			\rho R+\beta\leq R,\qquad
			\rho R+\beta<c_{\min}-\varepsilon_{\mathrm{sp}}.
		\end{equation}
		Then the iteration~\eqref{eq:method_integral_regression}--\eqref{eq:method_threshold} retains every true active term and satisfies
		\begin{equation}\label{eq:method_sparse_error}
			\|\mathbf C^{(k)}-\mathbf C^\star\|_F
			\leq\rho^k e_0+\frac{1-\rho^k}{1-\rho}\beta,\qquad k\geq0.
		\end{equation}
		In the ideal case of exact integration, noiseless data and $\lambda_{\mathrm{int}}=0$, the convergence to $\mathbf C^\star$ is geometric.
	\end{theorem}
	
	\begin{remark}[A refined contraction bound]
		Let $L_\star$ be a Lipschitz constant of the true vector field with respect to the state on $D\times[t_0,T]$. Applying Lemma~\ref{lem:method_dependence} to the trajectory pairs in $[\mathbf A(\mathbf C)-\mathbf A(\mathbf C^\star)]\mathbf C^\star$ and using the regression bound $1/\sigma_A$ gives the contraction factor
		\begin{equation}
			\rho_\star=\frac{\sqrt N L_\star B_b}{\sigma_A}\int_0^\tau G_L(s)\,ds,
		\end{equation}
		with $\beta$ as in \eqref{eq:method_sparse_constants}. 	Theorem~\ref{thm:method_sparse_convergence} and Corollary~\ref{cor:method_support} therefore apply whenever their hypotheses hold with $\rho_\star$ in place of $\rho$. The same substitution applies to the sparse identification stage of Theorem~\ref{thm:method_overall_convergence} when these hypotheses hold uniformly with a common contraction factor below one.
	\end{remark}
	The sparse iteration retains every true term, and the following corollary gives a condition under which it also removes every spurious term.
	\begin{corollary}[Finite support recovery]\label{cor:method_support}
		Under the conditions of Theorem~\ref{thm:method_sparse_convergence}, if
		\begin{equation}\label{eq:method_support_margin}
			\frac{\beta}{1-\rho}<\varepsilon_{\mathrm{sp}},
		\end{equation}
		then $S_j^{(k)}=S_j^\star$ for every $j$ and all sufficiently large $k$.
	\end{corollary}
	Having established conditions for support recovery, we ask whether the trajectory network can approximate both the solution map and its time derivative.
	
	For the joint estimation and surrogate stages, let $\mathcal U_m$ denote the class of hard-constrained networks~\eqref{eq:method_hard_ic} with $\tanh$ activation and hidden width at most $m$ (including networks with one hidden layer), restricted to trajectories taking values in $D$ on the domain of interest. For a function $\mathbf v$ with continuous temporal derivative, define
	\begin{equation}\label{eq:method_C1norm}
		\|\mathbf v\|_{C_t^1(\Omega)}=
		\|\mathbf v\|_{\infty,\Omega}+\|\partial_t\mathbf v\|_{\infty,\Omega}.
	\end{equation}
	
	\begin{theorem}[Approximation of solution maps and temporal derivatives]\label{thm:method_uniform}
		Under the regularity and solution-existence conditions in Assumption~\ref{ass:method_regular}, for every fixed admissible $\mathbf C$ whose solution map exists on $Q_{\mathrm{ext}}$, and every $\varepsilon>0$, there is a sufficiently wide $\tanh$ network in $\mathcal U_m$ such that
		\begin{equation}\label{eq:method_uniform_approximation}
			\|\mathbf u_\theta-\Phi_{\mathbf C}\|_{C_t^1(Q_{\mathrm{ext}})}<\varepsilon.
		\end{equation}
		In particular, $a_m(\mathbf C):=\inf_{\mathbf u_\theta\in\mathcal U_m}\|\mathbf u_\theta-\Phi_{\mathbf C}\|_{C_t^1(Q_{\mathrm{ext}})}\to0$ as $m\to\infty$, and
		\begin{equation}\label{eq:method_residual_approximation}
			\inf_{\mathbf u_\theta\in\mathcal U_m}
			\|\mathbf r_{\theta,\mathbf C}\|_{\infty,Q_{\mathrm{ext}}}\longrightarrow0.
		\end{equation}
	\end{theorem}
	
	The network class admits arbitrarily small residuals, and we next give conditions under which the collocation loss controls the residual uniformly. Let $\Omega$ denote $Q$ or $Q_{\mathrm{ext}}$, and let $\nu_n$ be the empirical probability measure associated with the corresponding collocation inputs. For joint estimation, $\nu_n$ assigns equal mass to the points of $\mathcal P$; for extended-domain training, it is the equally weighted mixture of the empirical measures on $\mathcal P_o$ and $\mathcal P_a$. Define
	\begin{equation}\label{eq:method_sampling_def}
		\ell_n(\mathbf r)=\int_\Omega\|\mathbf r(q)\|_2^2\,\mathrm d\nu_n(q),\qquad
		\alpha_n(s)=\inf_{q\in\Omega}\nu_n(\overline B(q,s)\cap\Omega),
	\end{equation}
	where $\overline B(q,s)$ is the closed Euclidean ball of radius $s$ about $q$. Thus, $\ell_n$ equals the empirical physics loss in joint estimation and one-half of the sum of the two physics losses in~\eqref{eq:method_surrogate_objective}.
	
	\begin{lemma}[Empirical-to-uniform residual estimate]\label{lem:method_residual_sampling}
		If $\mathbf r$ is $L_r$-Lipschitz on $\Omega$, then, whenever $\alpha_n(s)>0$,
		\begin{equation}\label{eq:method_residual_sampling}
			\|\mathbf r\|_{\infty,\Omega}\leq L_rs+
			\sqrt{\ell_n(\mathbf r)/\alpha_n(s)}.
		\end{equation}
		Consequently, if a sequence of residuals has a common Lipschitz constant, $\liminf_{n\to\infty}\alpha_n(s)>0$ for every fixed $s>0$, and $\ell_n(\mathbf r_n)\to0$, then $\|\mathbf r_n\|_{\infty,\Omega}\to0$.
	\end{lemma}
	
	With the uniform residual estimate in hand, we use local stable identifiability of the endpoint map to bound the coefficient error. Write $\theta_J$ for the parameters obtained from joint estimation, before the extended-domain training, and let
	\begin{equation}\label{eq:method_joint_errors}
		\begin{aligned}
			d_J&=\sqrt{\mathcal L_{\mathrm{data}}(\theta_J)},\\
			i_J&=\|\mathbf u_{\theta_J}(t_0,\cdot)-\operatorname{Id}\|_{\infty,K},\\
			r_J&=\|\mathbf r_{\theta_J,\widehat{\mathbf C}^{\mathrm{est}}}\|_{\infty,Q},
		\end{aligned}
	\end{equation}
	where $\operatorname{Id}(\mathbf x_0)=\mathbf x_0$ and $i_J=0$ for the hard representation.
	
	\begin{theorem}[Stability of joint parameter estimation]\label{thm:method_joint_stability}
		Suppose Assumption~\ref{ass:method_regular} holds, the selected supports contain the true supports, and $\widehat{\mathbf C}^{\mathrm{est}}$ lies in a neighborhood where~\eqref{eq:method_identifiability} holds. Then
		\begin{equation}\label{eq:method_joint_stability}
			\|\widehat{\mathbf C}^{\mathrm{est}}-\mathbf C^\star\|_F
			\leq\frac{d_J+\eta_N+e^{L\tau}i_J+G_L(\tau)r_J}{\kappa}.
		\end{equation}
	\end{theorem}
	We next use this coefficient error bound to estimate the surrogate trajectory error on the extended domain.
	
	\begin{theorem}[Trajectory error estimate]\label{thm:method_trajectory_error}
		Let $\widehat{\mathbf u}$ be the trained surrogate in~\eqref{eq:method_surrogate_map}, and $\widehat{\mathbf f}$ its identified vector field. Suppose the true and surrogate trajectories remain in a compact state set $D$, the vector fields are defined on $D\times[t_0,T_{\mathrm{ext}}]$, and the true field is uniformly $L$-Lipschitz in the state there. Define
		\begin{equation}\label{eq:method_error_components}
			\begin{aligned}
				\delta_0&=\|\widehat{\mathbf u}(t_0,\cdot)-\operatorname{Id}\|_{\infty,K_{\mathrm{ext}}},\\[4pt]
				\delta_f&=\|\widehat{\mathbf f}-\mathbf f\|_{\infty,D\times[t_0,T_{\mathrm{ext}}]},\\[4pt]
				\delta_r&=\|\mathbf r_{\widehat\theta,\widehat{\mathbf C}^{\mathrm{est}}}\|_{\infty,Q_{\mathrm{ext}}}.
			\end{aligned}
		\end{equation}
		Then
		\begin{equation}\label{eq:method_trajectory_error}
			\|\widehat{\mathbf u}-\mathbf x\|_{\infty,Q_{\mathrm{ext}}}
			\leq e^{LH}\delta_0+G_L(H)(\delta_f+\delta_r).
		\end{equation}
		Under Assumption~\ref{ass:method_regular}, $\delta_f\leq B_b\|\widehat{\mathbf C}^{\mathrm{est}}-\mathbf C^\star\|_F$. Consequently, if the assumptions of Theorem~\ref{thm:method_joint_stability} hold and both the joint-estimation network and the final surrogate use the hard initial-condition representation, then
		\begin{equation}\label{eq:method_overall_error}
			\begin{aligned}
				\|\widehat{\mathbf u}-\mathbf x\|_{\infty,Q_{\mathrm{ext}}}
				&\leq G_L(H)\left[\delta_r+\frac{B_b}{\kappa}
				\bigl(d_J+\eta_N+G_L(\tau)r_J\bigr)\right].
			\end{aligned}
		\end{equation}
	\end{theorem}
	Equation \eqref{eq:method_overall_error} links the errors from the two training stages and, together with the support recovery result, leads to the convergence theorem for the full framework.
	
	\begin{theorem}[Conditional convergence of the proposed framework]\label{thm:method_overall_convergence}
		Consider a sequence of runs with fixed endpoint initial states and fixed finite domains $Q$ and $Q_{\mathrm{ext}}$. Suppose that the conditions of Theorem~\ref{thm:method_sparse_convergence} and Corollary~\ref{cor:method_support} hold uniformly, with fixed $R$, $\varepsilon_{\mathrm{sp}}$ and a common $\rho<1$. Let the number of sparse iterations tend to infinity, and let $h$, $\lambda_{\mathrm{int}}$ and $\eta_N$ tend to zero. Suppose further that:
		\begin{enumerate}
			\item The refined coefficients lie in a local stable-identifiability neighborhood with common constant $\kappa>0$.
			\item The hard-constrained network classes in the joint and extended-domain stages have widths tending to infinity as in Theorem~\ref{thm:method_uniform}. Both stages return approximate global minimizers of their respective objectives~\eqref{eq:method_joint_objective} and~\eqref{eq:method_surrogate_objective}, with objective gaps tending to zero and fixed positive loss weights. The true coefficients are admissible in joint estimation once the true supports are selected.
			\item For both stages, the empirical measures satisfy $\liminf_{n\to\infty}\alpha_n(s)>0$ for every fixed $s>0$, and the respective trained residual sequences are uniformly Lipschitz.
		\end{enumerate}
		Under these conditions, the sparse supports are eventually recovered exactly and
		\begin{equation}\label{eq:method_overall_convergence}
			\widehat{\mathbf C}^{\mathrm{id}} \to \mathbf C^\star,\quad
			\widehat{\mathbf C}^{\mathrm{est}} \to \mathbf C^\star,\quad
			\|\widehat{\mathbf u}-\mathbf x\|_{\infty,Q_{\mathrm{ext}}} \to 0.
		\end{equation}
	\end{theorem}
	Proofs for this subsection are given in \ref{app:method_theory}.
	
	The theoretical results connect sparse dynamical identification, joint parameter and trajectory estimation, and continuous-time surrogate construction within a unified framework. Sparse identification determines the governing equation structure, joint estimation refines the equation coefficients while reconstructing the unobserved evolution, and residual-constrained training extends the solution map across initial-state and time domains. The resulting error estimates link the accuracy of dynamical identification to that of trajectory reconstruction, providing a theoretical foundation for the numerical investigations that follow.
	
	\section{Numerical examples}\label{sec3}
	This section considers seven representative ODE systems with analytical solutions to evaluate the model's ability to recover the governing equation structure, estimate parameters, and reconstruct states. In all experiments, only paired initial and terminal states are used as training observations, and the analytical solutions are used solely to generate reference data and assess reconstruction accuracy.
	
	\Needspace{2\baselineskip}
	For all seven benchmarks, the original observation windows begin at
	$t_0=0$. For Cases~1.1, 1.2, 1.3, 2.1, 2.2, 3.1, and 3.2, the numbers of endpoint pairs are $80$, $80$, $100$, $120$, $150$, $120$, and $150$, and the observation endpoints are $T=1$, $1$, $1$, $4$, $2$, $1$, and $1$, respectively. Initial states are sampled uniformly using random seed 7 from $[-2,2]^d$, except for Case~1.3 and Case~2.2, which use $[0.2,2]$ and $[-1,1]^3$, respectively.
	
	For the six autonomous cases, we use all state monomials of total degree at most three, including the constant and cross terms, following the polynomial dictionary construction of RK4-SINDy~\cite{goyal2022discovery}. For the higher-order ODEs, we introduce the augmented state variables $v=\dot{x}$ and $a=\ddot{x}$, representing the first and second time derivatives of $x$, respectively. Specifically, Cases~1.1 and~1.2 use the library $\{1,\allowbreak x,\allowbreak x^2,\allowbreak x^3\}$. Case~2.1 uses $\{1,\allowbreak x,\allowbreak v,\allowbreak x^2,\allowbreak xv,\allowbreak v^2,\allowbreak x^3,\allowbreak x^2v,\allowbreak xv^2,\allowbreak v^3\}$, and Case~3.1 uses $\{1,\allowbreak x,\allowbreak y,\allowbreak x^2,\allowbreak xy,\allowbreak y^2,\allowbreak x^3,\allowbreak x^2y,\allowbreak xy^2,\allowbreak y^3\}$. Case~2.2 uses $\{1,\allowbreak x,\allowbreak v,\allowbreak a,\allowbreak x^2,\allowbreak xv,\allowbreak xa,\allowbreak v^2,\allowbreak va,\allowbreak a^2,\allowbreak x^3,\allowbreak x^2v,\allowbreak x^2a,\allowbreak xv^2,\allowbreak xva,\allowbreak xa^2,\allowbreak v^3,\allowbreak v^2a,\allowbreak va^2,\allowbreak a^3\}$. Case~3.2 uses $\{1,\allowbreak x,\allowbreak y,\allowbreak z,\allowbreak x^2,\allowbreak xy,\allowbreak xz,\allowbreak y^2,\allowbreak yz,\allowbreak z^2,\allowbreak x^3,\allowbreak x^2y,\allowbreak x^2z,\allowbreak xy^2,\allowbreak xyz,\allowbreak xz^2,\allowbreak y^3,\allowbreak y^2z,\allowbreak yz^2,\allowbreak z^3\}$. In Cases~2.1 and~2.2, only the highest-derivative equation uses the full library. The kinematic equations $\dot{x}=v$ and, in Case~2.2, $\dot{v}=a$ each have only the corresponding derivative variable as an allowed term. For the non-autonomous Case~1.3, we prescribe the library $\{1,x,tx^2\}$. Sparse identification uses five integral-regression iterations and a sparsity threshold of $10^{-2}$. The regularization parameter $\lambda_{\mathrm{int}}$ is zero for Case~1.3 and $10^{-12}$ for the other cases. Cases~2.1, 3.1, and 3.2 use matrix-logarithm initialization, and the remaining cases use endpoint quadrature.
	
	\Needspace{3\baselineskip}
	The selected terms are held fixed during joint estimation. All networks use PyTorch with double precision, three hidden layers of width $64$, $\tanh$ activations, and the hard initial-condition representation~\eqref{eq:method_hard_ic}. The loss weights are $(\lambda_{\mathrm{ic}},\lambda_d,\lambda_p)=(1,10,1)$, and the initial-condition loss vanishes identically under the hard constraint. Latin hypercube sampling (LHS) provides $2048$ physics collocation points for Case~2.1 and $1024$ for each other case. Cases~1.1--1.3 use $1800$ Adam warm-up epochs and $2200$ further Adam epochs, followed by up to $1000$ limited-memory Broyden--Fletcher--Goldfarb--Shanno (L-BFGS) iterations. Case~2.1 uses $3000$ Adam warm-up epochs and $1000$ L-BFGS iterations in each of the warm-up and joint stages. Cases~2.2, 3.1, and 3.2 use $100$ Adam warm-up epochs. All four multicomponent linear cases finish with variable projection~\cite{golub1973differentiation}. The initial Adam learning rate for the network is $10^{-3}$ in warm-up and $5\times10^{-4}$ in the second Adam stage of Cases~1.1--1.3, with cosine decay in both stages. The initial Adam learning rate for the trainable equation coefficients in Cases~1.2 and~1.3 is $2\times10^{-4}$. The L-BFGS learning rate is $0.5$.
	
	\subsection{First-order one-dimensional ODEs}\label{sec3.1}
	We consider three scalar first-order ODEs on $[0,T]$, each with initial condition $x(0)=x_0$. The three ODEs and their analytical solutions are as follows.
	
	Case 1.1: constant slope 
	\begin{equation}
		\label{eqcase0}
		\frac{\mathrm{d}x}{\mathrm{d}t}=1,
		\qquad 
		x(t)=x_0+t.
	\end{equation}
	
	Case 1.2: autonomous exponential growth
	\begin{equation}
		\label{eqcase1}
		\frac{\mathrm{d}x}{\mathrm{d}t}=x,
		\qquad 
		x(t)=x_0 e^{t}.
	\end{equation}
	
	Case 1.3: non-autonomous Riccati dynamics
	\begin{equation}
		\label{eqcase3}
		\frac{\mathrm{d}x}{\mathrm{d}t}=x-tx^2,
		\qquad
		x(t)=
		\frac{1}{\displaystyle \frac{e^{-t}}{x_0}+t-1+e^{-t}}.
	\end{equation}
	For this case, we take $x_0>0$.
	
	\subsection{Higher-order ODEs}\label{sec3.2}
	In this subsection, we consider two higher-order ODEs: a second-order equation and a third-order equation.
	\subsubsection{Overdamped harmonic oscillator}\label{sec3.2.1}
	Consider the following second-order linear equation describing an overdamped harmonic oscillator
	\begin{equation}
		\label{case2.1}
		\text{Case 2.1:}\quad \frac{\mathrm{d}^{2}x}{\mathrm{d}t^{2}}+3\frac{\mathrm{d}x}{\mathrm{d}t}+2x=0,
	\end{equation}
	which is defined on the interval $t \in [0, T]$. Let the initial condition vector be $\boldsymbol{\lambda} = (x_0, v_0)$, where $x(0) = x_0, \quad \dot{x}(0) = v_0$.
	The analytical solution $x(t; x_0, v_0)$ for this initial-value problem is given by
	\begin{equation}
		\label{2o_s}
		x(t) = (2x_0 + v_0)e^{-t} - (x_0 + v_0)e^{-2t}.
	\end{equation}
	
	\subsubsection{Third-order ODE}\label{sec3.2.2}
	Consider a third-order linear ODE
	\begin{equation}
		\text{Case 2.2:}\quad \frac{\mathrm{d}^{3}x}{\mathrm{d}t^{3}} - \frac{\mathrm{d}^{2}x}{\mathrm{d}t^{2}} + 4\frac{\mathrm{d}x}{\mathrm{d}t} - 4x = 0,
	\end{equation}
	which is defined on the interval $t \in [0,T]$. Let the initial condition vector be $\boldsymbol{\lambda} = (x_0, v_0, a_0)$, where $x(0) = x_0, \quad \dot{x}(0) = v_0, \quad \ddot{x}(0) = a_0$.
	The analytical solution $x(t; x_0, v_0, a_0)$ for this initial-value problem is given by
	\begin{equation}
		x(t) = \frac{a_0+4x_0}{5}e^{t}
		+\frac{x_0-a_0}{5}\cos(2t)
		+\frac{5v_0-a_0-4x_0}{10}\sin(2t).
	\end{equation}
	
	\subsection{Multidimensional ODEs}\label{sec3.3}
	In this subsection, we consider two systems of first-order linear ODEs: one two-dimensional and one three-dimensional.
	\subsubsection{Two-dimensional ODE}\label{sec3.3.1}
	Consider a two-dimensional linear system of first-order ODEs
	\begin{equation}
		\text{Case 3.1:}\quad  \frac{\mathrm{d}\mathbf{x}}{\mathrm{d}t} = \mathbf{A}\mathbf{x}, \qquad t \in [0, T],
	\end{equation}
	where
	\begin{equation}
		\mathbf{x} = \begin{pmatrix} x \\ y \end{pmatrix}, \quad \mathbf{A} = \begin{pmatrix} 1 & -5 \\ 2 & -1 \end{pmatrix}.
	\end{equation}
	
	Let the initial condition vector be $\boldsymbol{\lambda} = (x_0, y_0)$. The analytical solution $\mathbf{x}(t; x_0, y_0)$ is given by
	\begin{equation}
		\begin{cases}
			x(t) = x_0 \cos(3t) + \displaystyle\frac{x_0 - 5y_0}{3} \sin(3t), \\[8pt]
			y(t) = y_0 \cos(3t) + \displaystyle\frac{2x_0 - y_0}{3} \sin(3t).
		\end{cases}
	\end{equation}
	
	\subsubsection{Three-dimensional ODE}\label{sec3.3.2}
	Consider a three-dimensional linear system of first-order ODEs 
	\begin{equation}
		\text{Case 3.2:}\quad  \frac{\mathrm{d}\mathbf{x}}{\mathrm{d}t} = \mathbf{A}\mathbf{x}, \qquad t \in [0, T],
	\end{equation}
	where
	\begin{equation}
		\mathbf{x} = \begin{pmatrix} x \\ y \\ z \end{pmatrix}, \quad \mathbf{A} = \begin{pmatrix} -1 & 1 & 0 \\ 0 & -1 & 4 \\ 1 & 0 & -4 \end{pmatrix}.
	\end{equation}
	
	Let the initial condition vector be $\boldsymbol{\lambda} = (x_0, y_0, z_0)$. The exact analytical solution $\mathbf{x}(t; x_0, y_0, z_0)$ is given by
	\begin{equation}
		\begin{cases}
			x(t) = \displaystyle\frac{4(x_0 + y_0 + z_0)}{9} + \displaystyle\frac{5x_0 - 4y_0 - 4z_0}{9} e^{-3t} + \displaystyle\frac{2x_0 - y_0 - 4z_0}{3} t e^{-3t}, \\[6pt]
			y(t) = \displaystyle\frac{4(x_0 + y_0 + z_0)}{9} - \displaystyle\frac{2(5x_0 - 4y_0 - 4z_0)}{9} e^{-3t} +  \displaystyle\frac{(2x_0 - y_0 - 4z_0)(1 - 2t)}{3} e^{-3t}, \\[6pt]
			z(t) = \displaystyle\frac{x_0 + y_0 + z_0}{9} + \displaystyle\frac{5x_0 - 4y_0 - 4z_0}{9} e^{-3t} + \displaystyle\frac{(2x_0 - y_0 - 4z_0)(t - 1)}{3}  e^{-3t}.
		\end{cases}
	\end{equation}
	
	\begin{table}[t]
		\centering
		\footnotesize
		\renewcommand{\arraystretch}{1.5}
		\setlength{\tabcolsep}{10pt}
		\begin{threeparttable}
			\caption{Recovery of the governing equation structure from endpoint observations. }
			\label{tab:identified_active_terms}
			\begin{tabular}{@{}c p{0.41\textwidth} p{0.31\textwidth} c@{}}
				\toprule
				Case & Governing equation(s) & Retained terms & \shortstack{Exact support\\recovery} \\
				\midrule
				\multicolumn{4}{@{}l}{\textit{First-order scalar ODEs}} \\
				1.1 & $\dot{x}=1$ & $\dot{x}:\{1\}$ & $\checkmark$ \\
				1.2 & $\dot{x}=x$ & $\dot{x}:\{x\}$ & $\checkmark$ \\
				1.3 & $\dot{x}=x-tx^2$ & $\dot{x}:\{x,tx^2\}$ & $\checkmark$ \\
				\addlinespace[3pt]
				\multicolumn{4}{@{}l}{\textit{Higher-order scalar ODEs in first-order form}} \\
				2.1 & $\dot{x}=v,\quad \dot{v}=-2x-3v$
				& $\dot{x}:\{v\};\quad \dot{v}:\{x,v\}$ & $\checkmark$ \\
				2.2 & $\begin{aligned}\dot{x}&=v,\quad \dot{v}=a,\\[-2pt]\dot{a}&=4x-4v+a\end{aligned}$
				& $\begin{aligned}\dot{x}&:\{v\};\quad \dot{v}:\{a\},\\[-2pt]\dot{a}&:\{x,v,a\}\end{aligned}$ & $\checkmark$ \\
				\addlinespace[3pt]
				\multicolumn{4}{@{}l}{\textit{Coupled first-order systems}} \\
				3.1 & $\dot{x}=x-5y,\quad \dot{y}=2x-y$
				& $\dot{x}:\{x,y\};\quad \dot{y}:\{x,y\}$ & $\checkmark$ \\
				3.2 & $\begin{aligned}\dot{x}&=-x+y,\quad \dot{y}=-y+4z,\\[-2pt]\dot{z}&=x-4z\end{aligned}$
				& $\begin{aligned}\dot{x}&:\{x,y\};\quad \dot{y}:\{y,z\},\\[-2pt]\dot{z}&:\{x,z\}\end{aligned}$ & $\checkmark$ \\
				\bottomrule
			\end{tabular}
		\end{threeparttable}
	\end{table}
	
	\subsection{Sparse dynamical identification and estimation}\label{sec3.4}
	
	This subsection evaluates sparse dynamical identification and the subsequent joint estimation of parameters and trajectories for the black-box system. Table~\ref{tab:identified_active_terms} presents structural recovery within the prescribed candidate libraries, Table~\ref{tab:coefficient_refinement_results} compares coefficient accuracy after sparse dynamical identification and after joint estimation, and Table~\ref{tab:trajectory_prediction_nrmse} reports the normalized root-mean-square error (NRMSE) of the refined trajectory network on 100 independent interior test points per benchmark. The values are reported as dimensionless quantities unless explicitly expressed as percentages, in which case they are multiplied by $100$.
	
	The proposed method recovered the exact support of the governing equations in all seven cases (Table~\ref{tab:identified_active_terms}). In the six autonomous cases, it eliminated all quadratic and cubic candidate terms, as well as unnecessary constant and linear terms. The exact support recovery is assessed within the prescribed candidate libraries, with the kinematic equation structures fixed a priori in Cases 2.1 and 2.2.
	
	To assess the effect of joint estimation on the recovered coefficients, we compare the accuracy of the two estimation stages. Let $\mathbf{c}^{\star}$, $\widehat{\mathbf{c}}^{\mathrm{id}}$, and $\widehat{\mathbf{c}}^{\mathrm{est}}$ denote the vectors of true coefficients, coefficients obtained by sparse dynamical identification, and coefficients obtained by joint parameter and trajectory estimation, respectively.  We measure coefficient accuracy using
	\begin{equation}
		E_{\mathrm{coef}}^{q} =
		\frac{\left\|\widehat{\mathbf{c}}^{q}-\mathbf{c}^{\star}\right\|_2}
		{\left\|\mathbf{c}^{\star}\right\|_2},
		\qquad q\in\{\mathrm{id},\mathrm{est}\}.
		\label{eq:numerical_coefficient_error}
	\end{equation}
	Table~\ref{tab:coefficient_refinement_results} compares the coefficients from sparse dynamical identification and joint estimation with the reference values.

	\begin{table}[t]
		\centering
		\footnotesize
		\renewcommand{\arraystretch}{1.16}
		\setlength{\tabcolsep}{1.5pt}
		\begin{threeparttable}
			\caption{Comparison of coefficient accuracy between sparse identification and joint estimation.}
			\label{tab:coefficient_refinement_results}
			\begin{tabular*}{\textwidth}{@{\extracolsep{\fill}} c c c c c c c@{}}
				\toprule
				& & \multicolumn{1}{c}{Ground truth} & \multicolumn{2}{c}{Sparse dynamical identification} & \multicolumn{2}{c}{Joint estimation} \\
				\cmidrule(lr){3-3}\cmidrule(lr){4-5}\cmidrule(l){6-7}
				Case & Equation & $\mathbf{c}^{\star}_j$ & $\widehat{\mathbf{c}}^{\mathrm{id}}_j$ & $E_{\mathrm{coef}}^{\mathrm{id}}$ & $\widehat{\mathbf{c}}^{\mathrm{est}}_j$ & $E_{\mathrm{coef}}^{\mathrm{est}}$ \\
				\midrule
				\multicolumn{7}{@{}l}{\textit{First-order scalar ODEs}} \\
				1.1 & $\dot{x}$ & $1$ & $1.00$ & $2.74\times10^{-14}$ & $1.00$ & $2.74\times10^{-14}$ \\
				\addlinespace[3pt]
				1.2 & $\dot{x}$ & $1$ & $1.01$ & $5.11\times10^{-3}$ & $1.00$ & $5.01\times10^{-6}$ \\
				\addlinespace[3pt]
				1.3 & $\dot{x}$ & $1,\,-1$ & $1.00,\,-1.00$ & $3.09\times10^{-3}$ & $1.00,\,-1.00$ & $1.95\times10^{-5}$ \\
				\addlinespace[4pt]
				\multicolumn{7}{@{}l}{\textit{Higher-order scalar ODEs in first-order form}} \\
				\multirow{2}{*}{2.1} & $\dot{x}$ & $1$ & $1.00$ & \multirow{2}{*}{$6.68\times10^{-4}$} & $1.00$ & \multirow{2}{*}{$2.04\times10^{-10}$} \\
				& $\dot{v}$ & $-2,\,-3$ & $-2.00,\,-3.00$ &  & $-2.00,\,-3.00$ &  \\
				\addlinespace[3pt]
				\multirow{3}{*}{2.2} & $\dot{x}$ & $1$ & $1.00$ & \multirow{3}{*}{$7.80\times10^{-1}$} & $1.00$ & \multirow{3}{*}{$8.56\times10^{-12}$} \\
				& $\dot{v}$ & $1$ & $1.00$ &  & $1.00$ &  \\
				& $\dot{a}$ & $4,\,-4,\,1$ & $4.65,\,-0.10,\,-1.37$ &  & $4.00,\,-4.00,\,1.00$ &  \\
				\addlinespace[4pt]
				\multicolumn{7}{@{}l}{\textit{Coupled first-order systems}} \\
				\multirow{2}{*}{3.1} & $\dot{x}$ & $1,\,-5$ & $1.00,\,-5.00$ & \multirow{2}{*}{$3.01\times10^{-4}$} & $1.00,\,-5.00$ & \multirow{2}{*}{$1.57\times10^{-11}$} \\
				& $\dot{y}$ & $2,\,-1$ & $2.00,\,-1.00$ &  & $2.00,\,-1.00$ &  \\
				\addlinespace[3pt]
				\multirow{3}{*}{3.2} & $\dot{x}$ & $-1,\,1$ & $-1.00,\,1.00$ & \multirow{3}{*}{$2.38\times10^{-4}$} & $-1.00,\,1.00$ & \multirow{3}{*}{$1.27\times10^{-11}$} \\
				& $\dot{y}$ & $-1,\,4$ & $-1.00,\,4.00$ &  & $-1.00,\,4.00$ &  \\
				& $\dot{z}$ & $1,\,-4$ & $1.00,\,-4.00$ &  & $1.00,\,-4.00$ &  \\
				\bottomrule
			\end{tabular*}
		\end{threeparttable}
	\end{table}
	
	\Needspace{3\baselineskip}
	Using the same observations and holding the selected support fixed, joint estimation reduced the coefficient errors in Cases~1.2--3.2 (Table~\ref{tab:coefficient_refinement_results}). Here, the subscript $j$ identifies the coefficient subvector associated with the $j$th state equation, with entries ordered according to the retained candidate terms. Case~2.2 had the largest error after sparse identification, which fell from $7.80\times10^{-1}$ to $8.56\times10^{-12}$ after joint estimation. In Case~1.1, the coefficients were held fixed during joint estimation because the relative endpoint error of the preliminary model was already below $10^{-10}$.
	
	For quantitative state evaluation, let $x_j^{(n)}(t_0)$ and $x_j^{(n)}(T)$ denote the initial and terminal observations of component $j$ in the $n$th original training pair. We use the fixed component scales
	\begin{equation}
		s_j=\left[\frac{1}{2N}\sum_{n=1}^N
		\left\{\bigl(x_j^{(n)}(t_0)\bigr)^2+\bigl(x_j^{(n)}(T)\bigr)^2\right\}\right]^{1/2},
		\qquad j=1,\ldots,d,
		\label{eq:evaluation_state_scale}
	\end{equation}
	where $N$ is the number of training pairs and $d$ is the number of evaluated components. The scales are positive in all experiments. To account for differences in magnitude and units across state components, we normalize the error in each component by its corresponding scale $s_j$. For each system, these scales are held fixed across evaluation settings.
	
	For a query $q=(t,\mathbf{x}_0)$, let $\widehat{\mathbf{x}}(q)$ and $\mathbf{x}(q)$ be the predicted and reference states. We define the normalized state error $e(q)$ at each query and the aggregate NRMSE over a set $\mathcal{Q}$ of $M$ queries by
	\begin{equation}
		e(q)=\left[\frac{1}{d}\sum_{j=1}^d
		\left(\frac{\widehat{x}_j(q)-x_j(q)}{s_j}\right)^2\right]^{1/2},
		\qquad
		\mathrm{NRMSE}(\mathcal{Q})=\left[\frac{1}{M}\sum_{q\in\mathcal{Q}}e(q)^2\right]^{1/2}.
		\label{eq:evaluation_nrmse}
	\end{equation}
	
	For each benchmark, an independent LHS design over $(0,T)\times K$ selects 100 distinct initial states and one interior query time per state. No test initial state coincides with an observed initial state, and no test input coincides with a training physics point. Predictions come from the checkpoint saved after joint estimation and are compared with the clean analytical reference. Table~\ref{tab:trajectory_prediction_nrmse} reports the full-state NRMSE, including the errors in the derivative variables introduced to express the higher-order equations in first-order form.
	
	\begin{table}[t]
		\centering
		\footnotesize
		\renewcommand{\arraystretch}{1.2}
		\setlength{\tabcolsep}{3pt}
		\caption{State NRMSE on 100 independent interior test points per case.}
		\label{tab:trajectory_prediction_nrmse}
		\begin{tabular*}{\textwidth}{@{\extracolsep{\fill}} l c c c c c c c@{}}
			\toprule
			Case & 1.1 & 1.2 & 1.3 & 2.1 & 2.2 & 3.1 & 3.2 \\
			\midrule
			NRMSE  & $2.19\times10^{-5}$ & $3.20\times10^{-5}$ & $8.59\times10^{-5}$ & $7.28\times10^{-11}$ & $5.11\times10^{-12}$ & $2.25\times10^{-11}$ & $1.35\times10^{-11}$ \\
			\bottomrule
		\end{tabular*}
	\end{table}
	
	At the held-out interior times, the jointly estimated networks achieved a full-state NRMSE below $9\times10^{-5}$ in all seven cases and below $10^{-10}$ in both higher-order cases and both coupled systems (Table~\ref{tab:trajectory_prediction_nrmse}). The networks achieved this accuracy using only paired initial and terminal states as observations.
	
	\subsection{Numerical convergence study}\label{sec3.convergence}
\begin{figure}[t]
		\centering
		% Assemble the shared legend and the three columns from the same 600-dpi PNG.
		% The 3780 x 1465 px canvas has a 120 px legend strip and three 1260 px columns.
		\begin{minipage}{0.95\linewidth}
			\includegraphics[width=\linewidth,trim={0bp 148.68bp 0bp 0bp},clip]{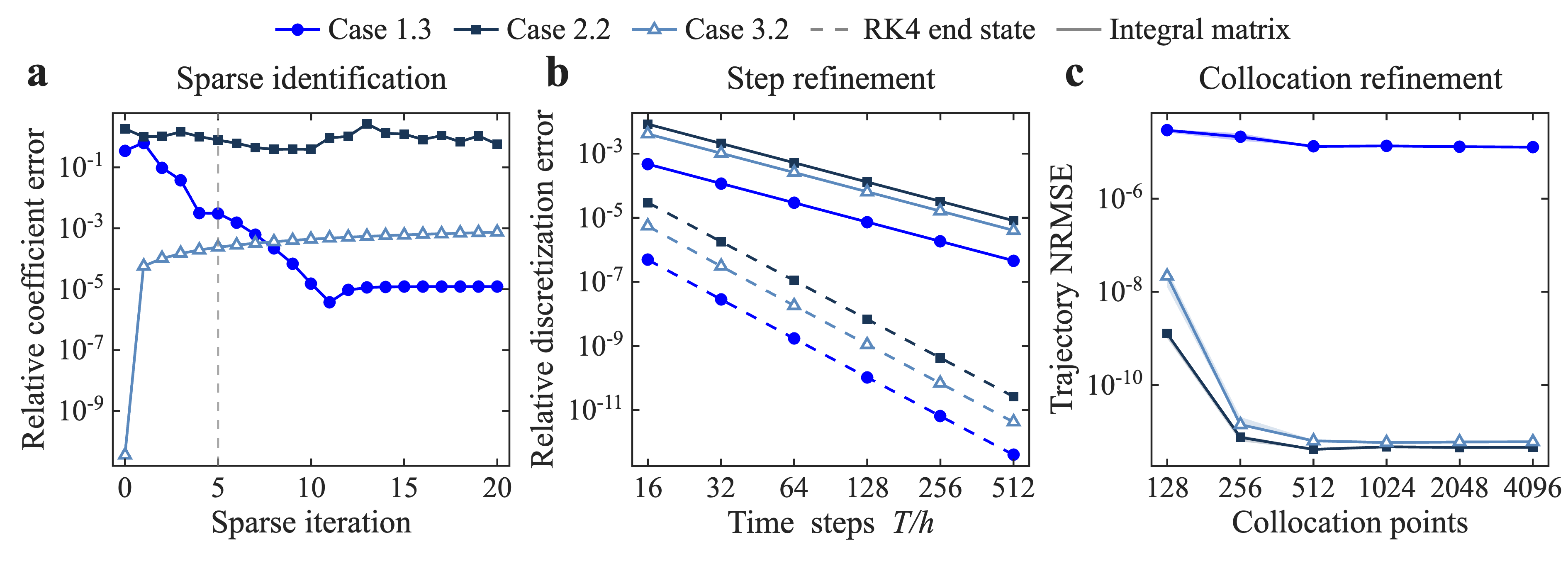}\par
			\nointerlineskip
			\newcommand{\convergencepanel}[2]{%
				\includegraphics[width=\dimexpr\linewidth/3\relax,trim={#1 0bp #2 14.4bp},clip]{convergence_3.0.png}%
			}
			\noindent\makebox[\linewidth][c]{%
				\convergencepanel{0bp}{302.4bp}%
				\convergencepanel{151.2bp}{151.2bp}%
				\convergencepanel{302.4bp}{0bp}%
			}\par
		\end{minipage}\par
		\caption{Numerical convergence diagnostics for Cases~1.3, 2.2, and~3.2. Panels (a)--(c) show the relative Frobenius error of the sparse coefficient matrix, the relative discretization errors, and the full-state trajectory NRMSE, respectively. The vertical dashed line in (a) marks the five-update baseline. In (b), dashed lines show RK4 end-state errors relative to the exact solution, and solid lines show library integral matrix errors relative to Gauss--Legendre quadrature along the exact trajectory. In (c), curves and bands show medians and interquartile ranges over three Latin hypercube designs per collocation count. The NRMSE is evaluated against the true solution at 201 time points for each of 100 held-out initial states.}
		\label{fig:convergence_study}
	\end{figure}

	We ran the original implementation on all seven identification benchmarks with endpoint pairs regenerated using seed~7. Figure~\ref{fig:convergence_study} shows three representative systems. The non-autonomous Riccati equation (Case~1.3) reached a relative coefficient error of $1.21\times10^{-5}$ after 20 sparse updates. The third-order system (Case~2.2) recovered the true support at the first update and its coefficient error subsequently oscillated. For the coupled three-dimensional system (Case~3.2), the matrix-logarithm initialization was already accurate and the coefficient error increased during sparse updates. 
	%The contraction result in Theorem~\ref{thm:method_sparse_convergence} requires sufficient conditions on a local coefficient neighborhood.
	
	At the true coefficients, step refinement gave near-fourth-order RK4 endpoint errors and near-second-order library integral errors with composite trapezoidal quadrature. For collocation refinement, we fixed the jointly estimated coefficients and refitted the surrogate on the original domain. From 128 to 4096 points, the median held-out trajectory NRMSE in Cases~2.2 and~3.2 decreased from $1.27\times10^{-9}$ and $2.18\times10^{-8}$ to $4.59\times10^{-12}$ and $6.04\times10^{-12}$, respectively. These values are comparable to the differences between their identified and true solution maps. Case~1.3 showed an earlier plateau, with NRMSE around $1.3\times10^{-5}$ from 512 points onward.
	
	On the original observation windows, sparse identification recovered the correct active terms in all seven benchmarks (Table~\ref{tab:identified_active_terms}). The available bounds do not,
	however, establish contraction in every case. We therefore repeated the identification on shorter windows $[t_0,t_0+\tau]$ to check the sufficient conditions for support recovery in Corollary~\ref{cor:method_support}. For each benchmark, we retained the original initial-state values and candidate library and generated noiseless terminal states from the analytical solution. For the Riccati equation (Case~1.3), we imposed the initial-state values at $t_0=1$ and evaluated $tx^2$ using absolute time so that its column in the initial-state library matrix was nonzero. The other six cases used $t_0=0$. For sparse identification, we used 128 equal integration steps per window and set $\lambda_{\mathrm{int}}=0$ and $\varepsilon_{\mathrm{sp}}=10^{-2}$.
	
	Table~\ref{tab:short_window_sparse_verification} reports a uniform lower bound $\underline{\sigma}_A$ on the smallest singular value of the discrete integral matrix over the coefficient ball of radius $R=0.1$, together with an upper bound $\bar\rho$ on the refined contraction factor $\rho_\star$. With $J_\tau=\tau^2e^{L\tau}/2\geq\int_0^\tau G_L(s)\,ds$, these bounds are
	\begin{equation}
		\underline{\sigma}_A=s_{\mathrm{ref}}-E_{\mathrm{ref}}-\sqrt N L_bB_bJ_\tau R-E_h,
		\qquad
		\bar\rho=\frac{\sqrt N L_\star B_bJ_\tau}{\underline{\sigma}_A}.
	\end{equation}
	We computed the reference integral matrix by composite trapezoidal quadrature along the analytical trajectories and reduced its computed smallest singular value by 0.1\% to obtain $s_{\mathrm{ref}}$. The three terms subtracted from $s_{\mathrm{ref}}$ account, via Weyl’s inequality, for the reference quadrature error, variation over the coefficient ball, and the uniform discretization error, respectively.
	
	\begin{table}[t]
		\centering
		\footnotesize
		\renewcommand{\arraystretch}{1.2}
		\setlength{\tabcolsep}{3pt}
		\caption{Short-window bounds for sparse identification.}
		\label{tab:short_window_sparse_verification}
		\begin{tabular*}{\textwidth}{@{\extracolsep{\fill}} l c c c@{}}
			\toprule
			Case & $\tau$ & $\underline{\sigma}_A$ & $\bar\rho$ \\
			\midrule
			1.1 & $0.02500$ & $1.52\times10^{-3}$ & $0$      \\
			1.2 & $0.01660$ & $2.33\times10^{-2}$ & $0.9449$ \\
			1.3 & $0.00563$ & $4.71\times10^{-3}$ & $0.9497$ \\
			2.1 & $0.00287$ & $5.99\times10^{-3}$ & $0.9463$ \\
			2.2 & $0.00187$ & $1.64\times10^{-3}$ & $0.9454$ \\
			3.1 & $0.00234$ & $5.70\times10^{-3}$ & $0.9460$ \\
			3.2 & $0.00102$ & $2.02\times10^{-3}$ & $0.9471$ \\
			\bottomrule
		\end{tabular*}
	\end{table}
	
	On all seven short windows, $\underline{\sigma}_A>0$ and $\bar\rho<1$, and the initialization, neighborhood invariance, and threshold conditions also hold. Starting from a trapezoidal coefficient estimate based on the endpoint data, each run recovered the true support at the first update and satisfied the coefficient error bound~\eqref{eq:method_sparse_error} at each of the 40 updates. For every benchmark, the active terms identified on the original observation window (Table~\ref{tab:identified_active_terms}) matched those recovered under the verified short-window conditions.
	
	\subsection{Continuous trajectory reconstruction}\label{sec3.5}
\begin{figure}[p]
		\centering
		\trajectorypanel{0.32}{a}{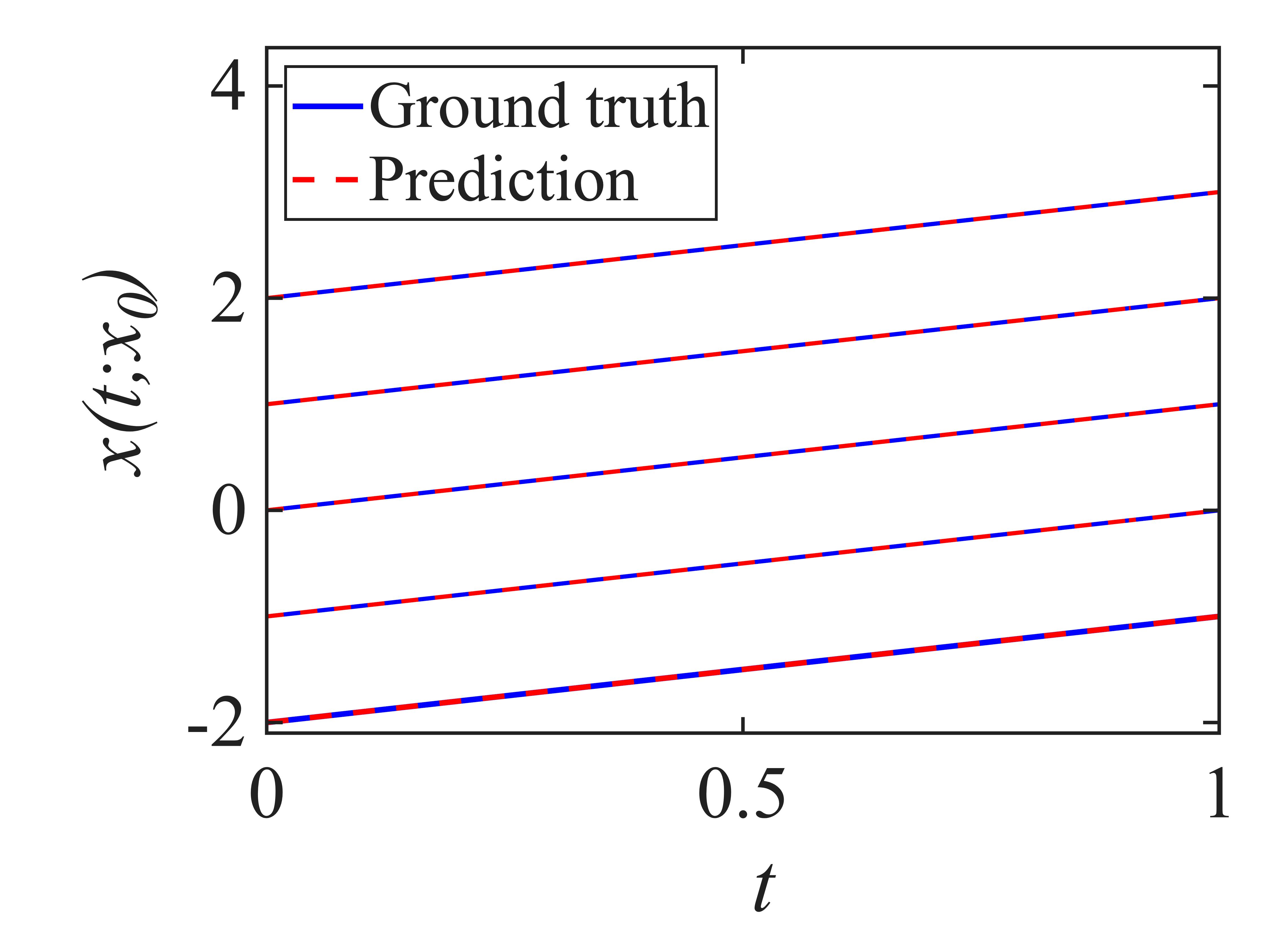}\hfill%
		\trajectorypanel{0.32}{b}{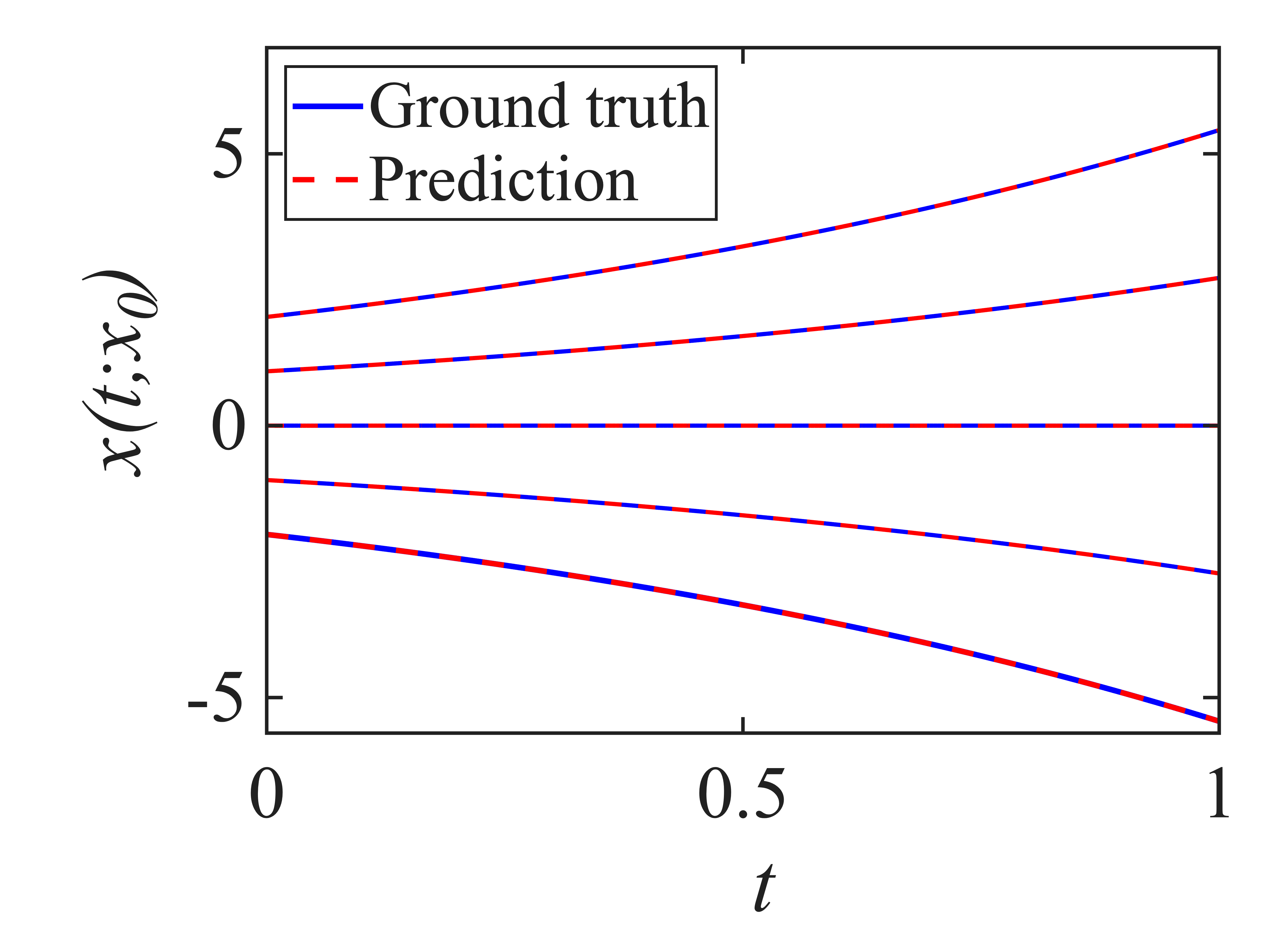}\hfill%
		\trajectorypanel{0.32}{c}{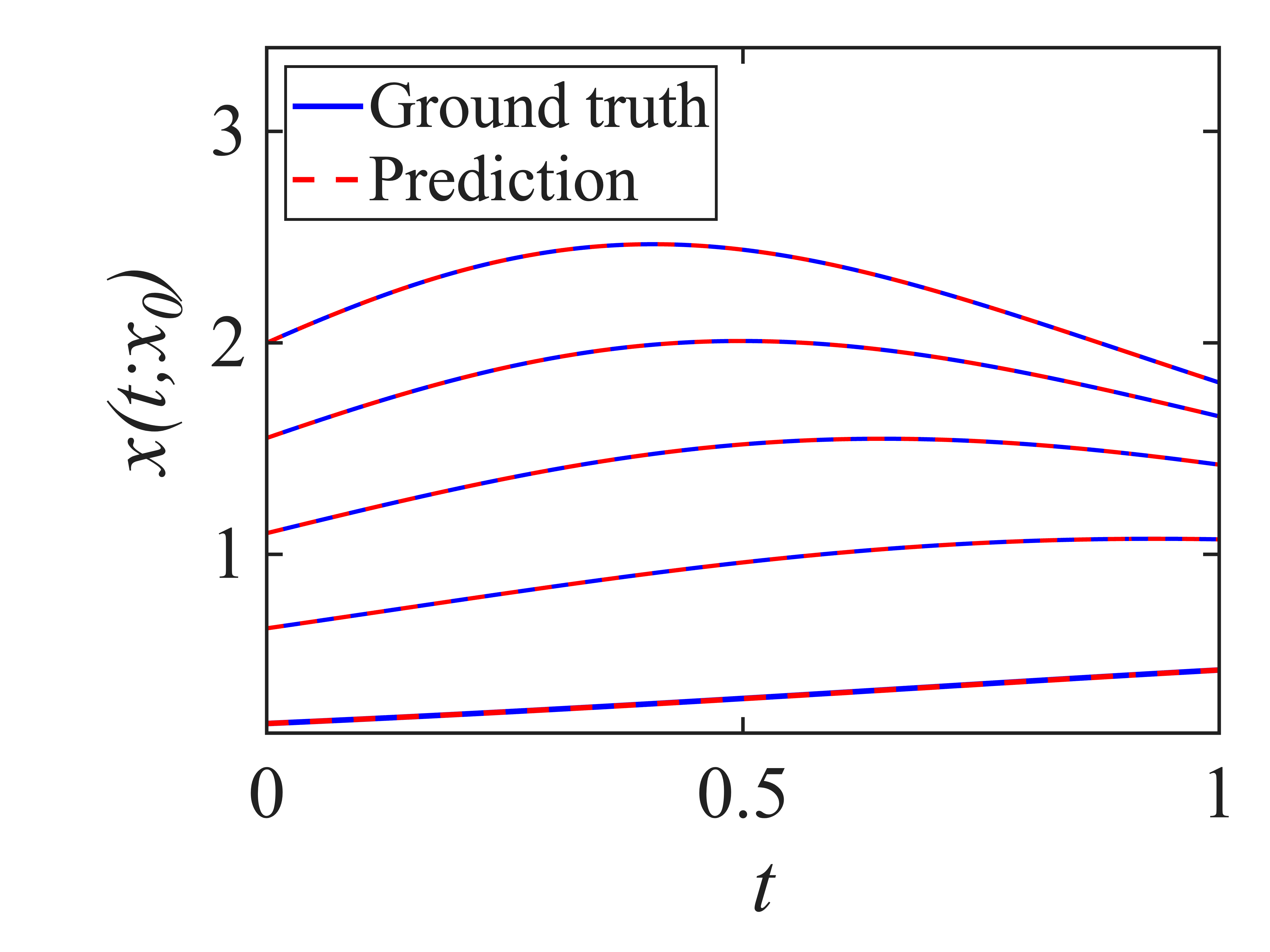}%
		\par\vspace{2mm}
		\trajectorypanel{0.32}{d}{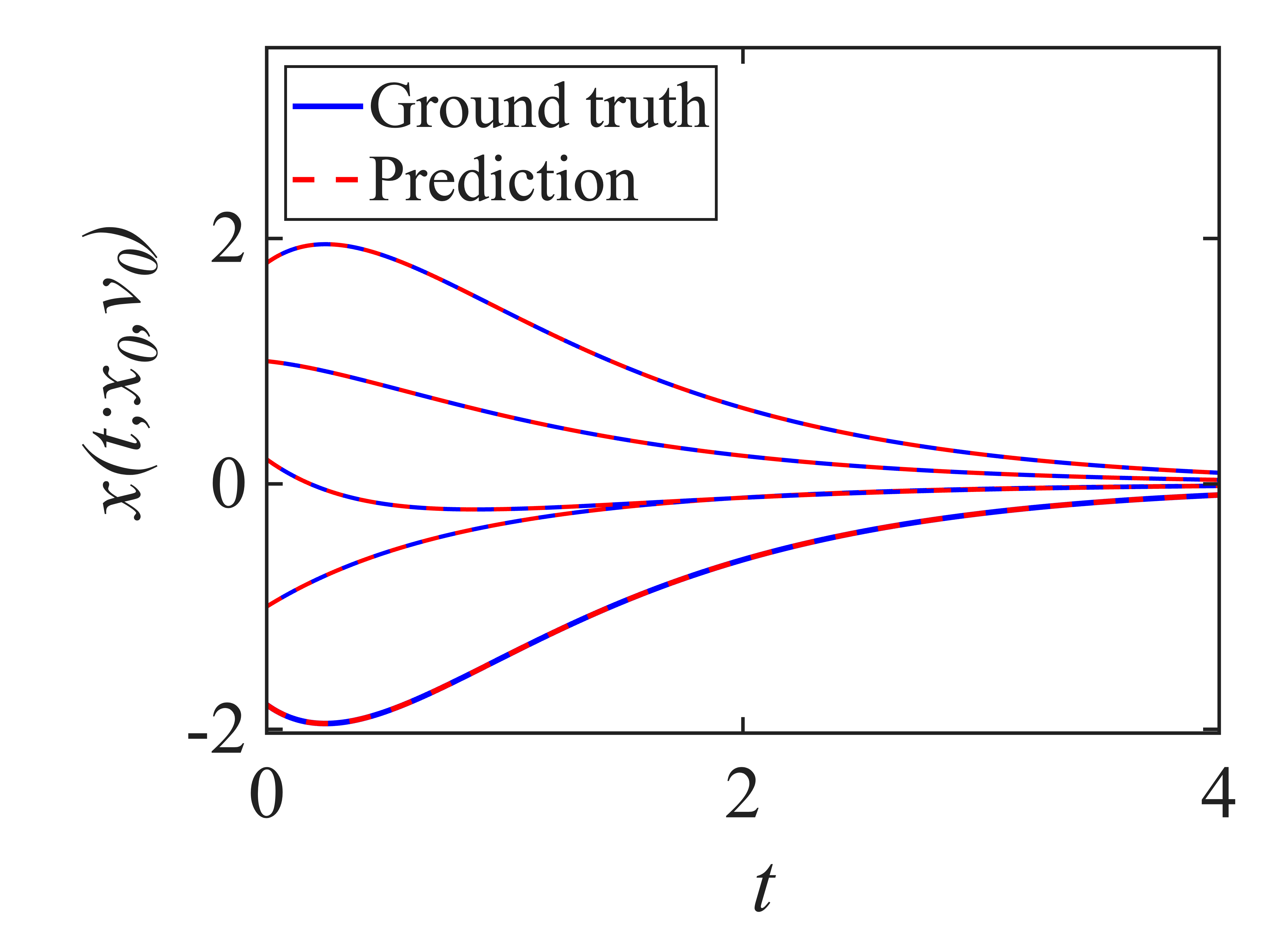}\hfill%
		\trajectorypanel{0.32}{e}{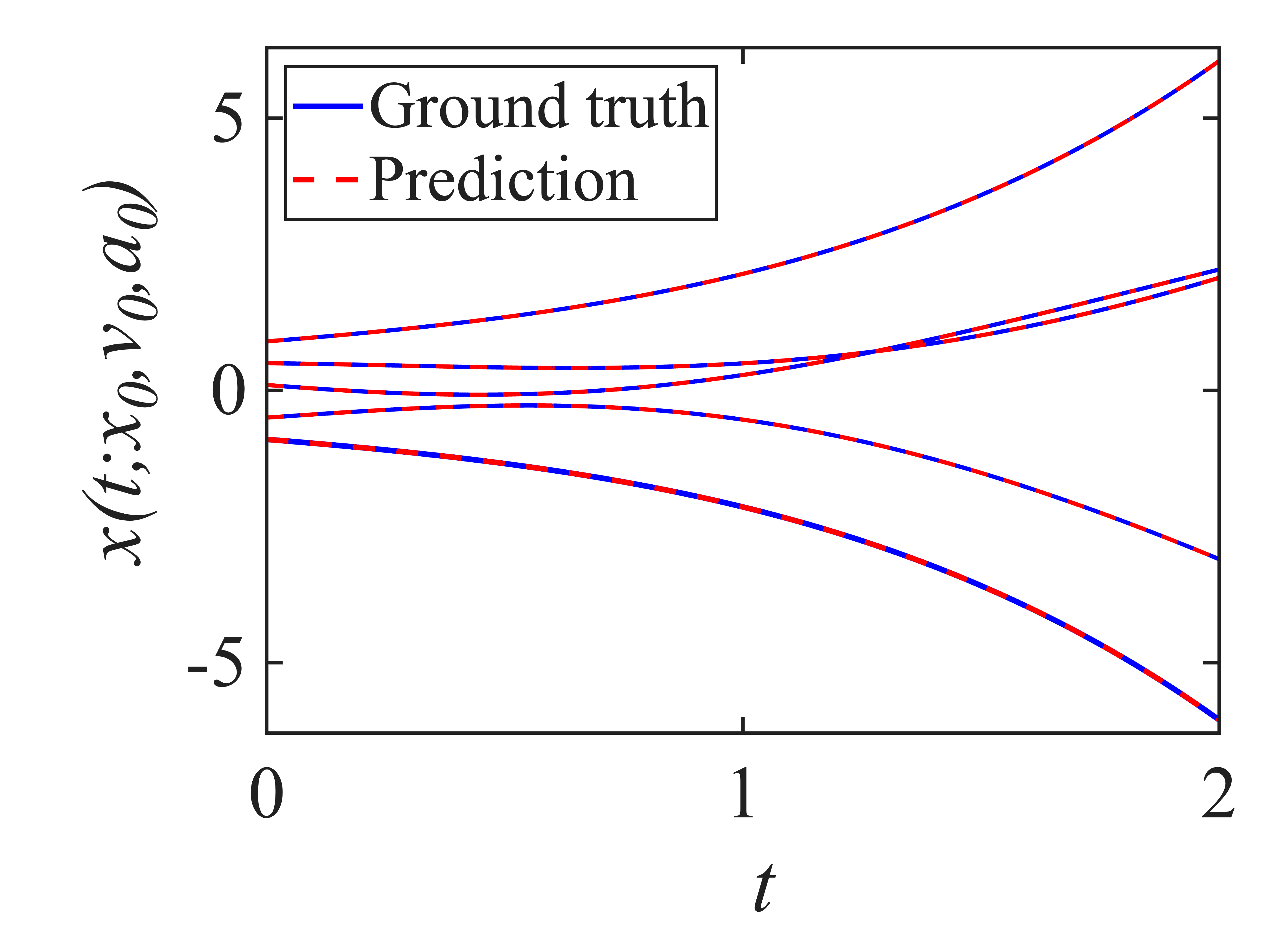}\hfill%
		\trajectorypanel{0.32}{f}{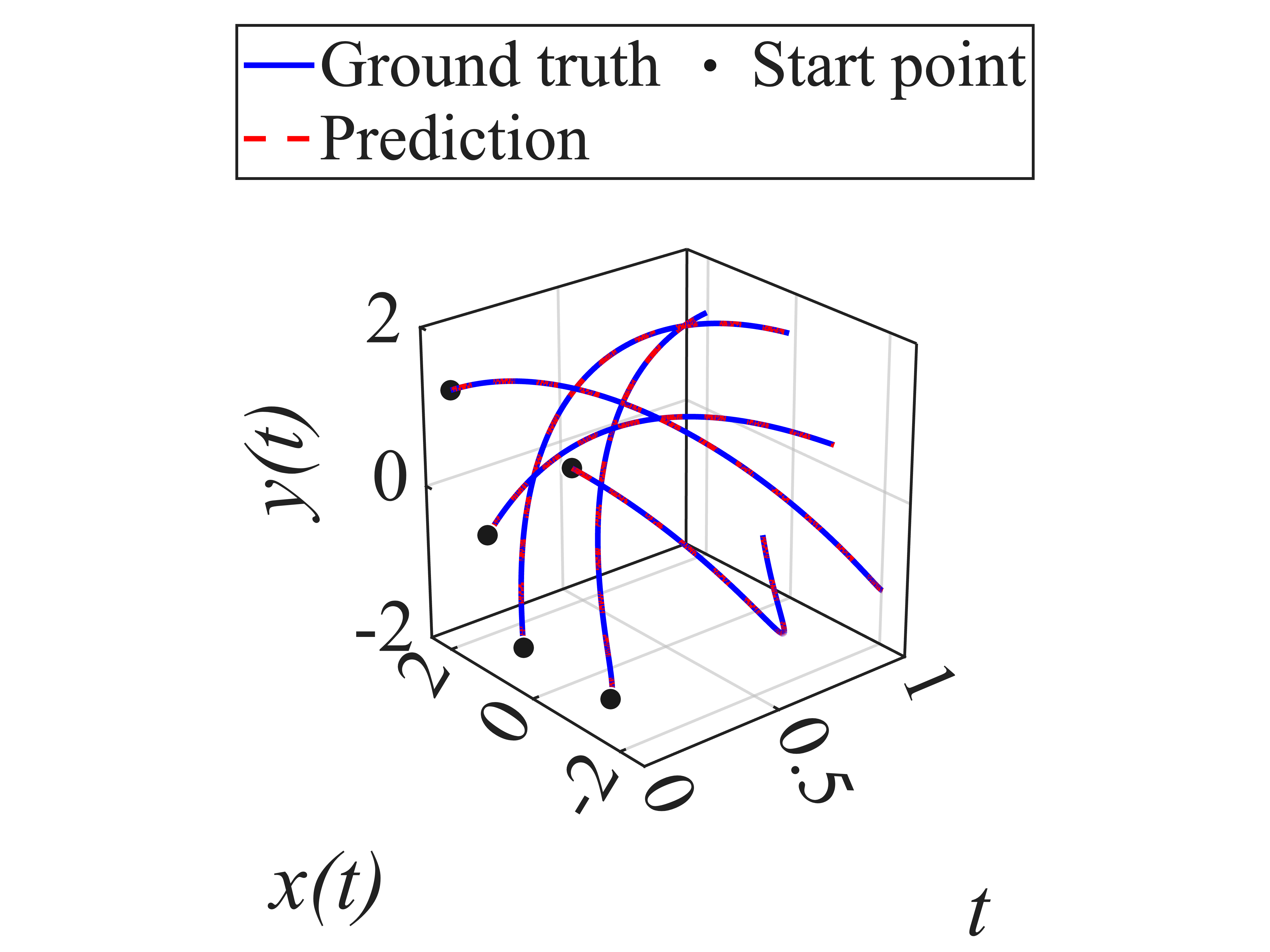}%
		\par\vspace{2mm}
		\trajectorypanel{0.32}{g}{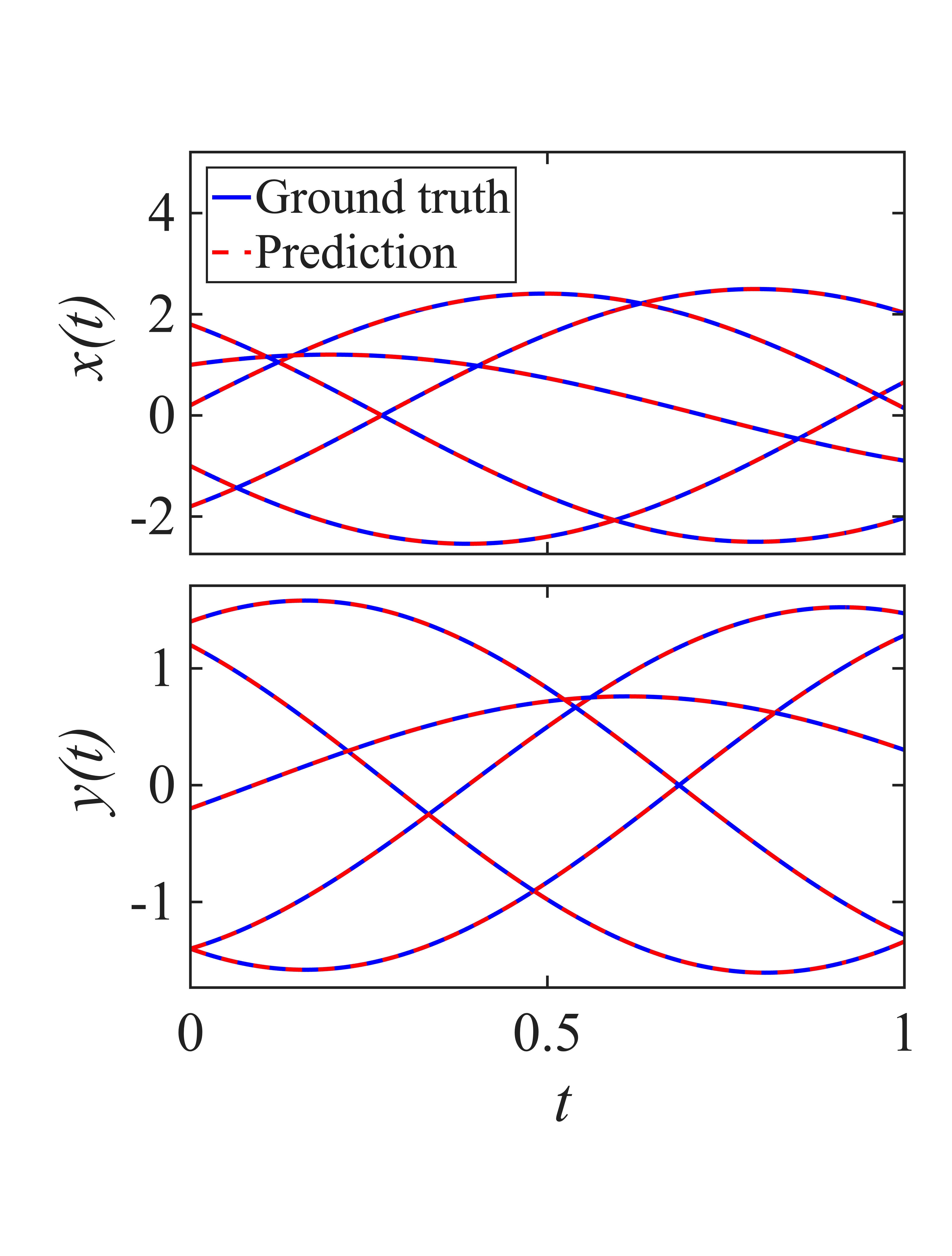}\hfill%
		\trajectorypanel{0.32}{h}{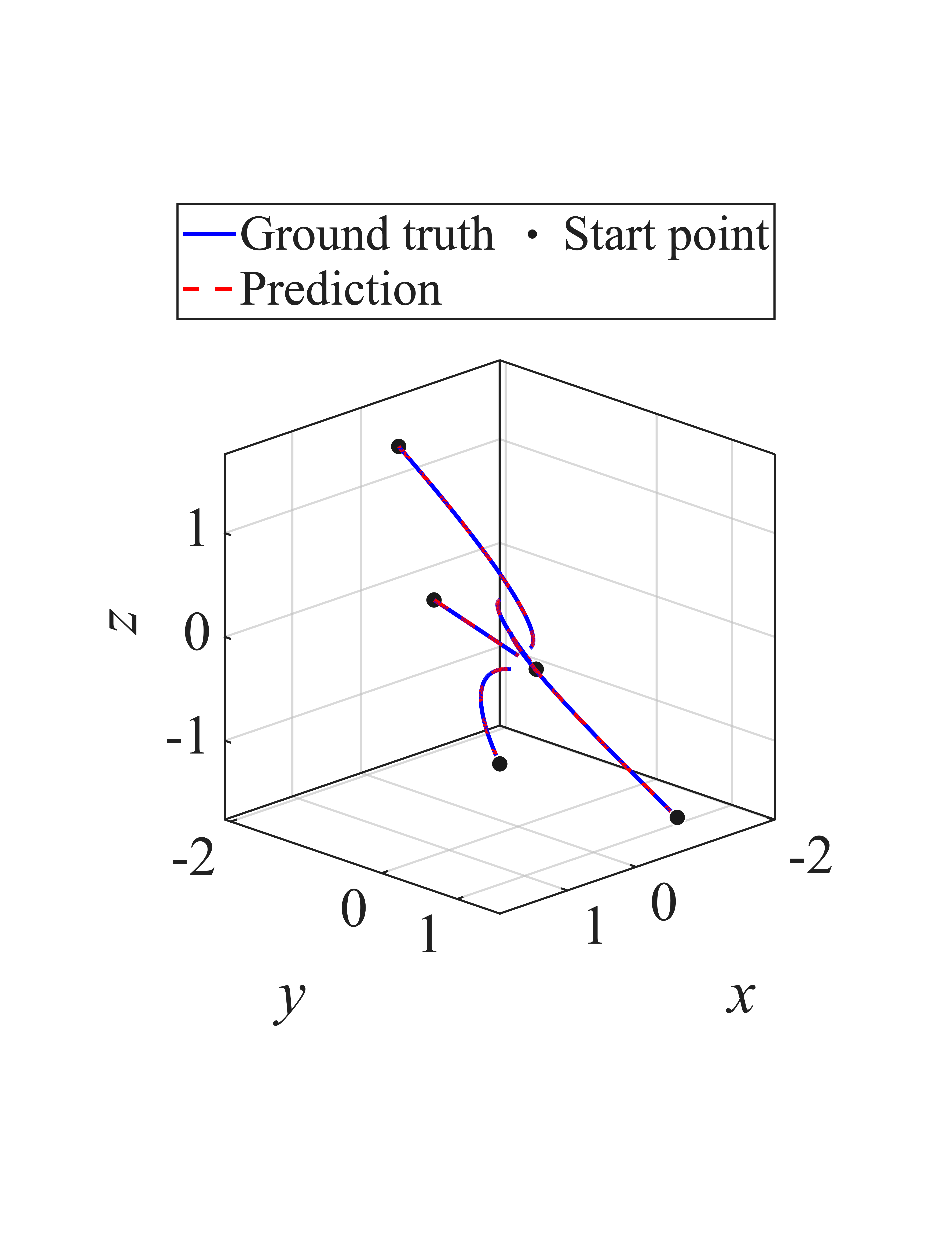}\hfill%
		\trajectorypanel{0.32}{i}{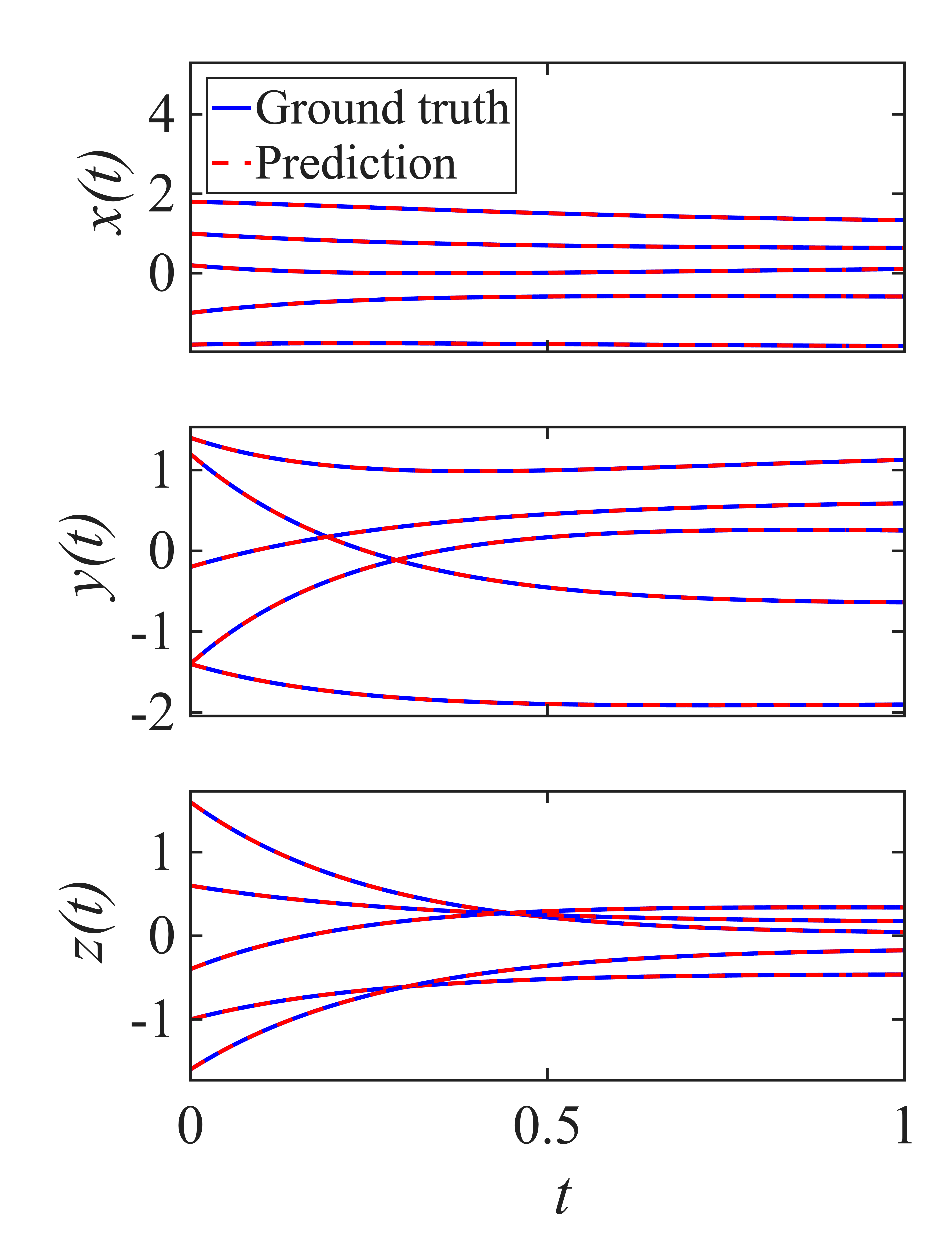}%
		\caption{Trajectory reconstruction within the observation intervals. Panels (a)--(e) show Cases~1.1, 1.2, 1.3, 2.1, and 2.2, respectively. Panels (f) and (h) show trajectories for Cases~3.1 in $(t,x,y)$ space and 3.2 in $(x,y,z)$ space, respectively. Panels (g) and (i) show the corresponding component time histories. Solid blue curves show analytical reference solutions, and dashed red curves show joint-estimation predictions. Black dots in (f) and (h) mark initial states.}
		\label{fig:reconstruction_all}
	\end{figure}

	The preceding analysis provides a quantitative assessment of structural recovery, coefficient accuracy, and internal state prediction errors. We now compare continuous trajectories to further illustrate the reconstruction performance. Figure~\ref{fig:reconstruction_all} compares predictions from the jointly estimated networks with analytical reference solutions over the original observation intervals. The predicted trajectories reproduce the growth, decay, and oscillations of the scalar benchmarks and capture both the trajectory geometry and the component time histories of the coupled systems. 
	
	Overall, these results indicate that, for the initial conditions and observation intervals shown, the method can accurately reconstruct the unobserved internal evolution using only endpoint observations and constraints from the governing equations.
	
	\section{Prediction extrapolation tests}\label{sec4}
	In this section, we construct surrogate models by separately extending the initial-condition and time domains, starting from the jointly estimated models. Each surrogate is trained using the original paired endpoint data and physics collocation points added in the extended domain, without introducing additional terminal observations or updating the equation coefficients.
	
	\begin{figure}[p]
		\centering
		\trajectorypanel{0.32}{a}{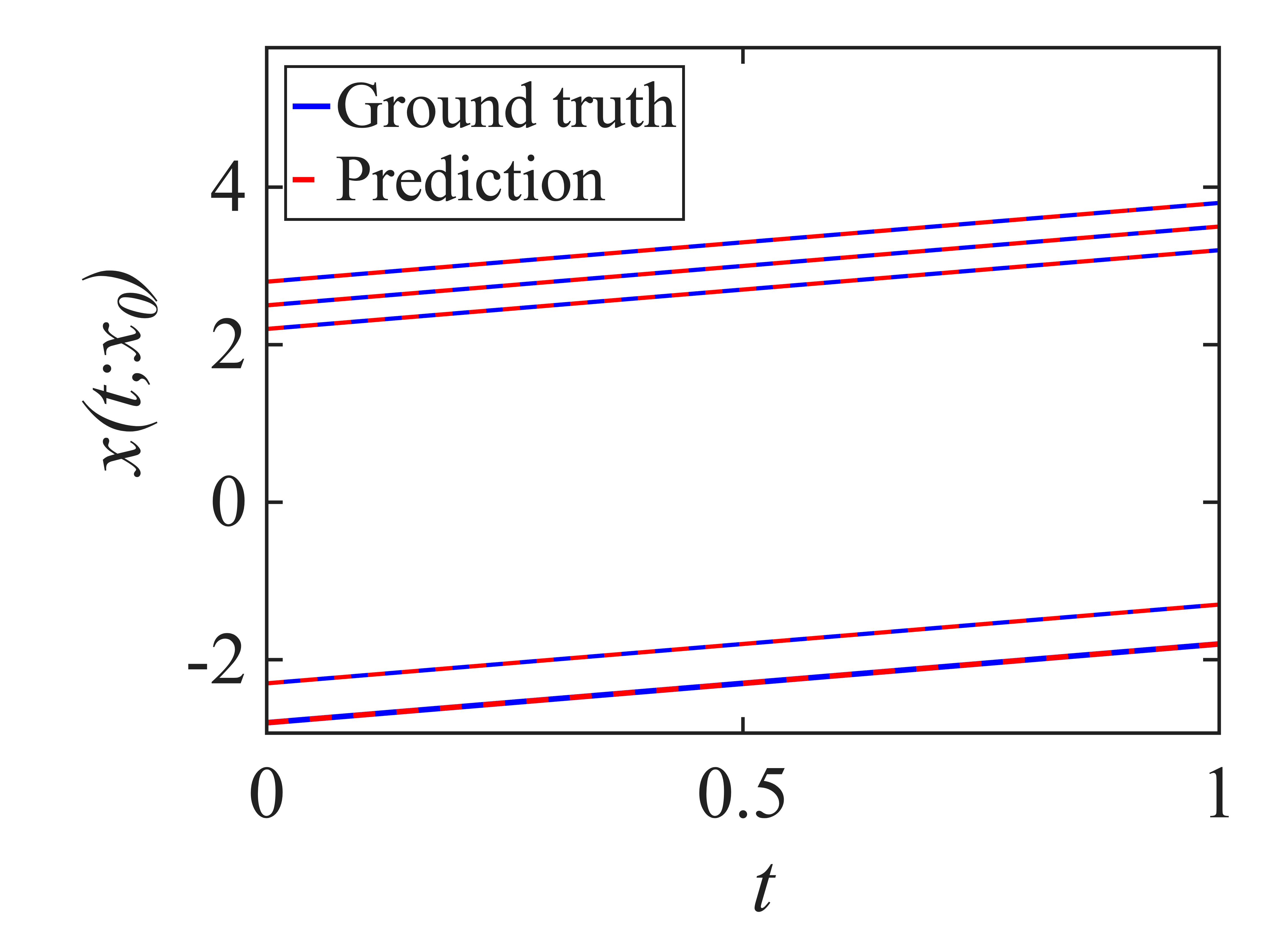}\hfill%
		\trajectorypanel{0.32}{b}{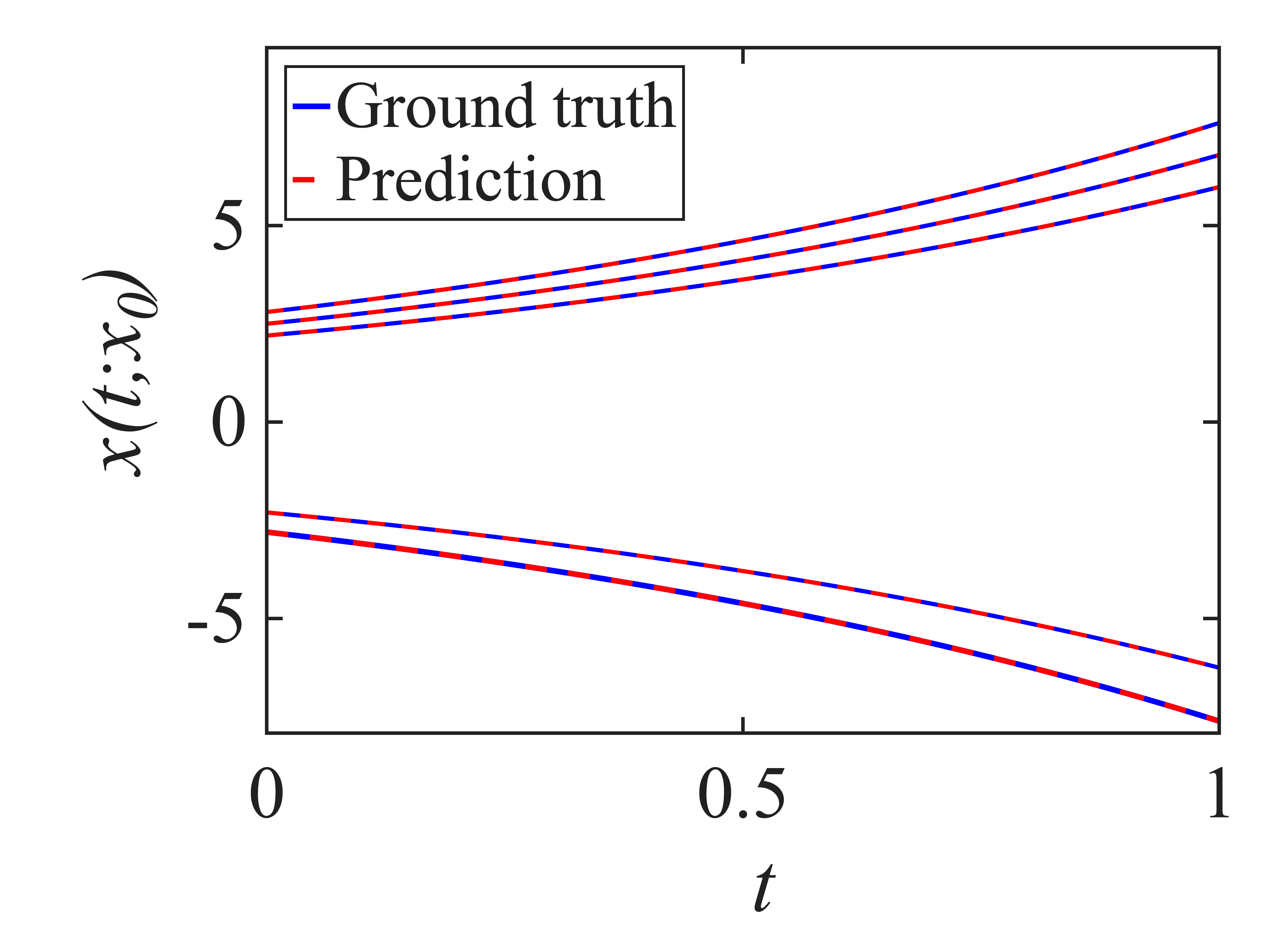}\hfill%
		\trajectorypanel{0.32}{c}{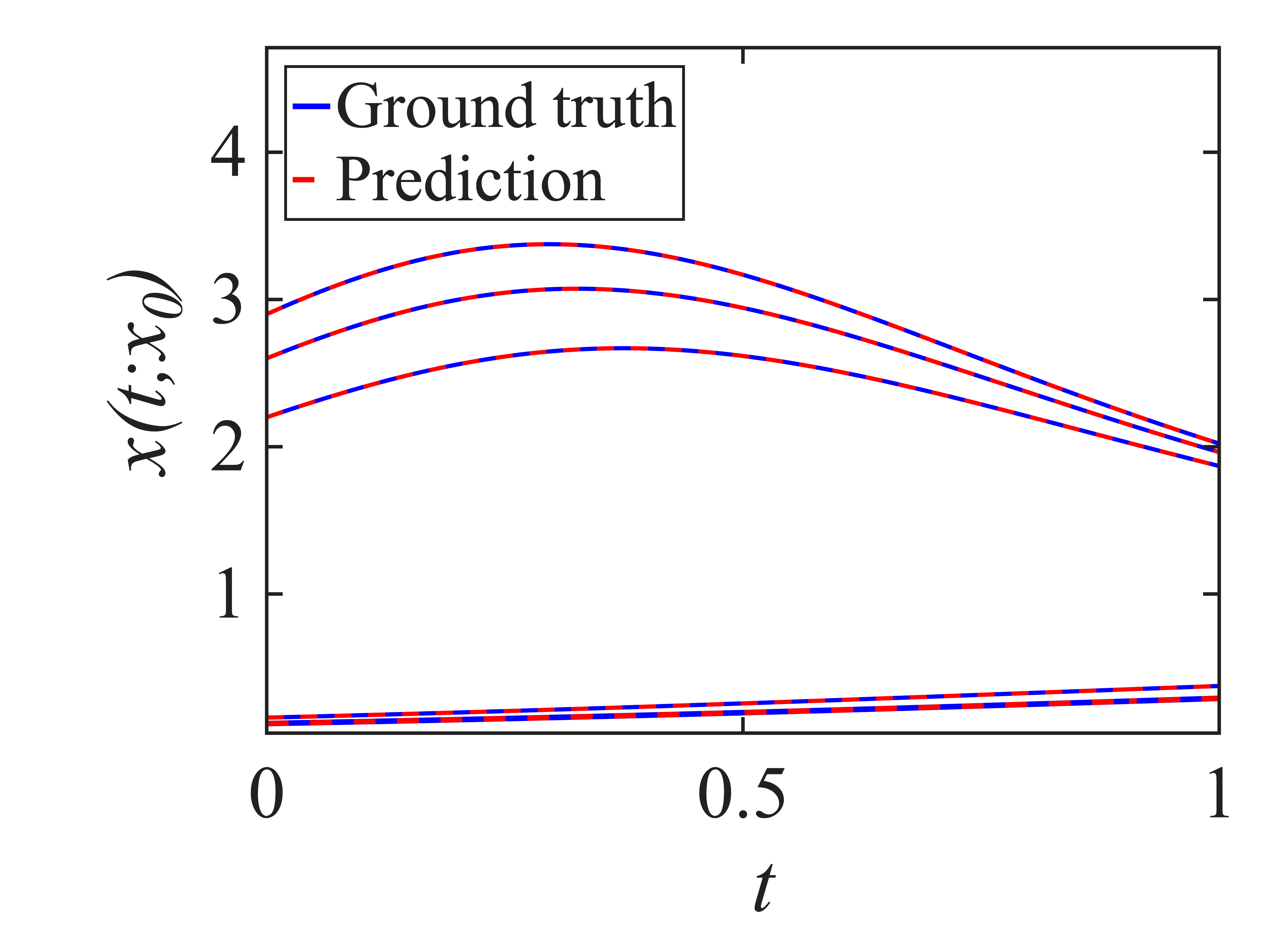}%
		\par\vspace{2mm}
		\trajectorypanel{0.32}{d}{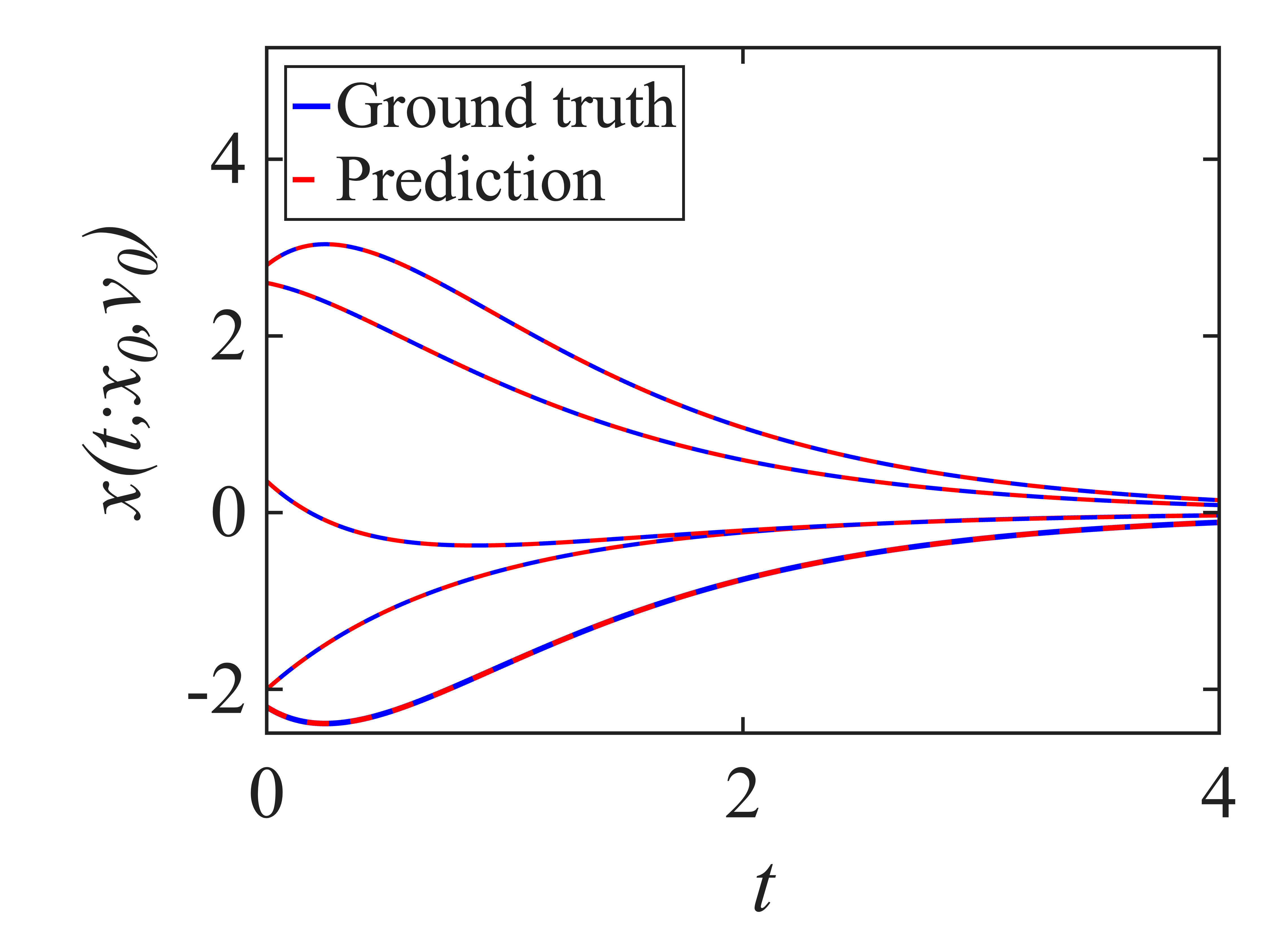}\hfill%
		\trajectorypanel{0.32}{e}{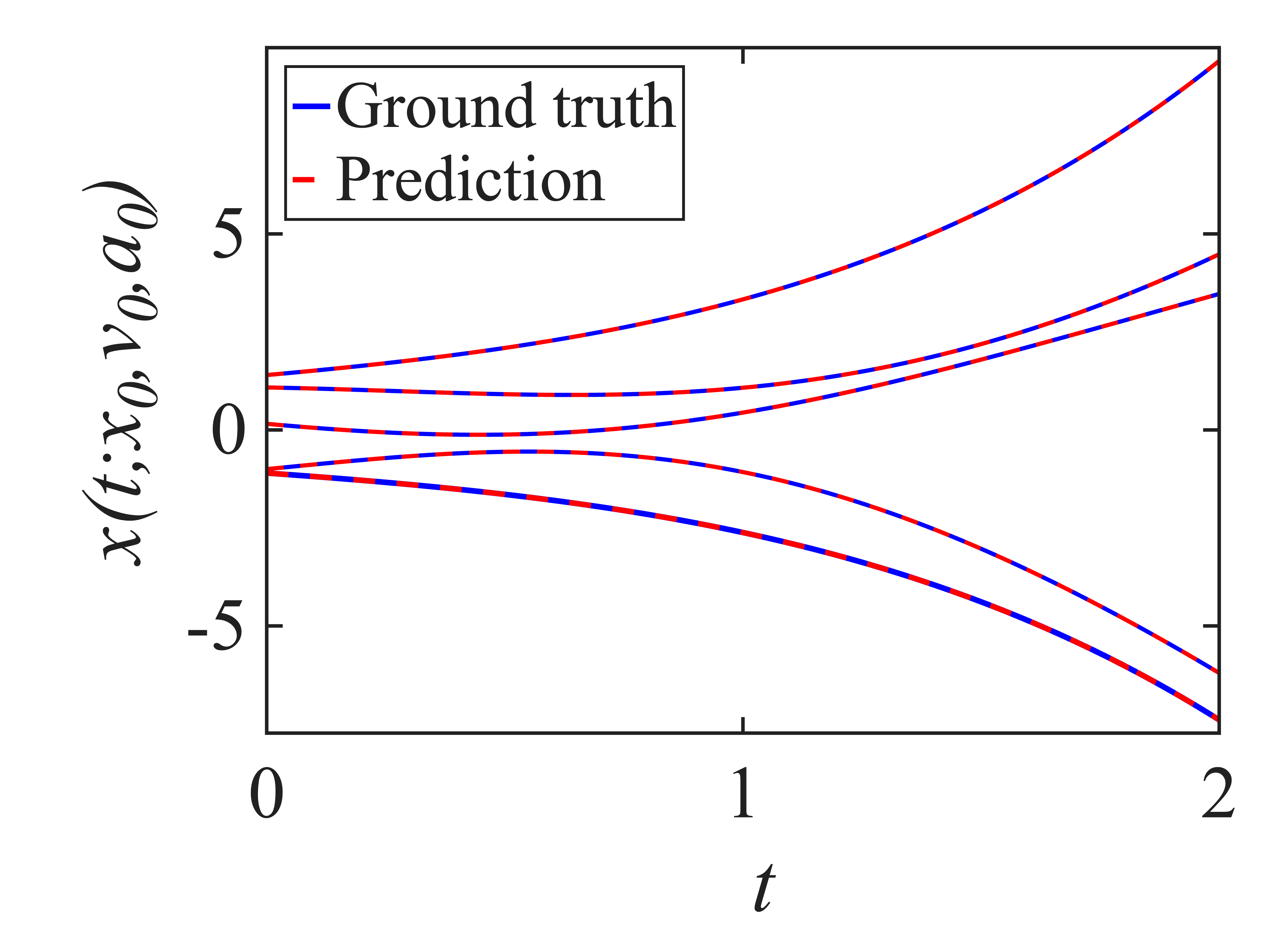}\hfill%
		\trajectorypanel{0.32}{f}{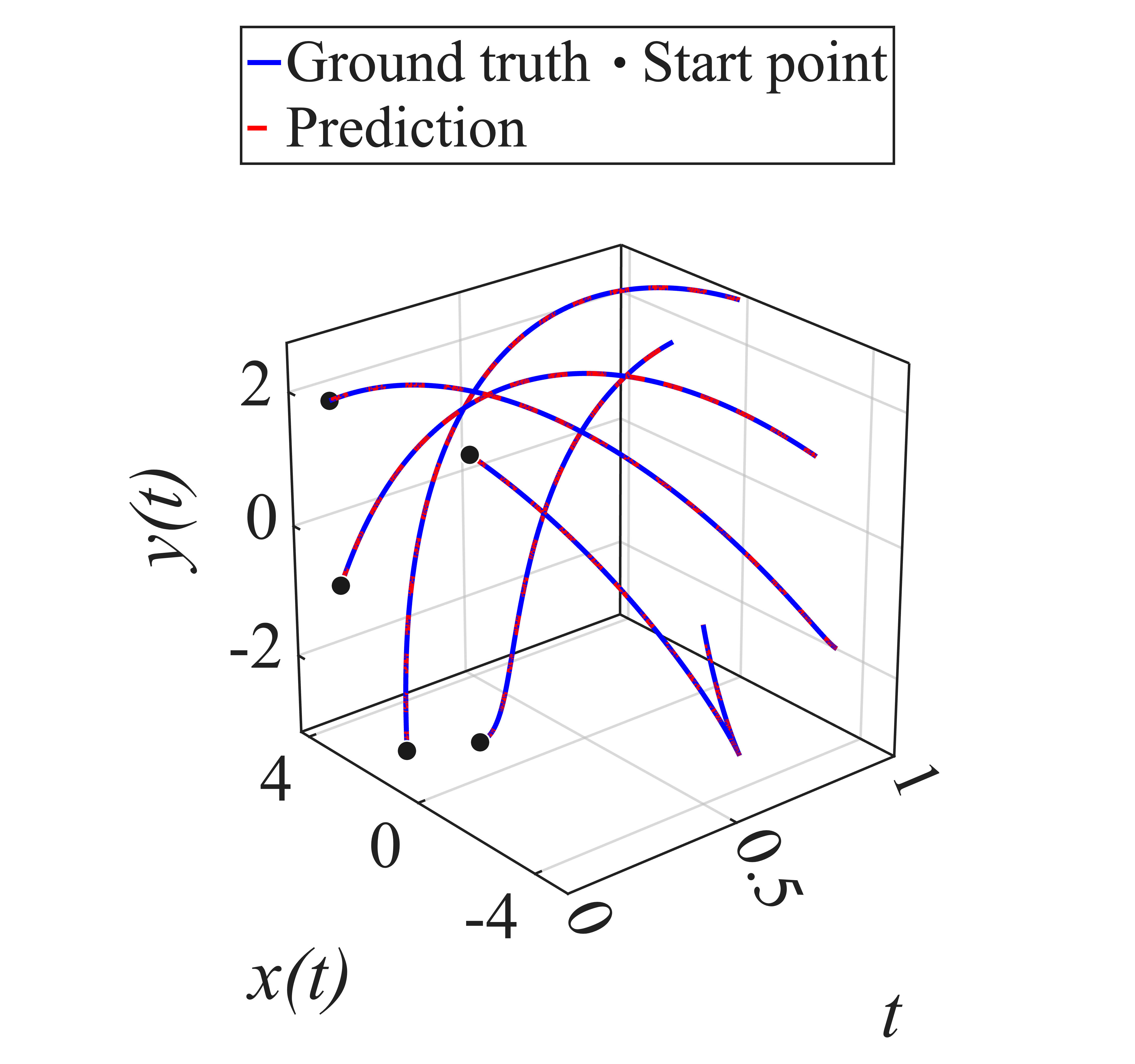}%
		\par\vspace{2mm}
		\trajectorypanel{0.32}{g}{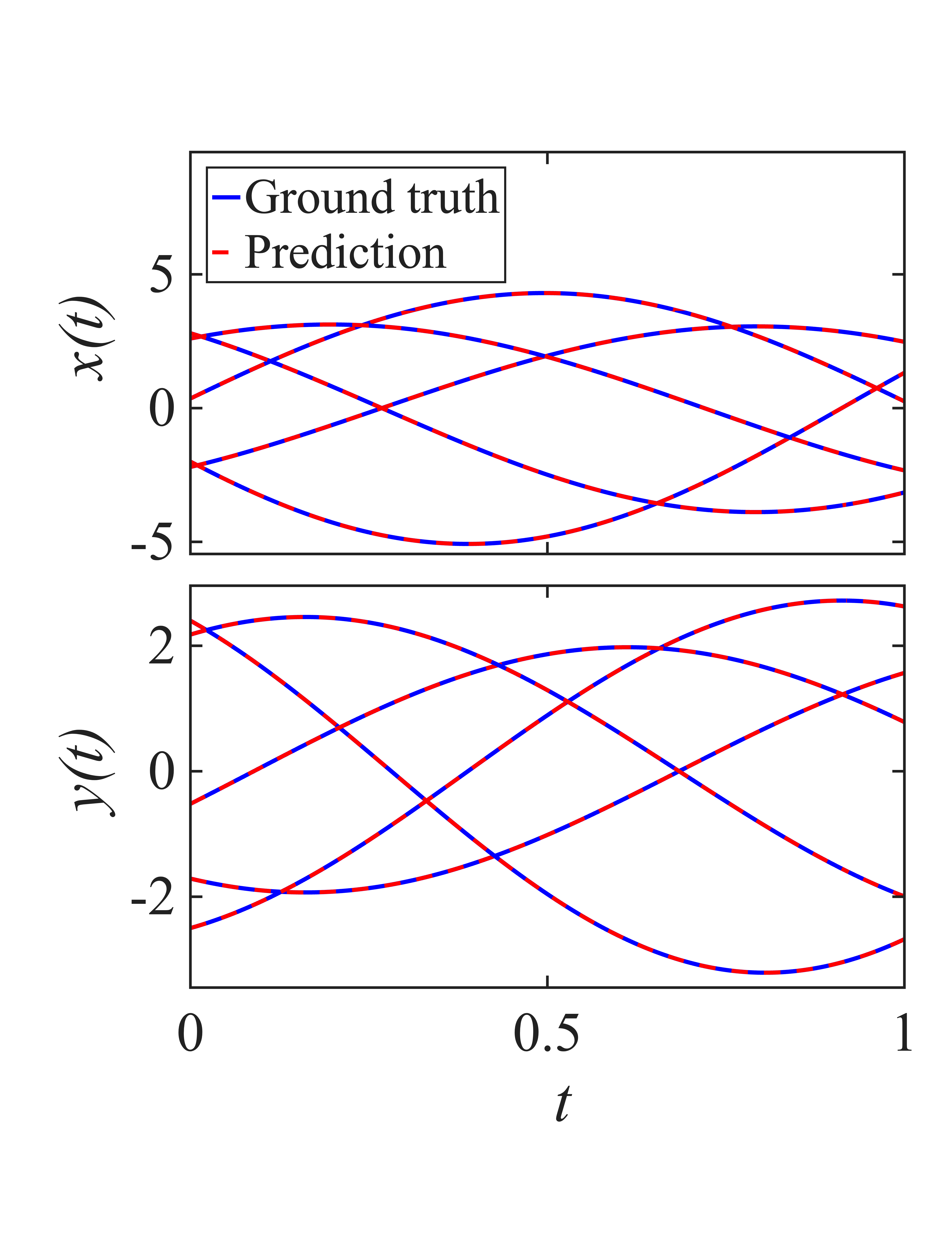}\hfill%
		\trajectorypanel{0.32}{h}{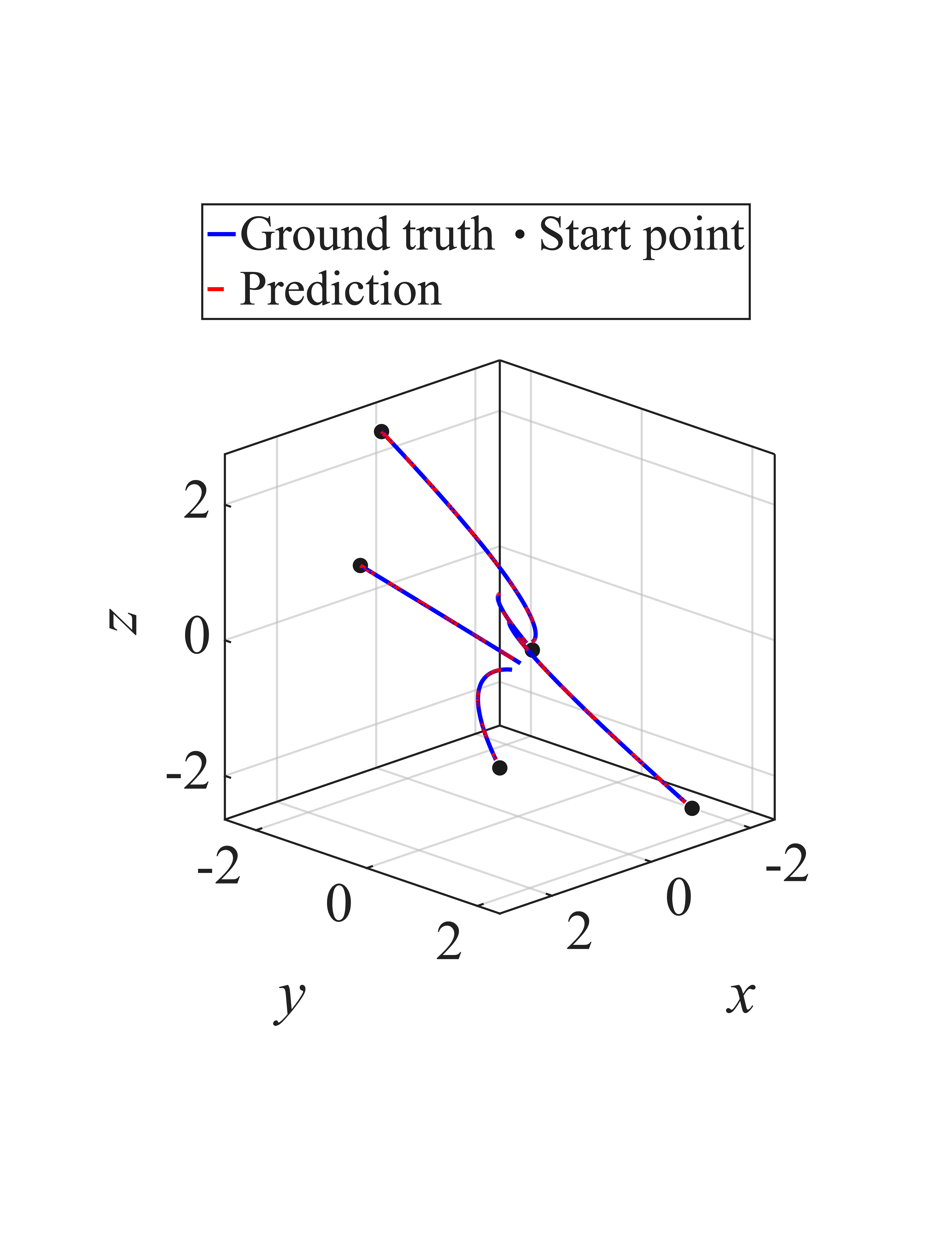}\hfill%
		\trajectorypanel{0.32}{i}{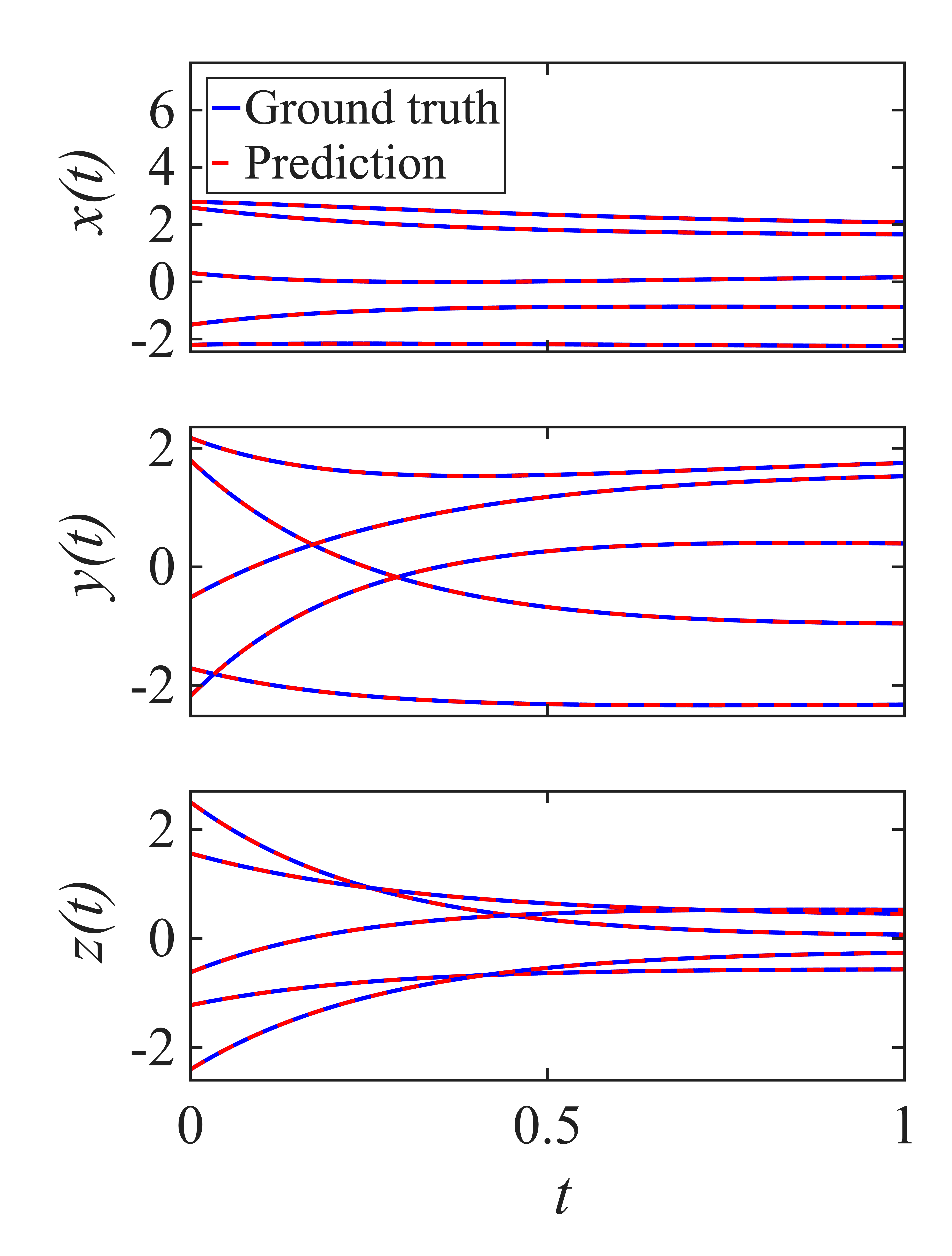}%
		\caption{Trajectory prediction for initial states outside the observed range. Panels (a)--(e) show Cases~1.1, 1.2, 1.3, 2.1, and 2.2, respectively. Panels (f) and (h) show trajectories for Cases~3.1 in $(t,x,y)$ space and 3.2 in $(x,y,z)$ space, respectively. Panels (g) and (i) show the corresponding component time histories. Solid blue curves show reference solutions, and dashed red curves show surrogate predictions. Black dots in (f) and (h) mark initial states.}
		\label{fig:generalization_extrapolation}
	\end{figure}
	
	\begin{figure}[p]
		\centering
		\trajectorypanel{0.32}{a}{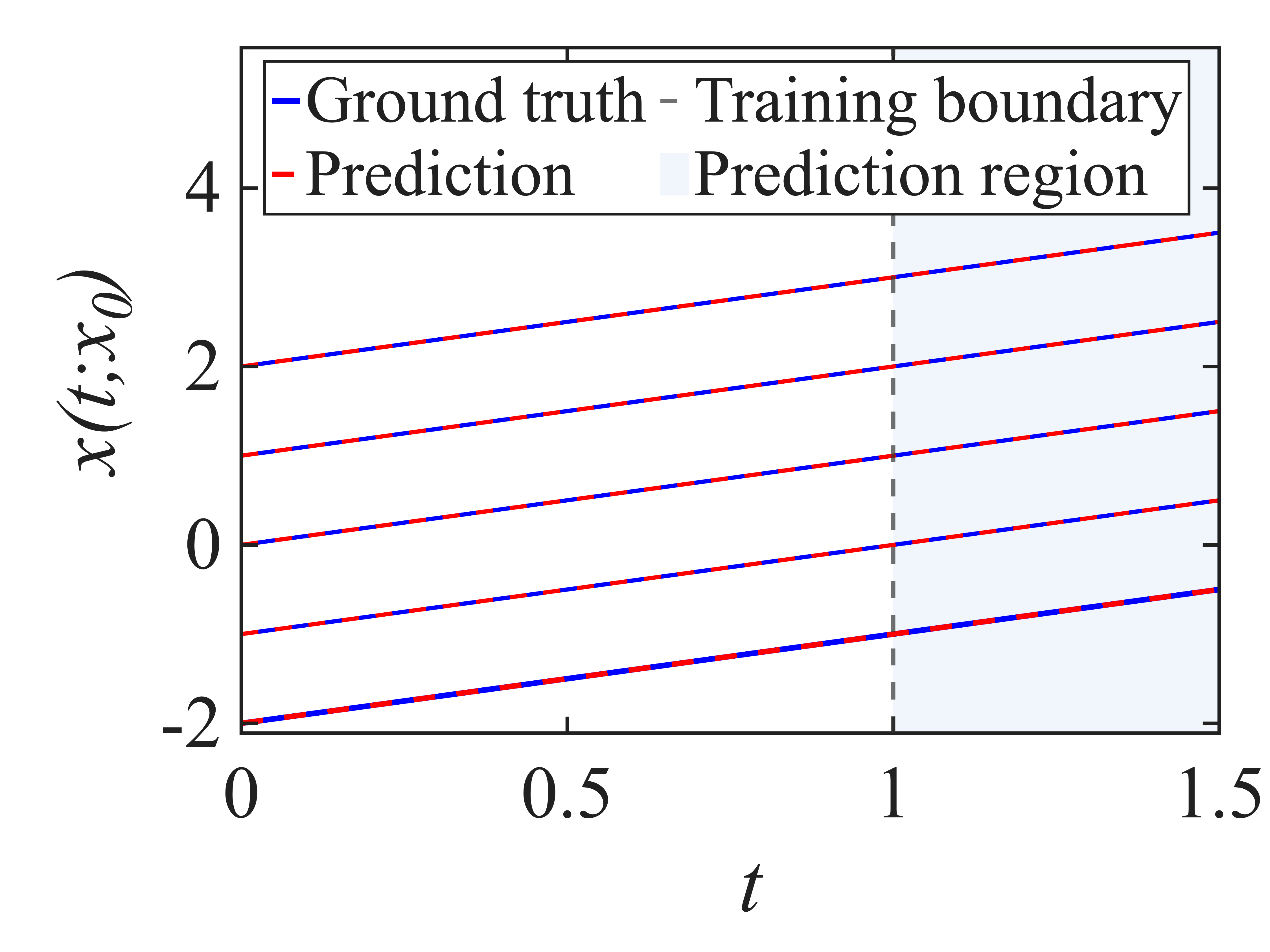}\hfill%
		\trajectorypanel{0.32}{b}{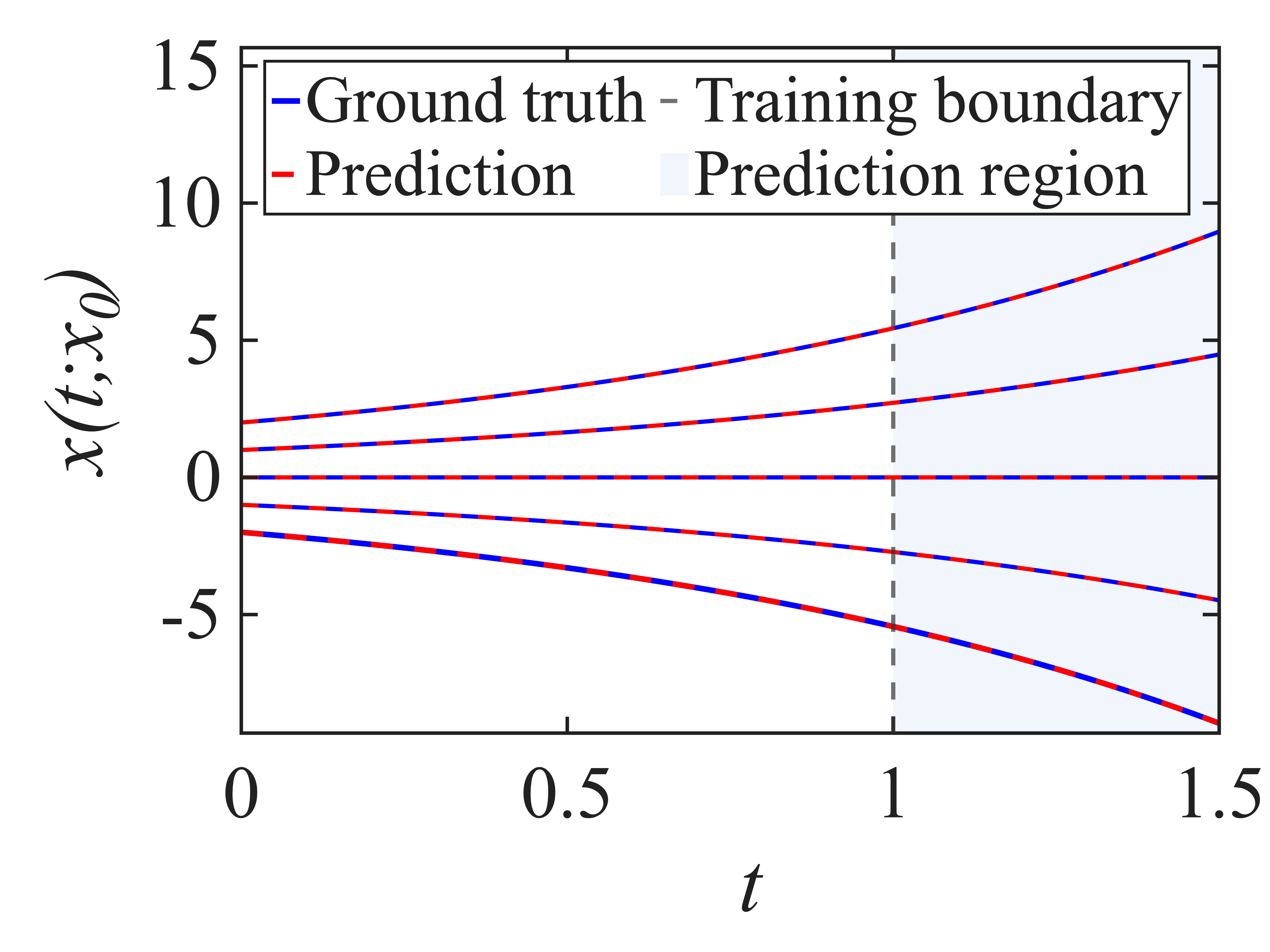}\hfill%
		\trajectorypanel{0.32}{c}{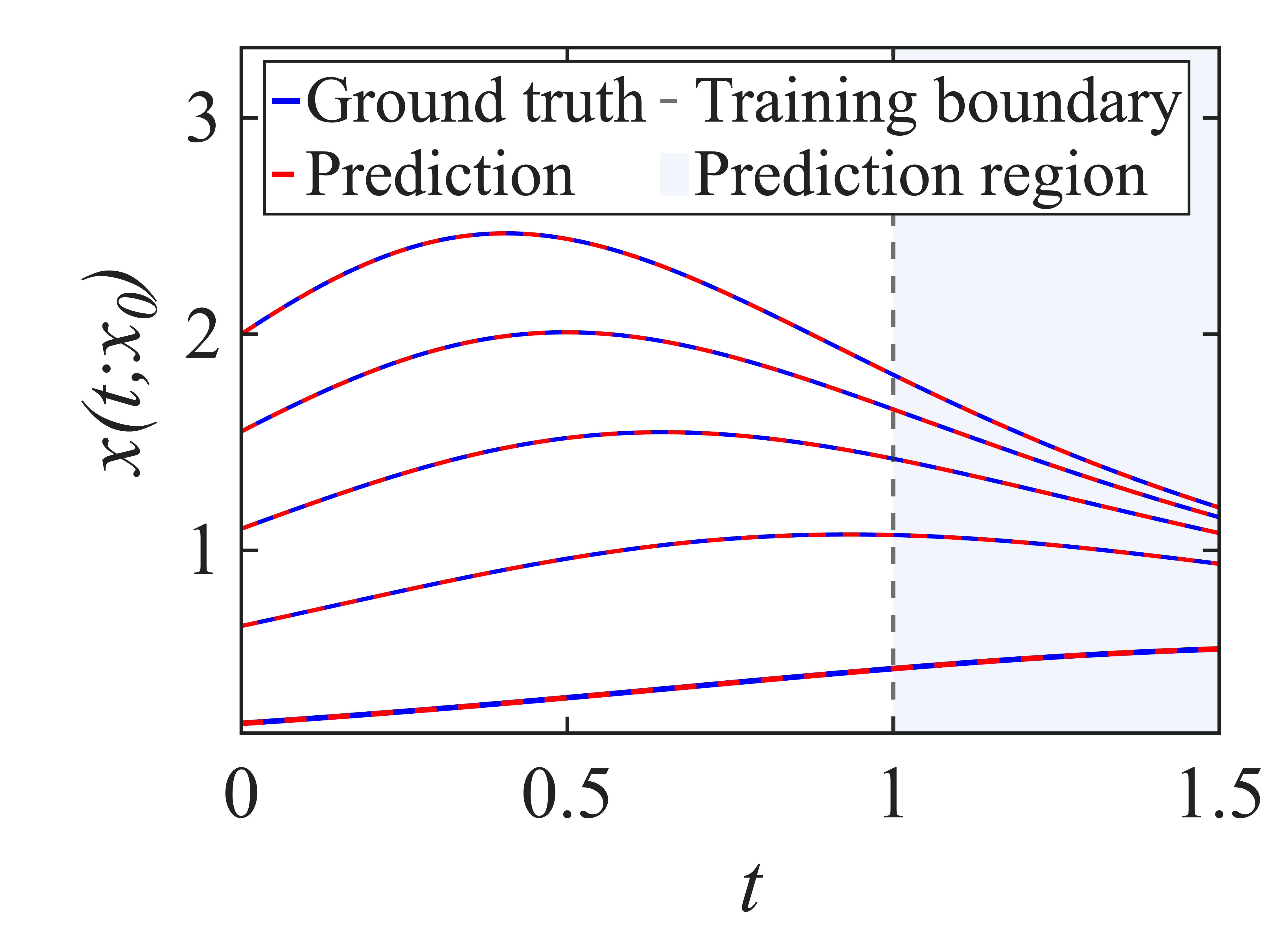}%
		\par\vspace{2mm}
		\trajectorypanel{0.32}{d}{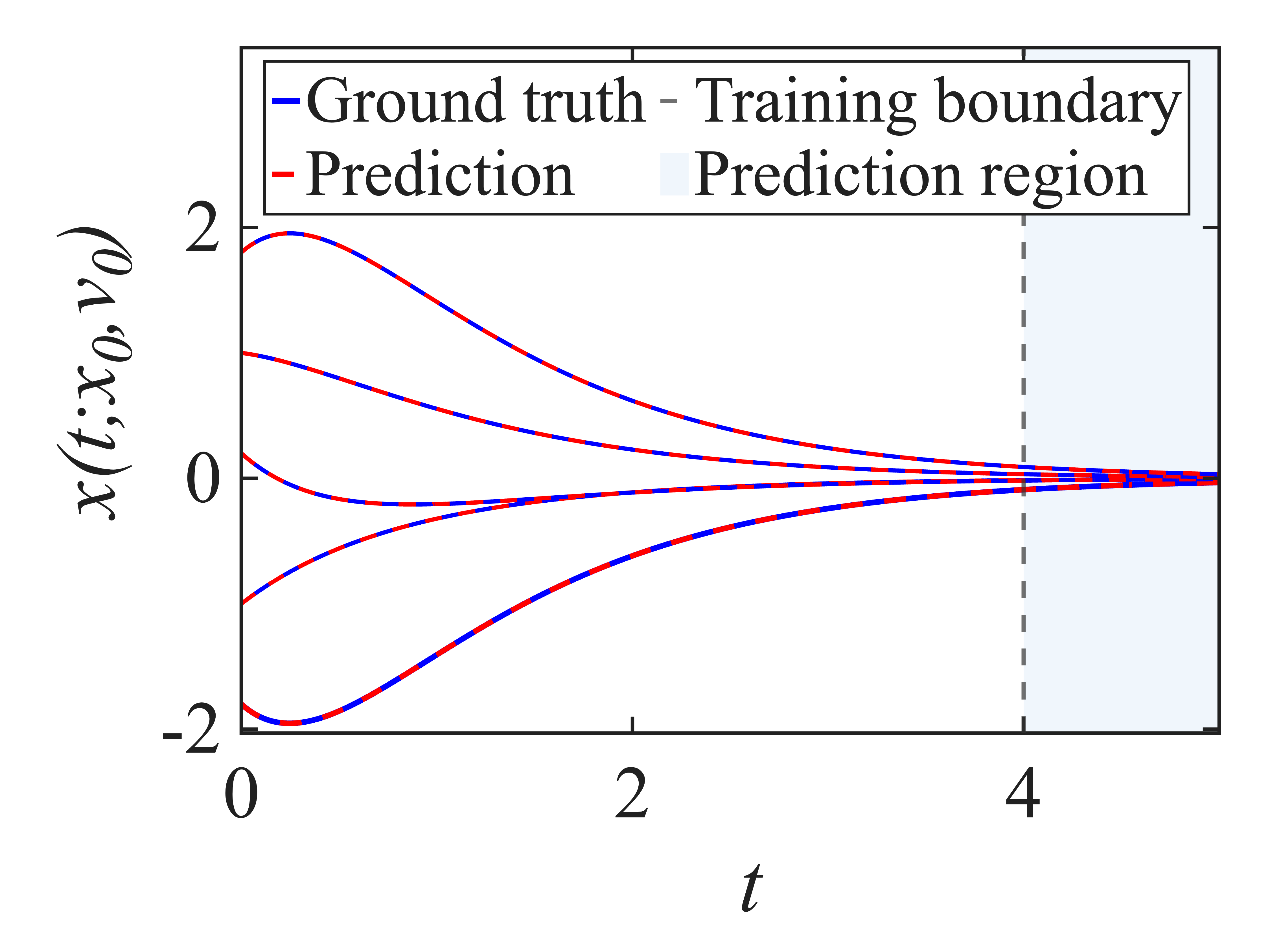}\hfill%
		\trajectorypanel{0.32}{e}{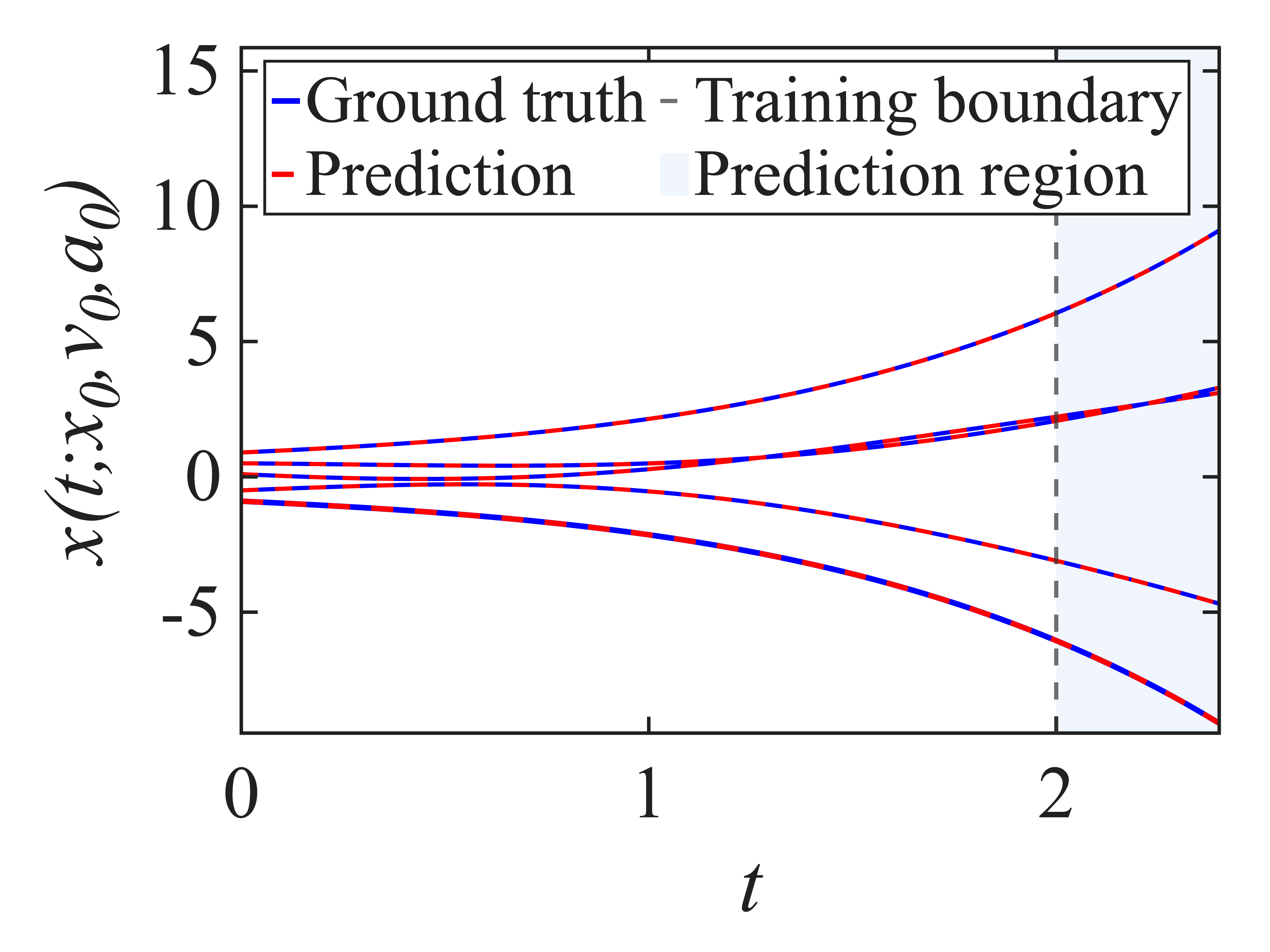}\hfill%
		\trajectorypanel{0.32}{f}{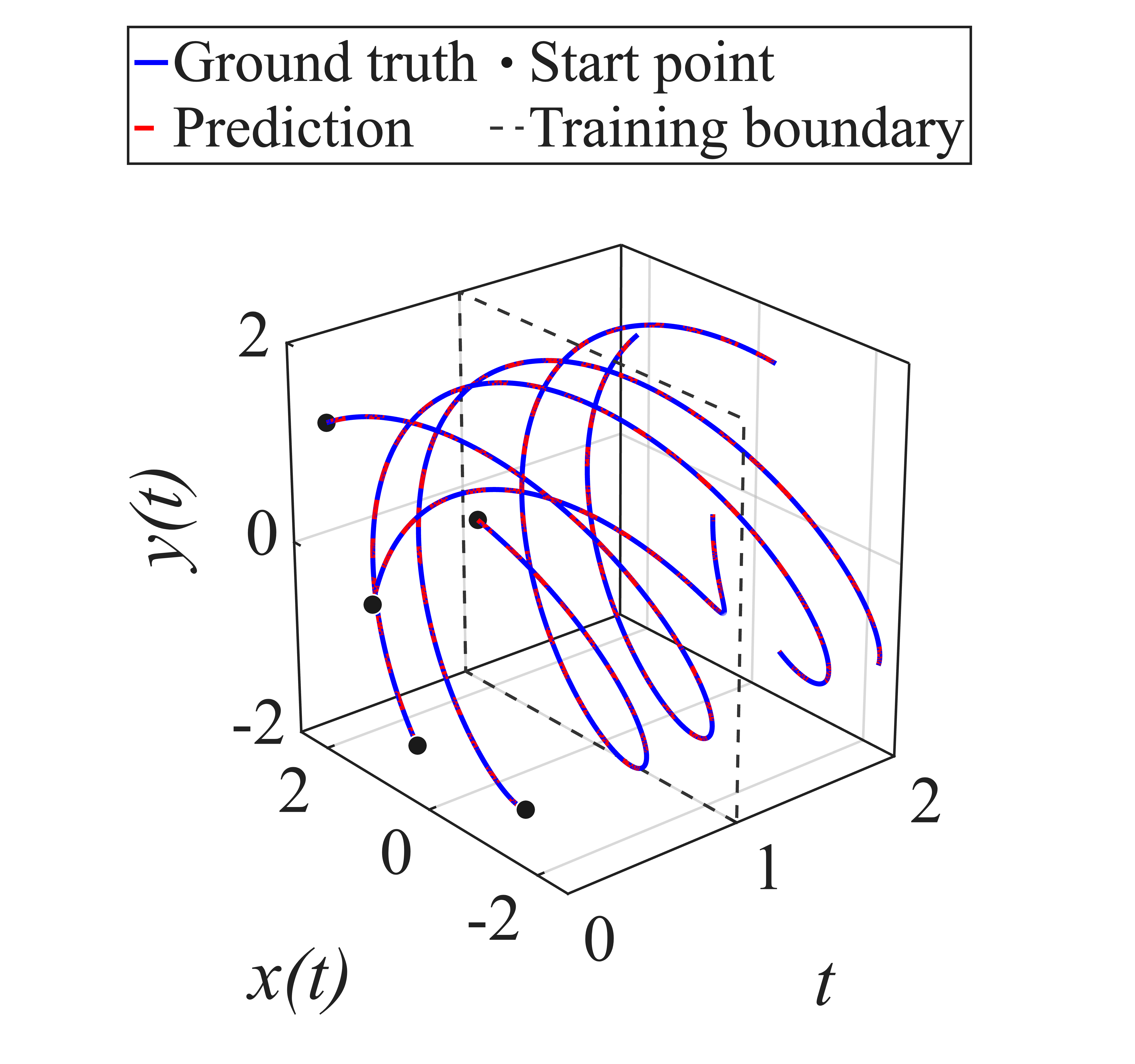}%
		\par\vspace{2mm}
		\trajectorypanel{0.32}{g}{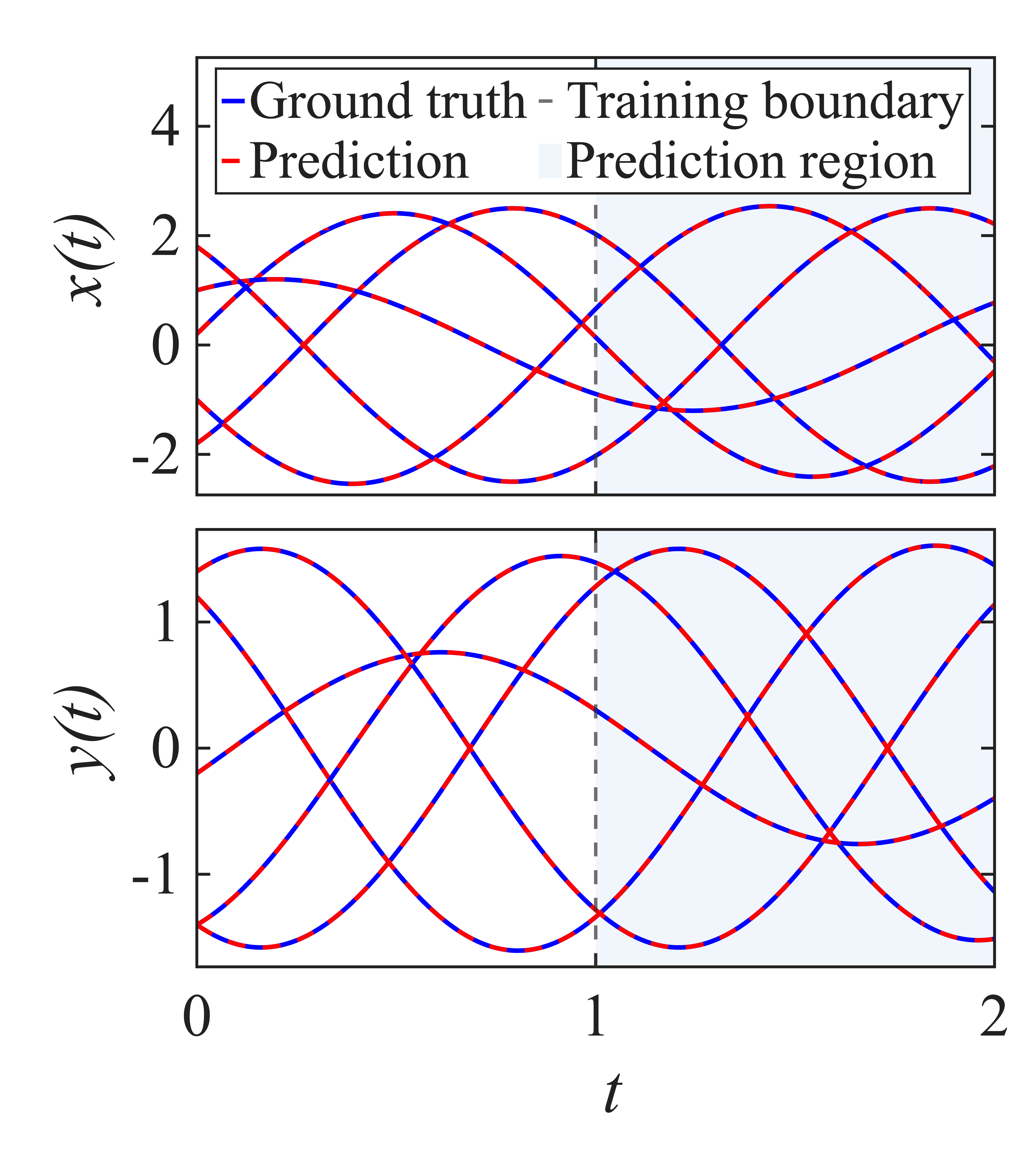}\hfill%
		\trajectorypanel{0.32}{h}{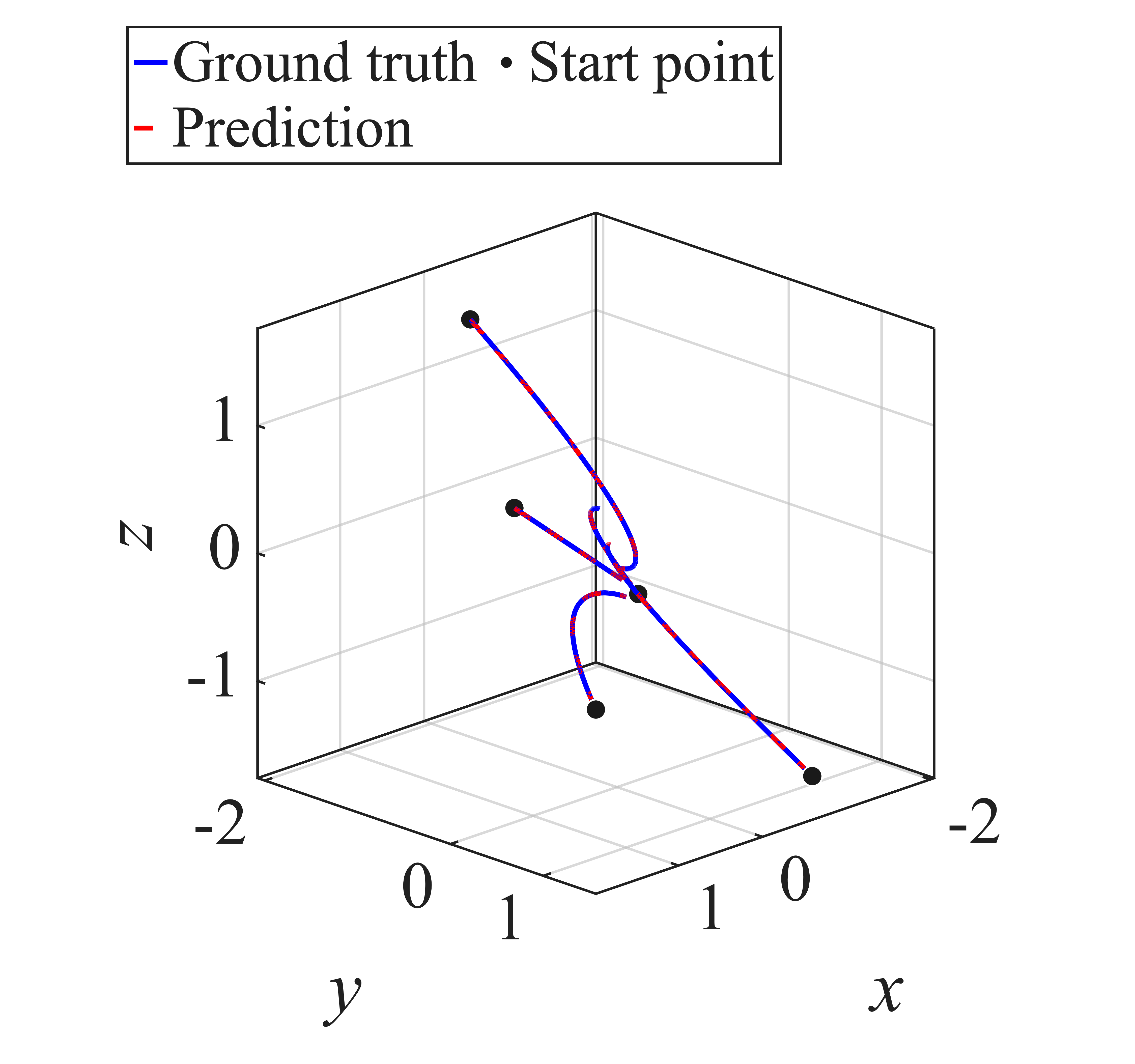}\hfill%
		\trajectorypanel{0.32}{i}{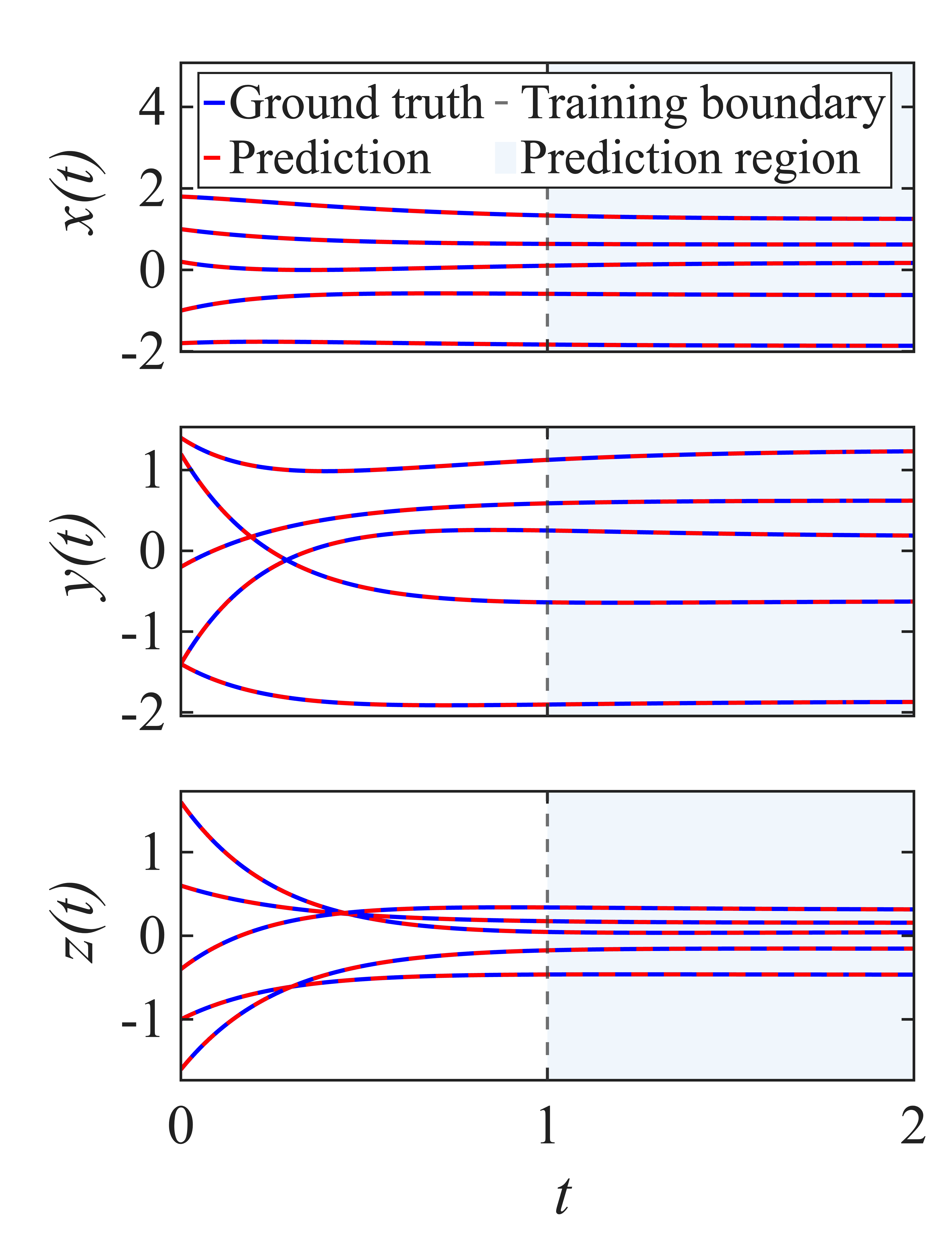}%
		\caption{Trajectory prediction beyond the observation horizon. Panels (a)--(e) show Cases~1.1, 1.2, 1.3, 2.1, and 2.2, respectively. Panels (f) and (h) show trajectories for Cases~3.1 in $(t,x,y)$ space and 3.2 in $(x,y,z)$ space, respectively. Panels (g) and (i) show the corresponding component time histories. Solid blue curves show reference solutions, and dashed red curves show surrogate predictions. Black dots mark initial states. Dashed lines mark the observation horizons, and light blue shading marks the extended intervals.}
		\label{fig:generalization_prediction}
	\end{figure}
	
	Each extension uses the training sample count $N$, observation endpoint $T$, original initial-state domain, and hard-constrained network architecture of the corresponding case in Section~\ref{sec3}. The network is initialized with the jointly estimated weights. The candidate libraries and $\lambda_{\mathrm{int}}$ apply only to the identification stage in Section~\ref{sec3}. For initial-condition extrapolation, the observation interval is retained and the half-width of each initial-state interval is increased by a factor of $1.5$, with $[0.1,3]$ used for Case~1.3. For time extension, the original initial-state domain is retained and the time limit is set to $1.5$ for Cases~1.1--1.3, $5$ for Case~2.1, $2.4$ for Case~2.2, and $2$ for Cases~3.1 and~3.2. Each surrogate uses the same number of original-domain collocation points as in Section~\ref{sec3} and $1024$ additional points in the extension region. Case~1.3 uses $300$ Adam steps at a learning rate of $10^{-4}$, up to $1200$ L-BFGS iterations at a learning rate of $0.5$, and nonlinear least squares for the output layer. The other six cases fix the hidden layers and fit the output layer with a single least-squares solve based on singular value decomposition (SVD), for which epoch counts and learning rates are inapplicable.
	
	We use the original endpoint scales from Eq.~\eqref{eq:evaluation_state_scale}. For each test initial state $\mathbf{x}_0^{(i)}$, let $e_i(t)=e(t,\mathbf{x}_0^{(i)})$ denote the instantaneous normalized state error defined in Eq.~\eqref{eq:evaluation_nrmse}. The following error plots reuse the saved independent evaluations with $100$ initial states and $151$ time points per case and extension mode.
	
	\begin{figure}[t]
		\centering
		\errorpanels{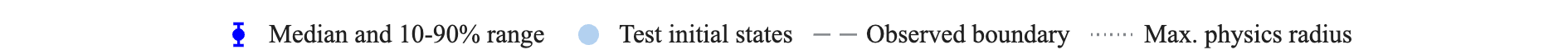}{10}{11}
		\caption{Trajectory errors for initial states outside the observed range. Panels (a)--(g) show Cases~1.1, 1.2, 1.3, 2.1, 2.2, 3.1, and 3.2, respectively. Light blue points show individual errors. Blue markers and bars show medians and 10th--90th percentile ranges in five bins of $20$ initial states each. Dashed lines mark the original domain boundary, and dotted lines mark the maximum radius of the collocation domain.}
		\label{fig:initial_extension_errors}
	\end{figure}
	
	\subsection{Initial-condition extrapolation}\label{sec4.1}
	We first evaluate the surrogate on unseen initial conditions outside the domain covered by the observed initial states. For the exterior initial states tested, the surrogate follows the scalar first-order dynamics, reproduces the decay or growth in the higher-order cases, and preserves the trajectory geometry of the coupled systems (Figure~\ref{fig:generalization_extrapolation}).
	
	To quantify initial-condition extrapolation, let $c_j$ and $h_j$ be the center and half-width of component $j$ of the original initial-state box. Define
	\begin{equation}
		r_0(\mathbf{x}_0)=\max_{1\leq j\leq d}\frac{|x_{0,j}-c_j|}{h_j},
		\qquad
		E_{\mathrm{traj},i}=\left[\frac{1}{T}\int_0^T e_i(t)^2\,\mathrm{d}t\right]^{1/2}.
		\label{eq:prediction_initial_extension_metrics}
	\end{equation}
	Thus $r_0=1$ marks the original domain boundary and $r_0>1$ denotes exterior initial states. Figure~\ref{fig:initial_extension_errors} plots the $100$ exterior test states and summarizes their errors in five equal-count radius bins.
	
	The largest sampled trajectory error was $1.21\times10^{-4}$ in Case~1.3. The corresponding maximum was $9.50\times10^{-6}$ in Case~1.2 and below $1.73\times10^{-10}$ in each remaining case (Figure~\ref{fig:initial_extension_errors}). Errors remained small even near the outer boundaries of the physics collocation domains.
	
	\begin{figure}[t]
		\centering
		\errorpanels{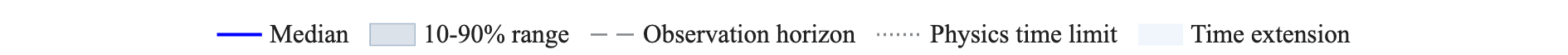}{12}{13}
		\caption{State errors over the extended time domain. Panels (a)--(g) show Cases~1.1, 1.2, 1.3, 2.1, 2.2, 3.1, and 3.2, respectively. Solid lines show medians, and bands show 10th--90th percentile ranges across $100$ test initial states. Dashed lines mark the observation horizon $t/T=1$. Shading marks the extended intervals, and dotted lines mark the temporal limits of the collocation domains.}
		\label{fig:time_extension_errors}
	\end{figure}
	
	\subsection{Temporal extrapolation}\label{sec4.2}
	We next retain the original initial-state domain and extend the evaluation time beyond the observation horizon used for identification. The predicted trajectories closely follow the analytical reference solutions beyond the observation horizon in all seven cases over the intervals tested (Figure~\ref{fig:generalization_prediction}). To quantify temporal extrapolation accuracy and assess how the error changes as $t$ passes $T$, we evaluate $e_i(t)$ from Eq.~\eqref{eq:evaluation_nrmse} at each sampled time for $100$ independent test initial states in the original initial-state box. Figure~\ref{fig:time_extension_errors} shows the median and 10th--90th percentiles across these states as functions of normalized time $t/T$. The exact zero errors at $t=0$ are omitted from the logarithmic plots.

	The median and 10th--90th percentile bands show no abrupt increase in state error at the observation horizon ($t/T=1$) (Figure~\ref{fig:time_extension_errors}). Across the sampled times beyond the horizon and the test initial states, the maximum normalized state error was $4.98\times10^{-4}$ in Case~1.3 and at most $2.09\times10^{-5}$ in each remaining case.
	
	Finally, we compare the extrapolation accuracy obtained under two physics-informed training formulations in Table~\ref{tab:extended_collocation_nrmse}. Both formulations start from the same jointly estimated network and use the same endpoint data, fixed ODE coefficients, original-domain collocation points, and optimization settings. The augmented formulation additionally includes an ODE residual loss evaluated at collocation points in the extended domain, as defined in Eq.~\eqref{eq:method_surrogate_objective}. This additional loss term also changes the relative weighting of the physics residuals in the overall objective. Therefore, the comparison evaluates the combined effect of the extended-domain constraints and the corresponding training objective, rather than isolating the effect of collocation-point locations. For each extrapolation task, both formulations are evaluated on the same $100$ test trajectories. We compute the state NRMSE using Eq.~\eqref{eq:evaluation_nrmse}, pooling the sampled times across all test trajectories over $t\in[0,T]$ for initial-condition extrapolation and $t>T$ for temporal extrapolation.
	
	\begin{table}[t]
		\centering
		\footnotesize
		\renewcommand{\arraystretch}{1.2}
		\setlength{\tabcolsep}{4pt}
		\begin{threeparttable}
			\caption{State NRMSE for extrapolation under the original and augmented physics-informed training objectives.}
			\label{tab:extended_collocation_nrmse}
			\begin{tabular*}{\textwidth}{@{\extracolsep{\fill}} c c c c c@{}}
				\toprule
				& \multicolumn{2}{c}{Initial-condition extrapolation} & \multicolumn{2}{c}{Temporal extrapolation} \\
				\cmidrule(lr){2-3}\cmidrule(l){4-5}
				Case & Original only & Original + extended & Original only & Original + extended \\
				\midrule
				1.1 & $1.44\times10^{-13}$ & $1.13\times10^{-14}$ & $2.48\times10^{-13}$ & $1.93\times10^{-14}$ \\
				1.2 & $1.69\times10^{-4}$ & $6.07\times10^{-6}$ & $1.37\times10^{-3}$ & $4.09\times10^{-6}$ \\
				1.3 & $7.75\times10^{-3}$ & $3.14\times10^{-5}$ & $5.87\times10^{-3}$ & $4.48\times10^{-5}$ \\
				2.1 & $9.93\times10^{-11}$ & $9.71\times10^{-11}$ & $1.83\times10^{-6}$ & $7.12\times10^{-12}$ \\
				2.2 & $7.07\times10^{-12}$ & $7.28\times10^{-12}$ & $9.70\times10^{-5}$ & $6.49\times10^{-12}$ \\
				3.1 & $3.89\times10^{-11}$ & $3.92\times10^{-11}$ & $2.40\times10^{-1}$ & $6.01\times10^{-11}$ \\
				3.2 & $1.01\times10^{-11}$ & $1.20\times10^{-11}$ & $2.33\times10^{-1}$ & $5.20\times10^{-12}$ \\
				\bottomrule
			\end{tabular*}
		\end{threeparttable}
	\end{table}
	
	Under the augmented training objective, temporal extrapolation NRMSE was lower in all seven cases (Table~\ref{tab:extended_collocation_nrmse}). The largest differences were observed in Cases~3.1 and~3.2, where the NRMSE decreased from $2.40\times10^{-1}$ to $6.01\times10^{-11}$ and from $2.33\times10^{-1}$ to $5.20\times10^{-12}$, respectively. For initial-condition extrapolation, the most pronounced improvements occurred in Cases~1.2 and~1.3. Cases~2.2, 3.1, and 3.2 showed slight increases in initial-condition extrapolation NRMSE, although the errors remained below $4\times10^{-11}$. These results indicate that the augmented training formulation achieves substantially lower temporal extrapolation errors and maintains high initial-condition extrapolation accuracy within the tested domains.
	
	Overall, the surrogate models trained with extended-domain collocation points and the corresponding augmented objective achieve accurate continuous predictions for unseen initial states and longer time horizons within the tested extensions, without requiring additional endpoint observations.
	
	\begin{figure}[t]
		\centering
		\begin{minipage}{0.84\linewidth}
			\centering
			\trajectorypanel{0.48}{a}{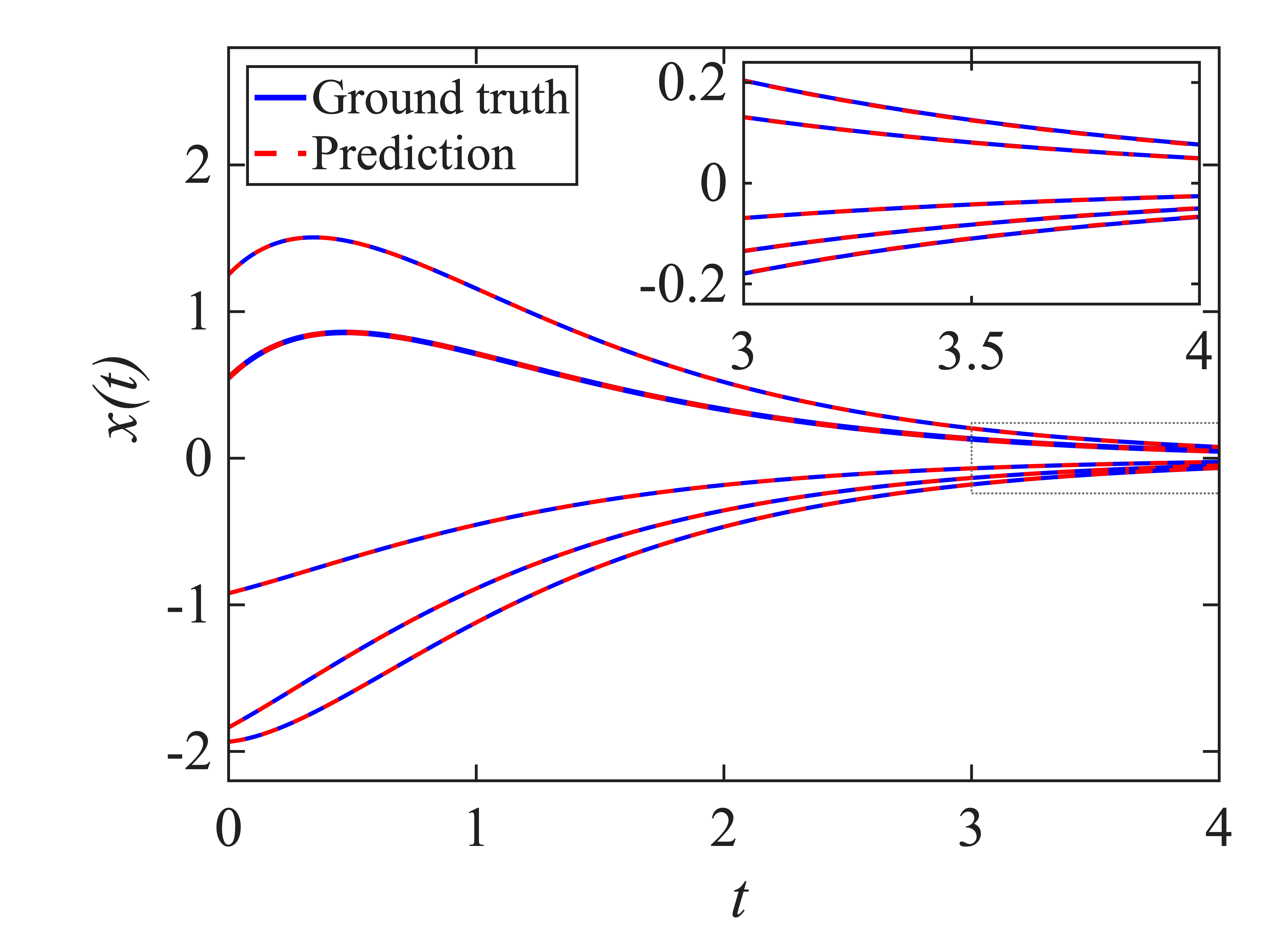}\hfill
			\trajectorypanel{0.48}{b}{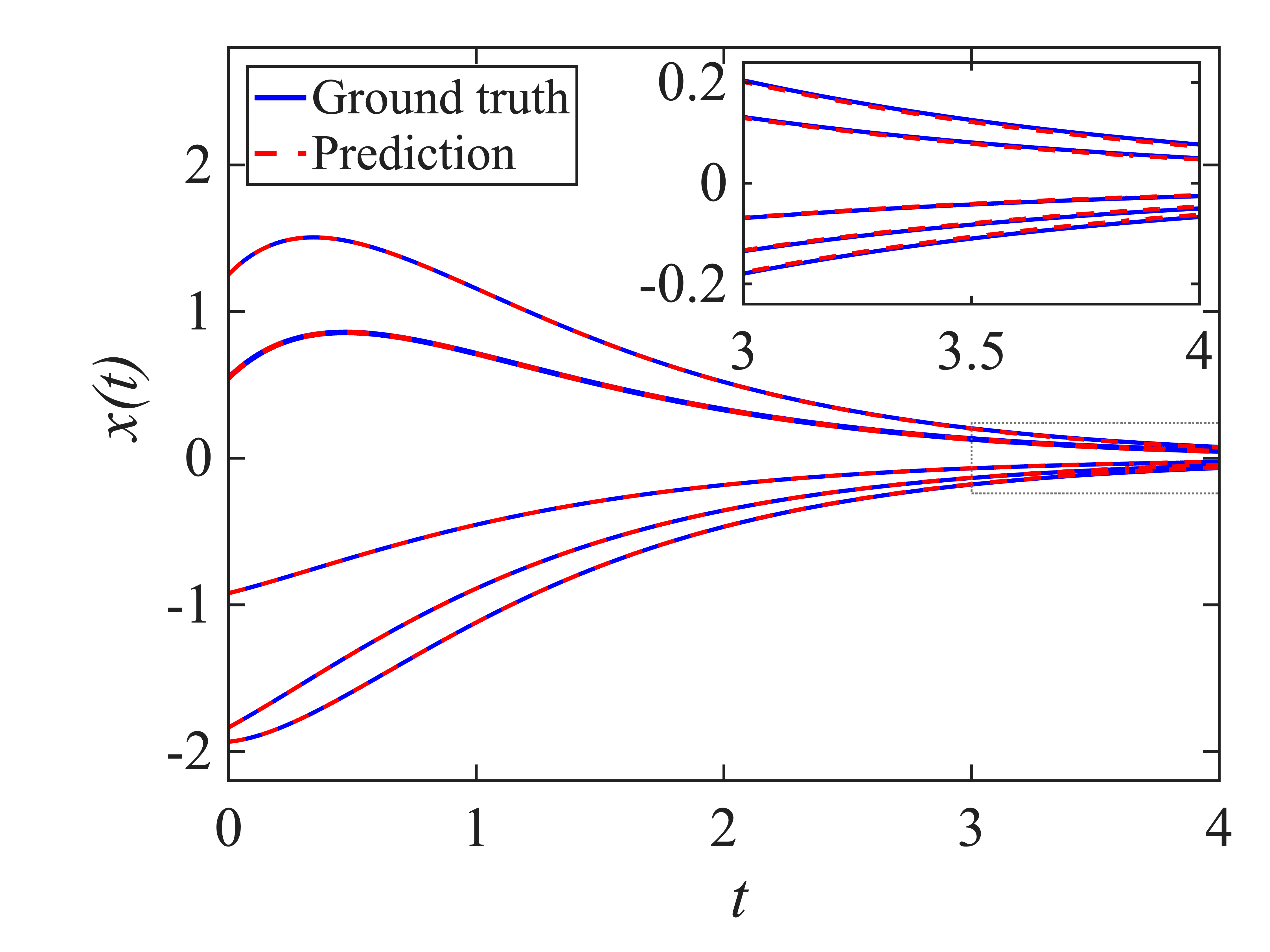}
			\par\vspace{2mm}
			\trajectorypanel{0.48}{c}{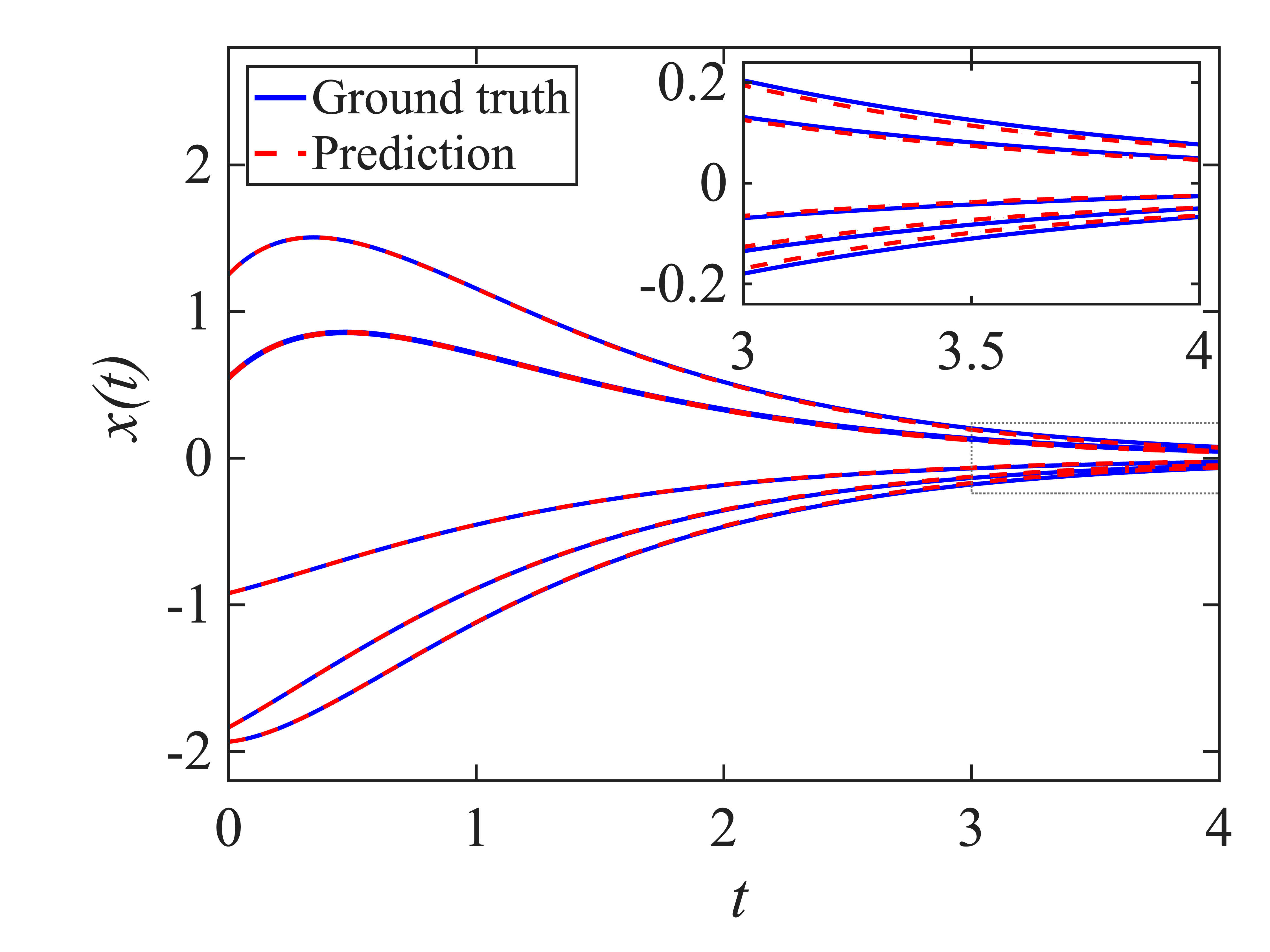}\hfill
			\trajectorypanel{0.48}{d}{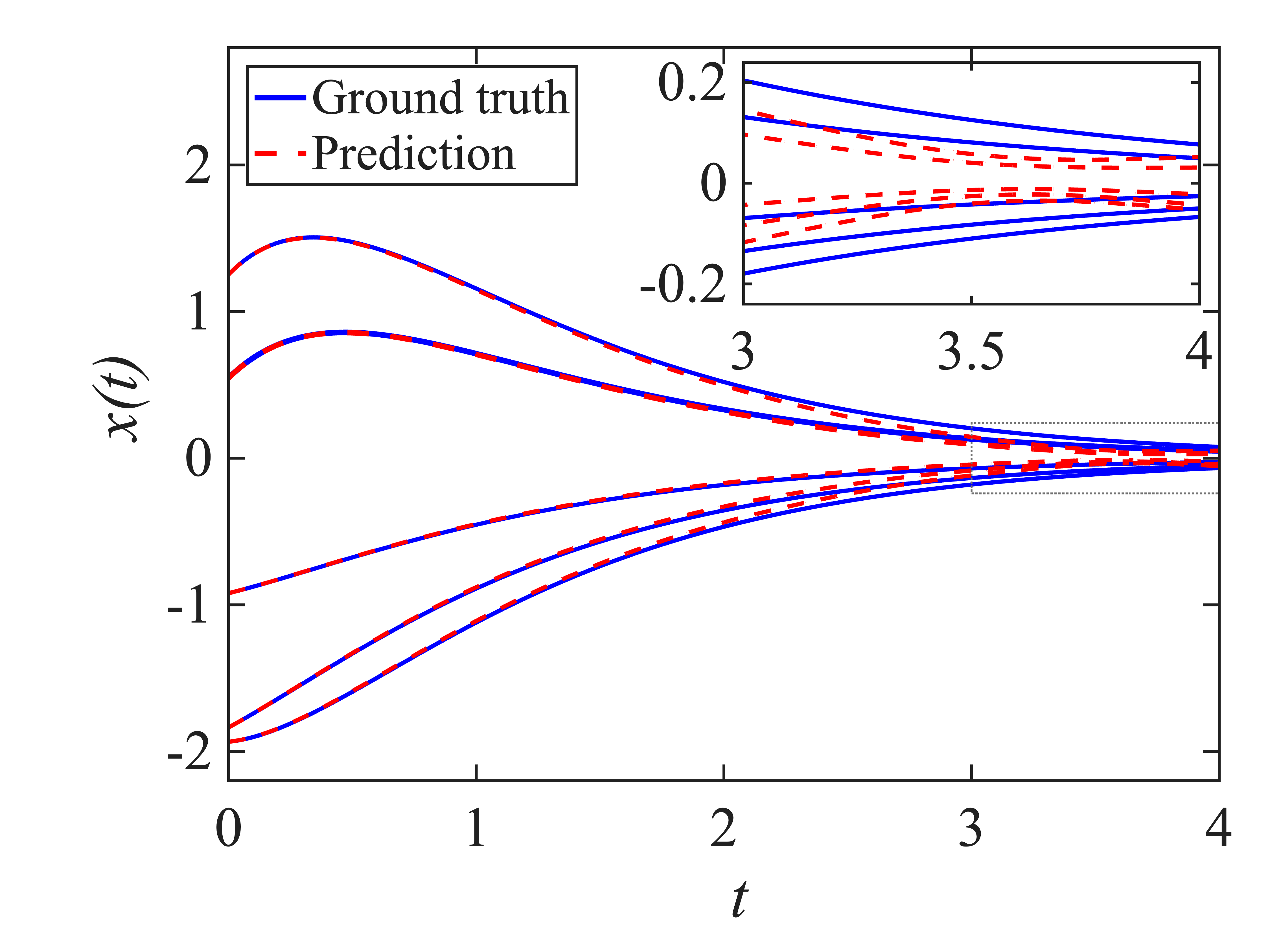}
		\end{minipage}\par
		\caption{Trajectory reconstruction for Case~2.1 under terminal observation noise. Panels (a) and (b) show multiplicative noise with variances $0.01$ and $0.36$, respectively. Panels (c) and (d) show additive noise at the same variances. Solid blue curves show clean reference solutions, and dashed red curves show surrogate predictions. Dotted rectangles mark the inset ranges $t\in[3,4]$ and $x\in[-0.24,0.24]$.}
		\label{fig:over_noise}
	\end{figure}
	
	\section{Robustness to observation noise}\label{sec5}
	We assess the robustness of the trajectory surrogate by perturbing the terminal observations while keeping the initial observations clean. We select Cases~1.2 and~2.1 (Eqs.~\eqref{eqcase1} and~\eqref{case2.1}) to examine the effects of terminal observation noise in a scalar system with exponential growth and in an overdamped oscillator whose state decays toward equilibrium.
	
	\begin{table}[t]
		\centering
		\footnotesize
		\renewcommand{\arraystretch}{1.2}
		\begin{threeparttable}
			\caption{NRMSE under terminal observation noise. Values are means $\pm$ sample standard deviations across five noise seeds (42--46).}
			\label{tab:noise_nrmse}
			\begin{tabular*}{\textwidth}{@{\extracolsep{\fill}} c c c c c c@{}}
				\toprule
				& & \multicolumn{2}{c}{Full trajectory} & \multicolumn{2}{c}{Terminal $x$} \\
				\cmidrule(lr){3-4}\cmidrule(l){5-6}
				Case & Noise variance & Additive & Multiplicative & Additive & Multiplicative \\
				\midrule
				2.1 & $0.01$ & $(4.33\pm1.28)\times10^{-3}$ & $(1.91\pm1.34)\times10^{-4}$ & $(9.69\pm4.38)\times10^{-3}$ & $(2.68\pm2.08)\times10^{-4}$ \\
				2.1 & $0.36$ & $(2.60\pm0.77)\times10^{-2}$ & $(1.15\pm0.81)\times10^{-3}$ & $(5.82\pm2.63)\times10^{-2}$ & $(1.61\pm1.25)\times10^{-3}$ \\
				\addlinespace
				1.2 & $0.01$ & $(1.87\pm0.40)\times10^{-3}$ & $(4.97\pm0.49)\times10^{-3}$ & $(3.47\pm0.75)\times10^{-3}$ & $(9.25\pm0.81)\times10^{-3}$ \\
				1.2 & $0.81$ & $(1.91\pm0.45)\times10^{-2}$ & $(7.50\pm2.46)\times10^{-2}$ & $(3.52\pm0.81)\times10^{-2}$ & $(1.37\pm0.45)\times10^{-1}$ \\
				\bottomrule
			\end{tabular*}
		\end{threeparttable}
	\end{table}
	
	For Cases~1.2 and~2.1, we retain the values of $N$ and $T$, the initial-state domains, and the network architectures and initialize the networks with the trained parameters from Section~\ref{sec3}. The equations and coefficients are fixed, with the candidate libraries and $\lambda_{\mathrm{int}}$ used only for the preceding identification. Each realization uses $2048$ LHS physics collocation points. For Cases~1.2 and~2.1, the physics collocation domains are
	$[0,1.25]\times[-2.5,2.5]$ and $[0,5]\times[-2.5,2.5]^2$, respectively. The terminal data loss weight is $1$ in both cases, and the physics residual weights are $10$ for Case~1.2 and $0.1$ for Case~2.1. Training uses $600$ Adam steps with an initial learning rate of $2\times10^{-4}$ and cosine decay, up to $200$ L-BFGS iterations at a learning rate of $0.5$, and an SVD-based least-squares fit of the output layer.
	
	Let $\mathbf{x}(T)$ and $\mathbf{x}_{\mathrm{obs}}(T)$ denote the clean and noisy complete terminal states. For each observation, we use independent component-wise Gaussian perturbations:
	\begin{align}
		\label{eq:add_noise}
		\text{Additive:}\quad &
		\mathbf{x}_{\mathrm{obs}}(T)=\mathbf{x}(T)+\boldsymbol{\epsilon},
		\qquad \boldsymbol{\epsilon}\sim\mathcal{N}(\mathbf{0},\sigma_1^2 I_d),\\
		\label{eq:mult_noise}
		\text{Multiplicative:}\quad &
		\mathbf{x}_{\mathrm{obs}}(T)=\mathbf{x}(T)\odot(\mathbf{1}+\boldsymbol{\delta}),
		\qquad \boldsymbol{\delta}\sim\mathcal{N}(\mathbf{0},\sigma_2^2 I_d),
	\end{align}
	where $\odot$ denotes component-wise multiplication, $\mathbf{0}$ and $\mathbf{1}$ denote the zero and all-ones vectors in $\mathbb{R}^d$, respectively, and $I_d$ is the $d\times d$ identity matrix. The parameters $\sigma_1^2$ and $\sigma_2^2$ denote the variances of the additive and multiplicative Gaussian perturbations, respectively.

	\begin{figure}[t]
		\centering
		\begin{minipage}{0.84\linewidth}
			\centering
			\trajectorypanel{0.48}{a}{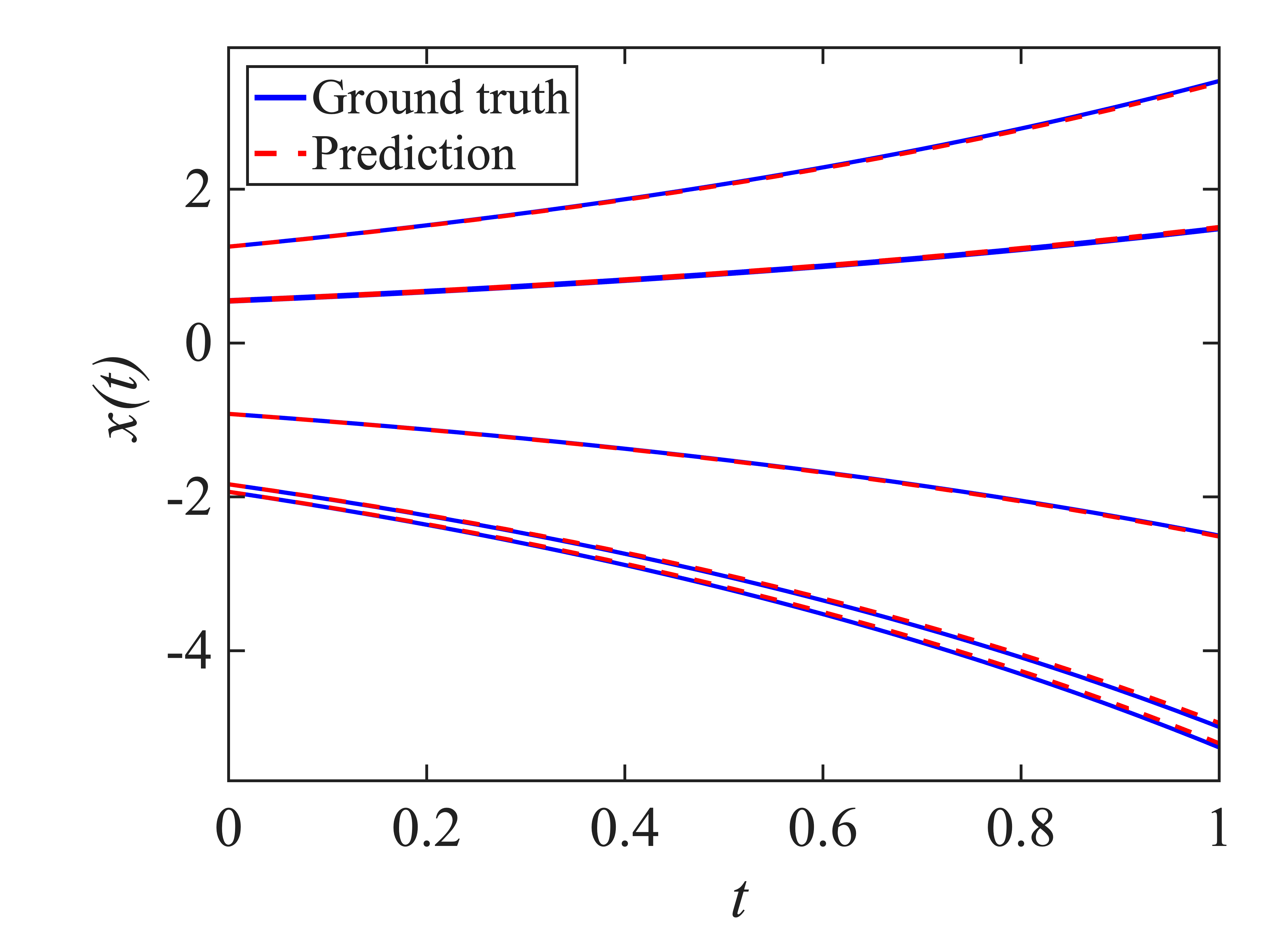}\hfill
			\trajectorypanel{0.48}{b}{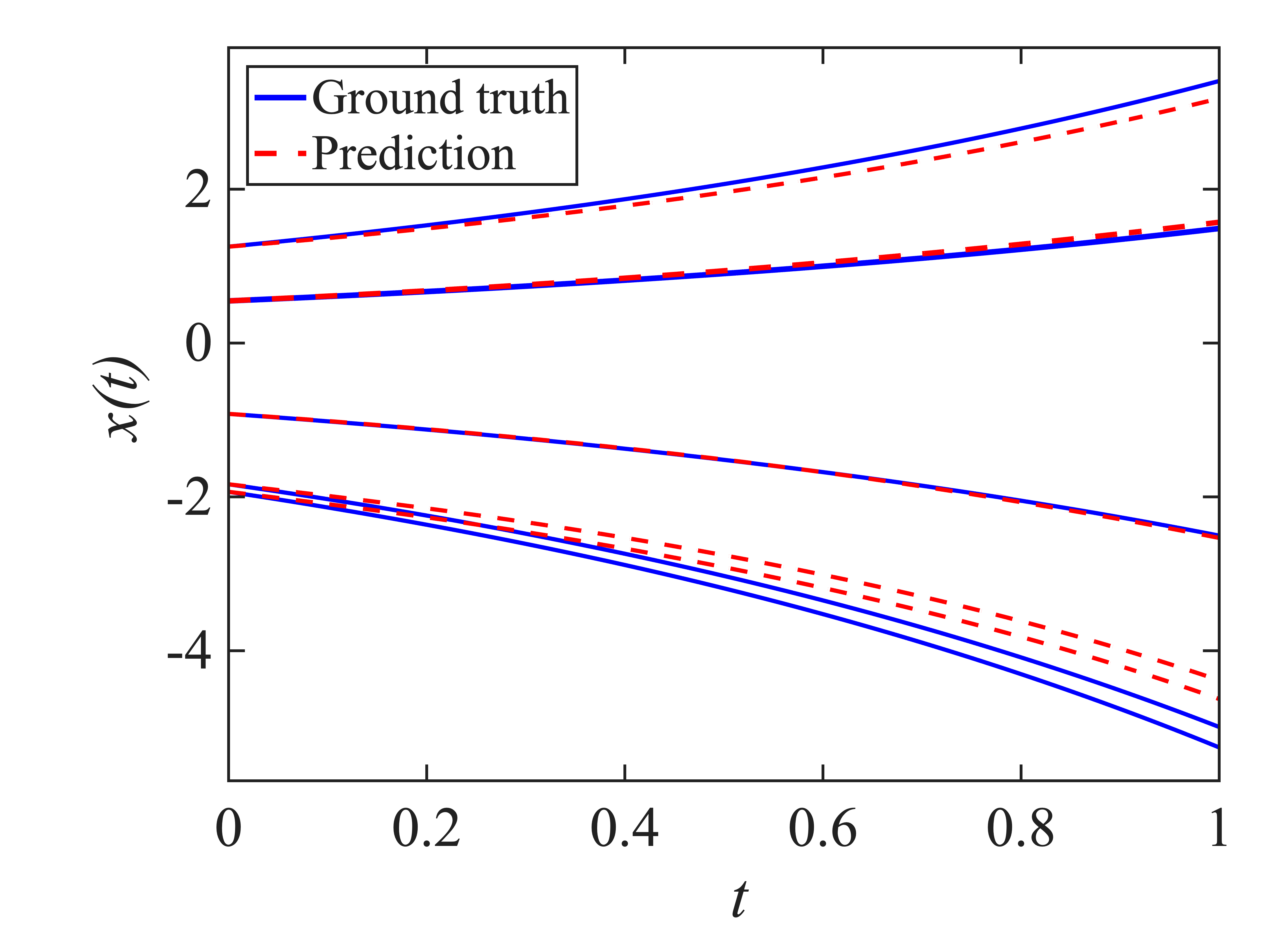}
			\par\vspace{2mm}
			\trajectorypanel{0.48}{c}{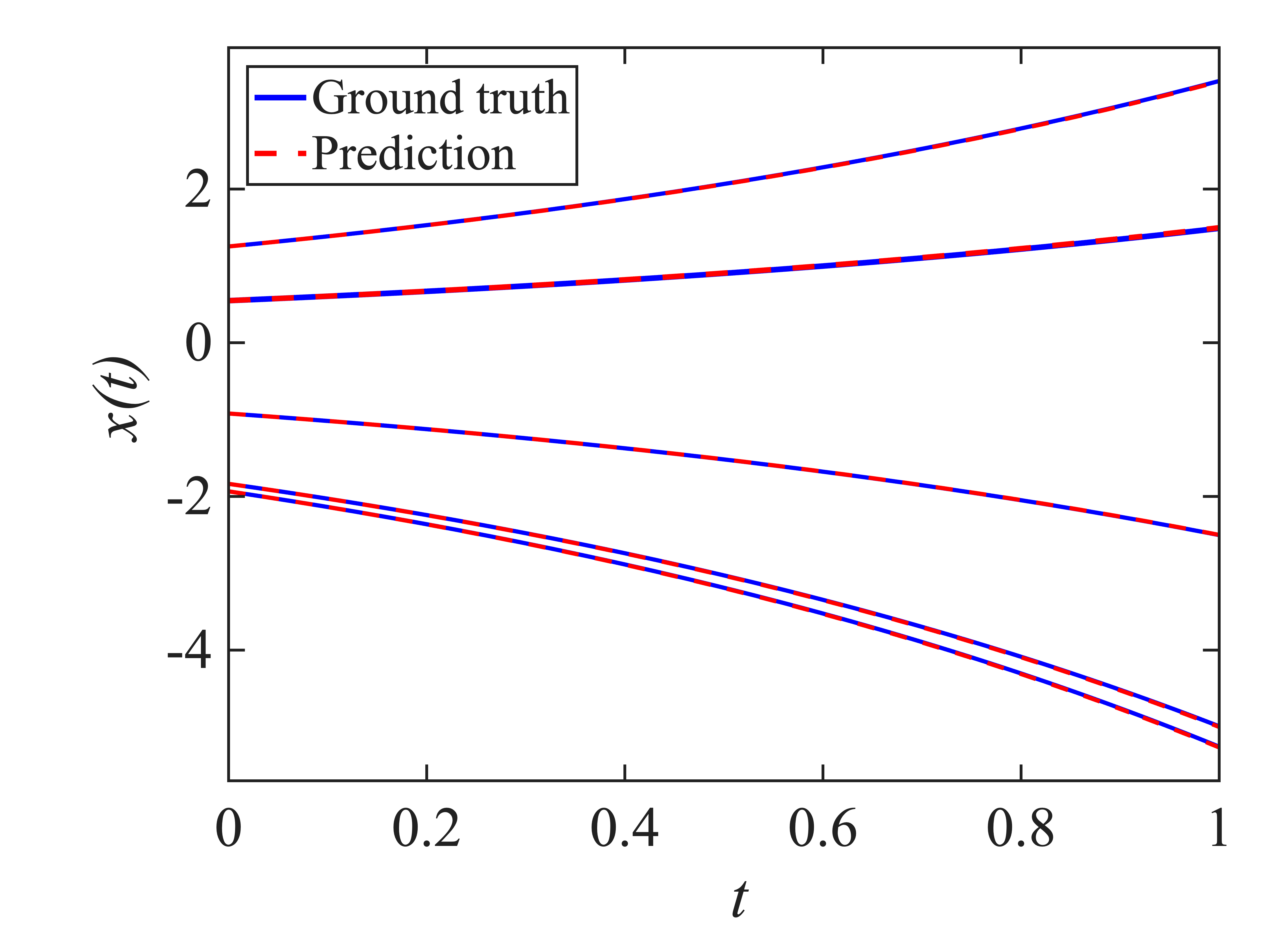}\hfill
			\trajectorypanel{0.48}{d}{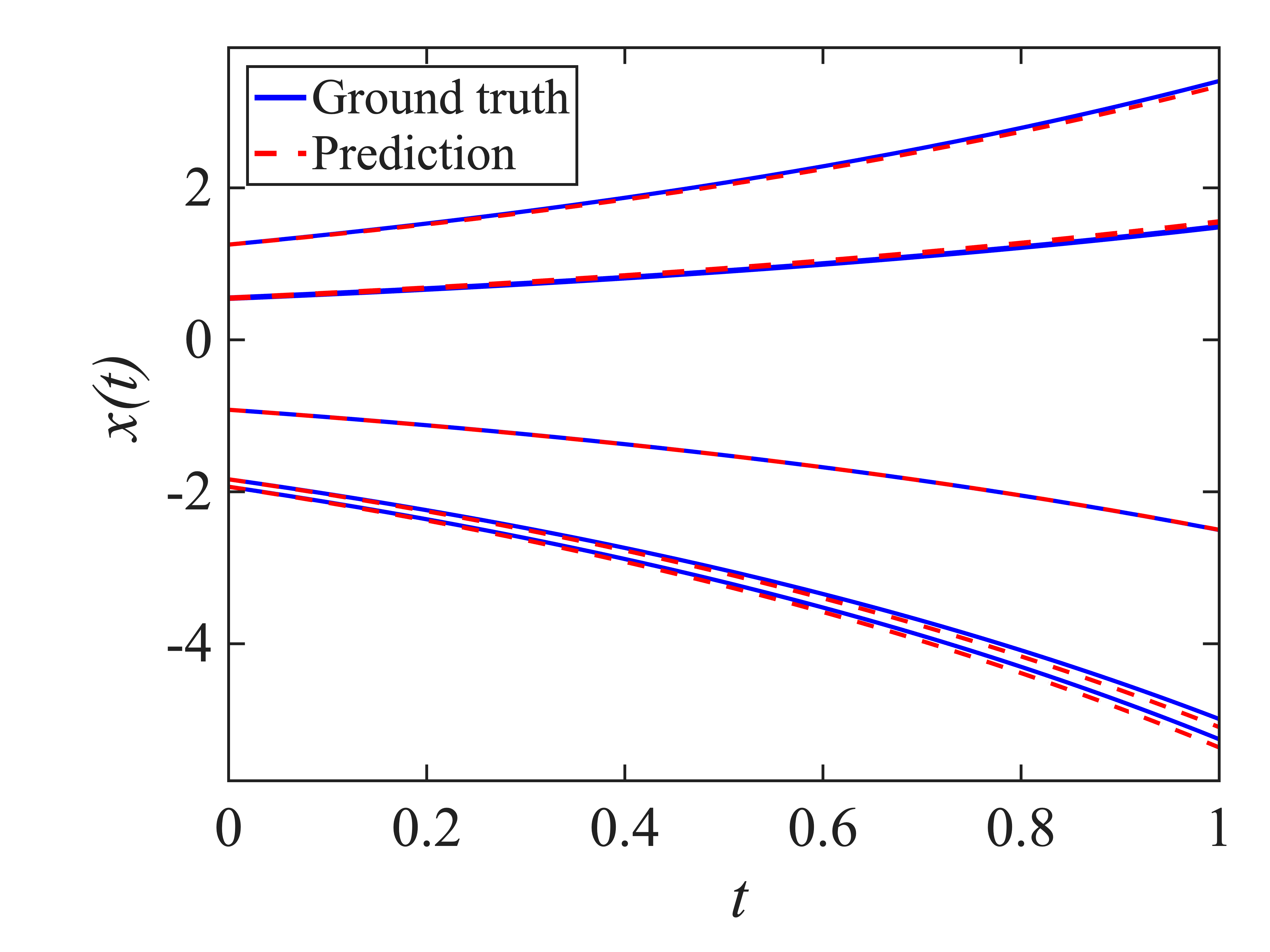}
		\end{minipage}\par
		\caption{Trajectory reconstruction for Case~1.2 under terminal observation noise. Panels (a) and (b) show multiplicative noise with variances $0.01$ and $0.81$, respectively. Panels (c) and (d) show additive noise at the same variances. Solid blue curves show clean reference solutions, and dashed red curves show surrogate predictions.}
		\label{fig:1_noise}
	\end{figure}
	
	We evaluate each noise type at variances of $0.01$ and $0.36$ for Case 2.1 and $0.01$ and $0.81$ for Case 1.2. Within each case, the figures show the same five query initial states for noise seed 42. For quantitative evaluation, each noise realization is assessed against clean analytical trajectories at 201 equally spaced times on $[0,T]$, using 81 grid initial states for Case 1.2 and a $15\times15$ initial-state grid for Case 2.1. For each realization, we compute a full-trajectory NRMSE across all state components by applying Eq.~\eqref{eq:evaluation_nrmse} to all state--time queries. We also apply Eq.~\eqref{eq:evaluation_nrmse} to $x$ alone at $t=T$ over the same initial-state grid for each case. The scales in Eq.~\eqref{eq:evaluation_state_scale} are computed from the original clean training pairs and held fixed across noise conditions.
	
	In Case~2.1, additive noise produced larger deviations in the predicted displacement than multiplicative noise at the same variance, particularly in the decaying tails highlighted in the insets (Figure~\ref{fig:over_noise}). At a variance of $0.01$, the predicted displacement remained close to the reference under both noise types.
	
	In Case~1.2, multiplicative noise produced larger deviations than additive noise at the same variance, with the most visible differences near the terminal time (Figure~\ref{fig:1_noise}). At a variance of $0.01$, the predictions remained close to the reference under both noise types. To quantify the effects of terminal observation noise, we report the full-trajectory and terminal $x(T)$ NRMSEs for each noise type and variance in Table~\ref{tab:noise_nrmse}. Here $x(T)$ is the terminal scalar state in Case~1.2 and the terminal displacement in Case~2.1.
	
	At a perturbation variance of $0.01$, the reported mean full-trajectory NRMSE was at most $4.97\times10^{-3}$ for both noise types in both cases. At the higher variance tested in Case 2.1 ($0.36$), the mean NRMSE for $x(T)$ was $5.82\times10^{-2}$ under additive noise and $1.61\times10^{-3}$ under multiplicative noise. In Case~1.2 at a variance of $0.81$, the mean terminal NRMSE was $3.52\times10^{-2}$ under additive noise and $1.37\times10^{-1}$ under multiplicative noise (Table~\ref{tab:noise_nrmse}). At both variances, both error measures were higher under additive noise in Case~2.1 and under multiplicative noise in Case~1.2, consistent with the trajectory comparisons in Figures~\ref{fig:over_noise} and~\ref{fig:1_noise}.
	
	\section{Applications to nonlinear dynamical systems}\label{sec6}
	In this section, we apply the continuous-time surrogate modeling approach to five nonlinear ODE systems with known governing equations and parameters. For each system, we train the surrogate on paired initial and terminal state observations and use the governing equations to constrain the predicted trajectories. We then assess how accurately the surrogate reconstructs trajectories between the observation endpoints for unseen initial conditions.
	
	\subsection{Examples of nonlinear scenarios}\label{sec6.1}
	
	This section covers five common non-linear scenarios. We use $N=100$ initial-terminal state pairs for each system except the six-dimensional circular restricted three-body problem (CR3BP), for which we use $N=400$. For each system, training initial states are selected from a uniform grid over its prescribed initial-state domain, with the grid points shuffled using random seed 42. We use SciPy's \texttt{solve\_ivp} to compute the endpoint states for training and the reference trajectories for evaluation, with relative tolerance $\mathrm{rtol}=10^{-10}$, absolute tolerance $\mathrm{atol}=10^{-12}$, and a maximum step size of $\max\{(T-t_0)/200,\,0.005\}$.
	
	All networks use $\tanh$ activations and single-precision arithmetic. The logistic-model network has four hidden layers of width 64, the CR3BP network has six hidden layers of width 192, and each of the other three networks has five hidden layers of width 128. For the logistic model, the Lorenz system, the Van der Pol oscillator, the Lotka--Volterra model, and the CR3BP, we uniformly resample $2{,}000$, $4{,}000$, $3{,}000$, $3{,}000$, and $4{,}000$ physics collocation points per epoch, respectively, and train for $20{,}000$, $50{,}000$, $40{,}000$, $30{,}000$, and $40{,}000$ epochs in the same order. All networks are trained with Adam using an initial learning rate of $10^{-3}$, which is halved after each quarter of training. The loss is the unweighted sum of the mean squared errors for the initial states, terminal states, and equation residuals. Since the governing equations and parameters are known, the field error $\delta_f$ in \eqref{eq:method_trajectory_error} is zero. The initial mismatch term $\delta_0$ remains in the bound because the initial conditions are imposed through the loss.
	
	\subsubsection{Logistic model}\label{sec6.2}
	The logistic model describes population growth with a finite carrying capacity. It is governed by
	\begin{equation}
		\dot{x} = r x \left(1 - \frac{x}{K}\right),
		\label{eq:logistic}
	\end{equation}
	where $x$ denotes the population state, $r$ is the intrinsic growth rate, and $K$ is the carrying capacity. We set $r=0.8$ and $K=10$, sample $x_0\in[0.5,9]$, and use the observation interval $[0,5]$.
	
	\subsubsection{Lorenz system}\label{sec6.3}
	The three-dimensional Lorenz system is governed by
	\begin{equation}
		\begin{cases}
			\dot{X} = \sigma(Y - X), \\
			\dot{Y} = X(\rho - Z) - Y, \\
			\dot{Z} = XY - \beta Z,
		\end{cases}
		\label{eq:lorenz}
	\end{equation}
	where $X$, $Y$, and $Z$ are the state components. We set $(\sigma,\rho,\beta)=(10,28,8/3)$. The initial-state domain is $[-10,-2]\times[5,12]\times[22,30]$, and the observation interval is $[0,1]$.
	
	\subsubsection{Van der Pol oscillator}\label{sec6.4}
	The Van der Pol oscillator has nonlinear damping. In two-dimensional first-order form, it is governed by
	\begin{equation}
		\begin{cases}
			\dot{M} = N, \\
			\dot{N} = \mu(1 - M^2)N - M,
		\end{cases}
		\label{eq:vdp}
	\end{equation}
	where $M$ and $N$ are the two state components and $\mu$ controls the nonlinear damping. We set $\mu=1.5$, sample $(M_0,N_0)\in[-2,2]^2$, and use the observation interval $[0,5]$.
	
	\subsubsection{Lotka--Volterra model}\label{sec6.5}
	The Lotka--Volterra model describes predator--prey population dynamics. It is governed by
	\begin{equation}
		\begin{cases}
			\dot{S} = \alpha S - \beta SW, \\[8pt]
			\dot{W} = \delta SW - \gamma W,
		\end{cases}
		\label{eq:lv}
	\end{equation}
	where $S$ and $W$ denote prey and predator population densities, respectively. The parameters $\alpha$ and $\gamma$ represent the intrinsic prey growth rate and predator mortality rate, respectively, while $\beta$ and $\delta$ characterize the predation interaction and the corresponding predator growth contribution. We set $(\alpha,\beta,\gamma,\delta)=(1.5,1,3,1)$. The initial states satisfy $(S_0,W_0)\in[1,4]^2$, and the observation interval is $[0,5]$.
	
	\subsubsection{Three-body problem}\label{sec6.6}
	The spatial CR3BP describes the motion of a massless particle under the gravitational influence of two massive primary bodies moving in circular orbits around their common center of mass. In a rotating coordinate frame, the state vector is given by
	$\mathbf{x} = [x, y, z, v_x, v_y, v_z]^\top$. The motion in this frame is governed by
	\begin{equation}
		\begin{cases}
			\dot{x} = v_x, \quad \dot{y} = v_y, \quad \dot{z} = v_z, \\[8pt]
			\dot{v}_x =
			2v_y + x
			- \dfrac{(1-\mu)(x+\mu)}{r_1^3}
			- \dfrac{\mu(x-1+\mu)}{r_2^3}, \\[8pt]
			\dot{v}_y =
			-2v_x + y
			- \dfrac{(1-\mu)y}{r_1^3}
			- \dfrac{\mu y}{r_2^3}, \\[8pt]
			\dot{v}_z =
			- \dfrac{(1-\mu)z}{r_1^3}
			- \dfrac{\mu z}{r_2^3},
		\end{cases}
		\label{eq:cr3bp}
	\end{equation}
	where
	\begin{equation}
		r_1 =
		\sqrt{(x+\mu)^2 + y^2 + z^2},
		\qquad
		r_2 =
		\sqrt{(x-1+\mu)^2 + y^2 + z^2}.
	\end{equation}
	The mass ratio is set to $\mu=0.01215$, corresponding to an Earth--Moon-like configuration. The components of the sampled initial states satisfy
	\begin{equation}
		\begin{aligned}    
			&x_0 \in [0.46,0.52], \quad
			y_0 \in [0.84,0.89], \quad
			z_0 \in [-0.015,0.015],\\[6pt]
			&v_{x,0} \in [-0.03,0.03], \quad
			v_{y,0} \in [-0.02,0.02], \quad
			v_{z,0} \in [-0.008,0.008].
		\end{aligned}
	\end{equation}
	The observation interval is $[0,2]$.
	
	\begin{figure}[t]
		\centering
		\setlength{\parskip}{0pt}
		\captionsetup{skip=5pt}
		\begin{minipage}[t]{0.32\linewidth}%
			\vspace{0pt}\raggedright
			\trajectorypanellabel{a}%
			\vspace{9.25mm}%
			\centering\includegraphics[width=\linewidth]{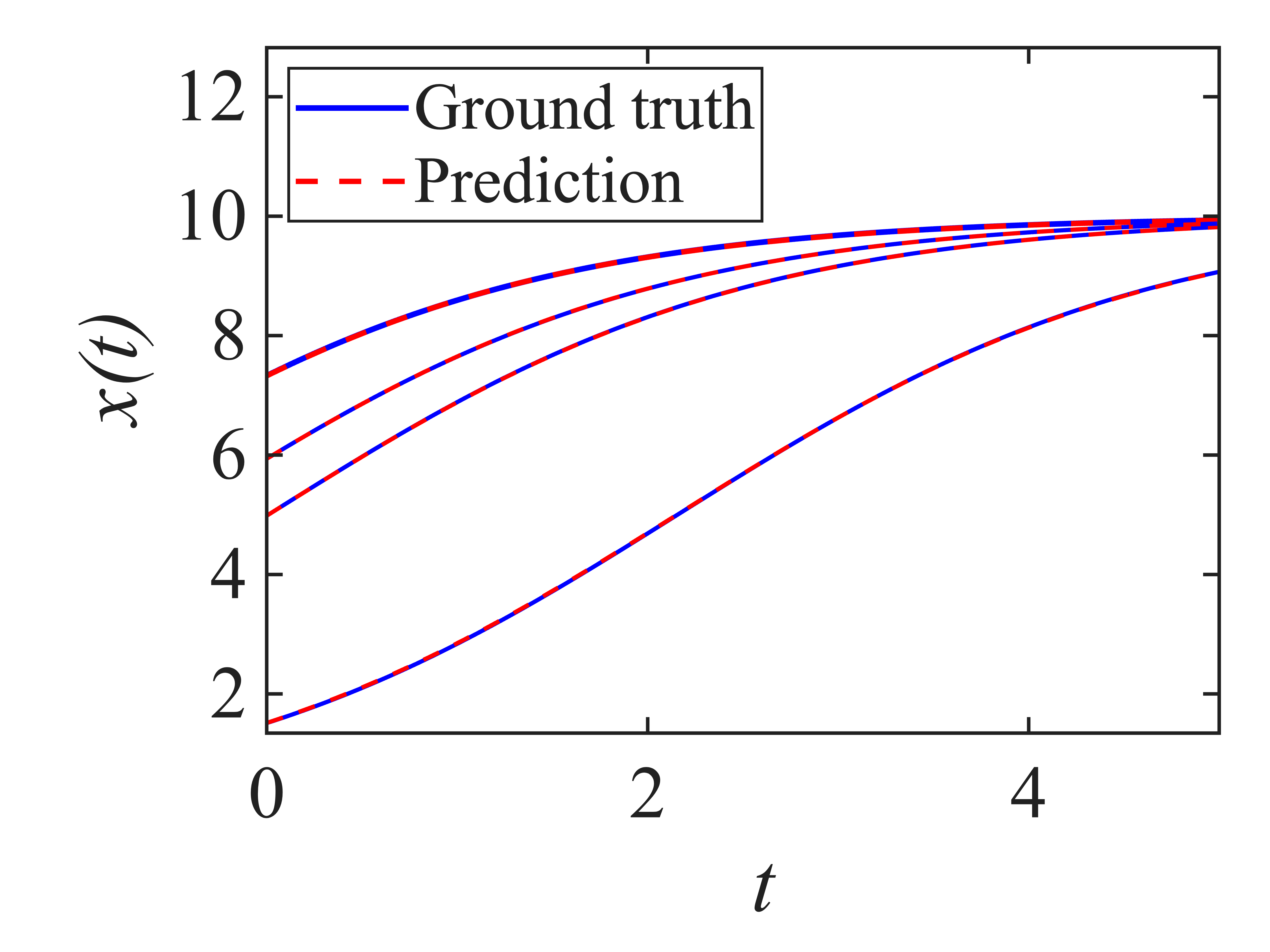}%
		\end{minipage}\hfill%
		\trajectorypanel{0.32}{b}{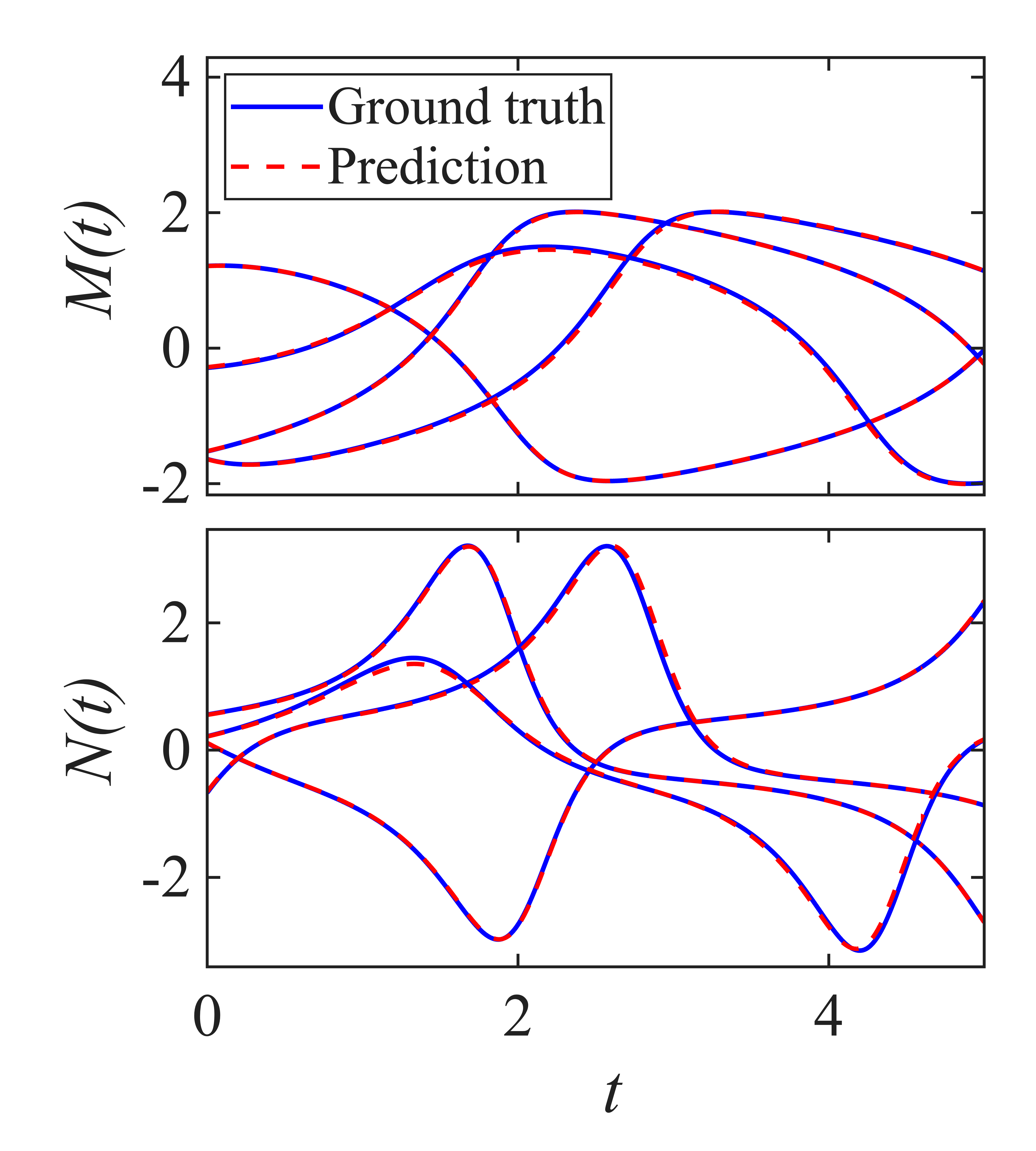}\hfill%
		\trajectorypanel{0.32}{c}{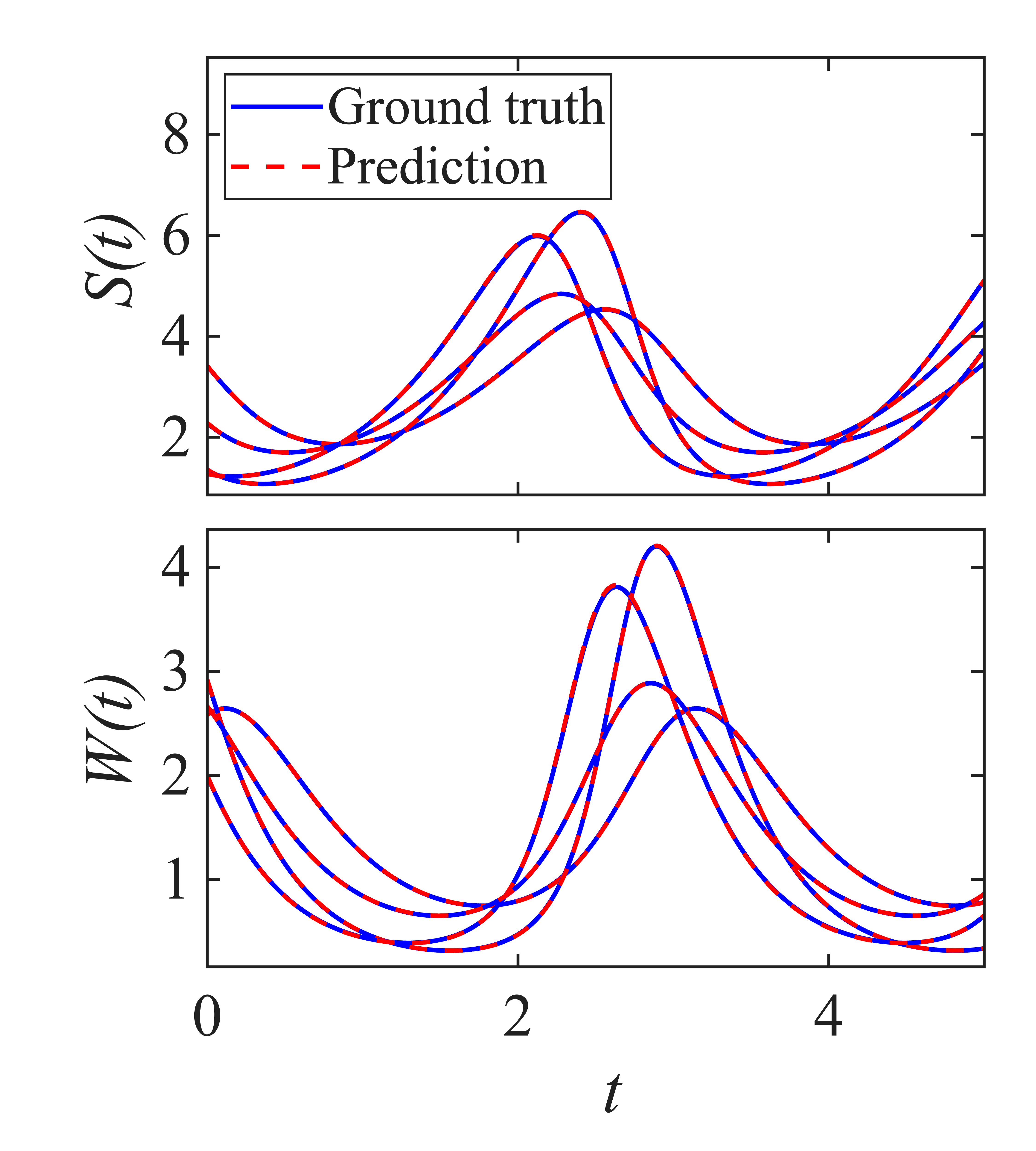}%
		\par\vspace{2mm}
		\trajectorypanel{0.32}{d}{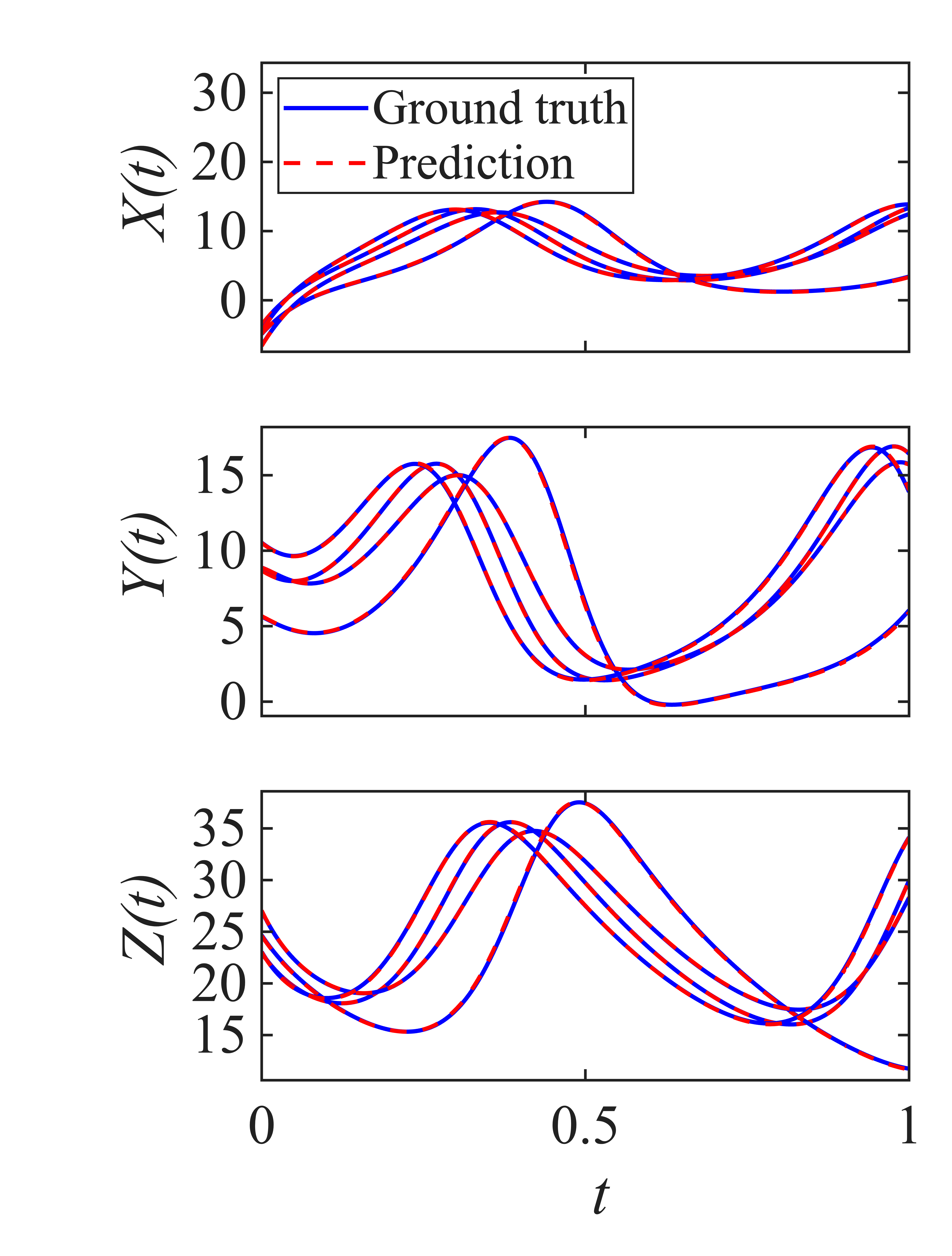}\hspace{0.06\linewidth}%
		\trajectorypanel{0.32}{e}{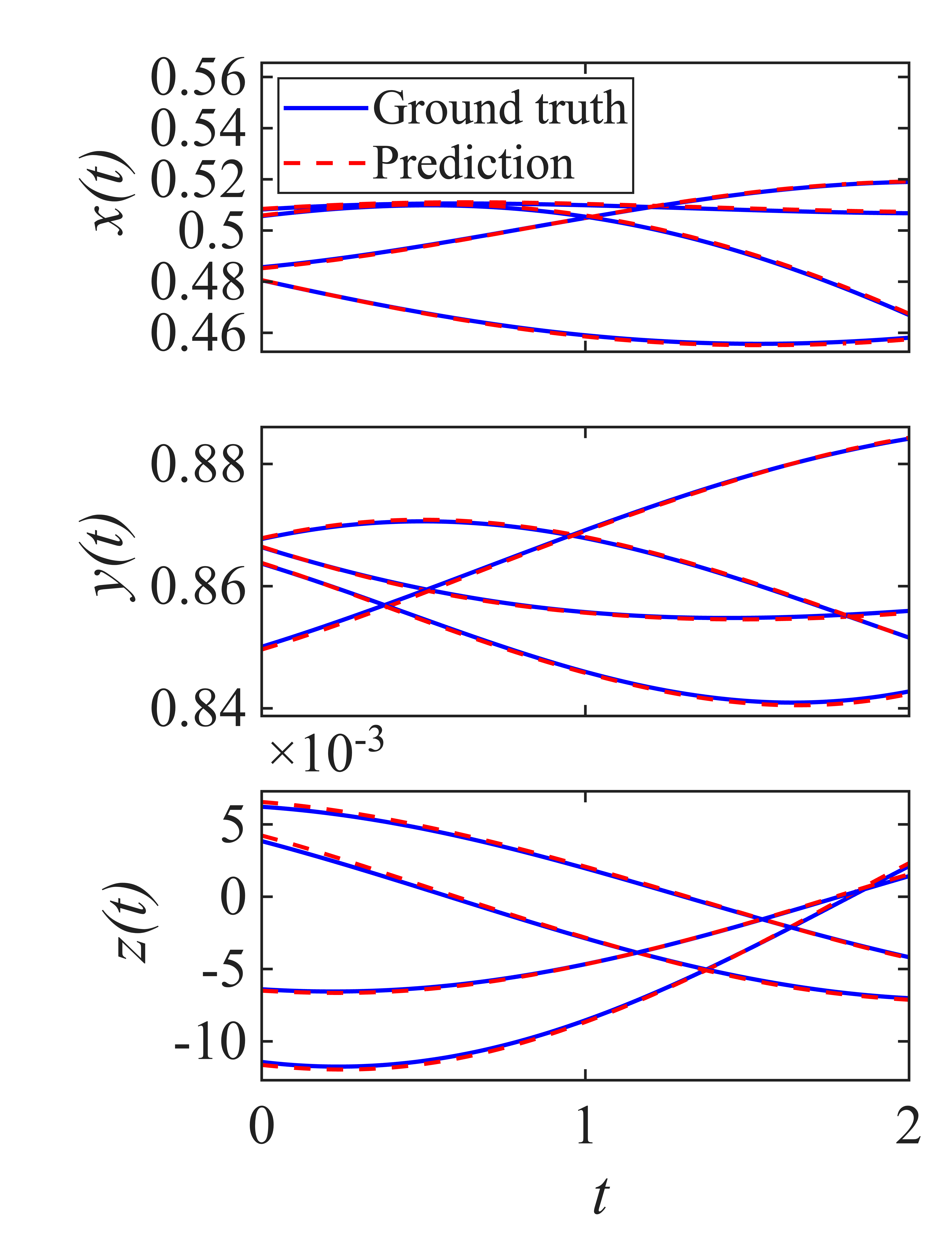}%
		\caption{Trajectory reconstruction for held-out initial conditions. Panels (a)--(e) show trajectories for the logistic model, the Van der Pol oscillator, the Lotka--Volterra model, the Lorenz system, and the CR3BP, respectively. Panel (e) shows only the position components. Solid blue curves show numerical reference solutions, and dashed red curves show surrogate predictions.}
		\label{fig:application_reconstruction}
	\end{figure}
	
	\begin{table}[t]
		\centering
		\small
		\renewcommand{\arraystretch}{1.2}
		\setlength{\tabcolsep}{4pt}
		\begin{threeparttable}
			\caption{Trajectory NRMSE on $100$ held-out initial states per system and $300$ interior times per trajectory, normalized by the corresponding training-endpoint scales.}
			\label{tab:application_trajectory_errors}
			\begin{tabular*}{\textwidth}{@{\extracolsep{\fill}} l c c c@{}}
				\toprule
				System / state block & $d$ & Overall NRMSE  & Maximum trajectory NRMSE  \\
				\midrule
				Logistic & 1 & $7.99\times10^{-4}$ & $5.30\times10^{-3}$ \\
				Lorenz & 3 & $6.36\times10^{-2}$ & $5.09\times10^{-1}$ \\
				Van der Pol & 2 & $6.69\times10^{-2}$ & $4.18\times10^{-1}$ \\
				Lotka--Volterra & 2 & $5.12\times10^{-3}$ & $1.94\times10^{-2}$ \\
				CR3BP (complete state) & 6 & $1.50\times10^{-2}$ & $3.13\times10^{-2}$ \\
				\quad Position & 3 & $1.24\times10^{-2}$ & $2.70\times10^{-2}$ \\
				\quad Velocity & 3 & $1.72\times10^{-2}$ & $4.02\times10^{-2}$ \\
				\bottomrule
			\end{tabular*}
		\end{threeparttable}
	\end{table}
	
	\subsection{Trajectory reconstruction results}\label{sec6.7}
	In this subsection, we evaluate trajectory reconstruction through visual comparisons and quantitative error analysis. Figure~\ref{fig:application_reconstruction} compares predicted state histories with numerical reference solutions for four held-out initial conditions per system. The CR3BP panel displays position components, and Table~\ref{tab:application_trajectory_errors} reports errors for both positions and velocities. Over the plotted intervals, the surrogates capture logistic saturation, the oscillations in the Van der Pol and Lotka--Volterra systems, and the transients of the Lorenz system and the CR3BP position components.
	
	For each system, we draw $N_{\mathrm{test}}=100$ initial states uniformly from its stated domain. None coincides with an initial state used for training or plotting. The random seeds are 301, 302, 303, 304, and 305 in the system order of Table~\ref{tab:application_trajectory_errors}. Saved networks are evaluated without retraining at $N_t=300$ interior times $t_k=t_0+k(T-t_0)/(N_t+1)$ for $k=1,\ldots,N_t$. Overall NRMSE pools all $N_{\mathrm{test}}N_t$ state--time queries using Eqs.~\eqref{eq:evaluation_state_scale} and~\eqref{eq:evaluation_nrmse}. To obtain the maximum trajectory NRMSE, we apply the same calculation to the evaluation times of each test trajectory and report the largest value.
	
	The full-state NRMSE ranged from $7.99\times10^{-4}$ for the logistic model to $6.69\times10^{-2}$ for Van der Pol. The largest single-trajectory NRMSE occurred in the Lorenz system ($5.09\times10^{-1}$), followed by Van der Pol ($4.18\times10^{-1}$). For the CR3BP, the maximum trajectory NRMSE was $2.70\times10^{-2}$ for position and $4.02\times10^{-2}$ for velocity (Table~\ref{tab:application_trajectory_errors}). Overall, the surrogates capture the main features of the trajectories between the observation endpoints in all five systems, with reconstruction accuracy varying across systems and initial conditions.
	
	\section{Conclusions and discussions}\label{sec7}
	This study proposes a framework for learning continuous-time dynamics from paired initial and terminal states collected across multiple initial conditions. The framework integrates sparse dynamical system identification, joint parameter and trajectory estimation under physics-informed constraints, and continuous-time surrogate modeling to recover governing equations, reconstruct unobserved interior trajectories, and predict states under different initial conditions.
	
	Numerical experiments demonstrate the effectiveness of the proposed framework in identifying governing equation structures, improving parameter estimation, and reconstructing unobserved continuous-time trajectories from endpoint observations. By incorporating dynamical constraints, the framework enables accurate state reconstruction and supports extrapolation beyond the observed initial-condition and time domains without requiring additional terminal observations. Adding physics constraints in the extended domain improved temporal extrapolation in all seven benchmarks. In the two noise experiments, the trajectory surrogates retained reconstruction accuracy at the lower noise variance tested, with the identified equations and coefficients held fixed during retraining. Experiments on representative nonlinear dynamical systems further illustrate the applicability of endpoint-supervised trajectory reconstruction.
	
	Although the proposed framework provides a practical approach to learning continuous-time dynamics from limited observations, recovering the underlying evolution from endpoint data remains an inherently challenging inverse problem. The identification of governing equations relies on a prescribed candidate function library and sparsity assumptions, while reconstruction accuracy depends on the informativeness of the observations and the effectiveness of the optimization process. Future research may focus on establishing identifiability conditions, improving dynamical identification under noisy and incomplete observations, and extending the framework to high-dimensional and partially observed systems to enhance its reliability and applicability to more complex dynamical problems.
	
	\section*{Acknowledgements}
	This work was supported by the National Natural Science Foundation of China under Grant Number 12602055 and the Postdoctoral Fellowship Program of China Postdoctoral Science Foundation under Grant Number GZC20261675.
	
	%\section*{Appendix}
	%\section*{References}
	
	\appendix
	\section{Proofs of the results in subsection~\ref{sec2.5}}\label{app:method_theory}
	
	\paragraph{Proof of Lemma~\ref{lem:method_dependence}}
	For fixed $\mathbf x_0$, let $\mathbf e(t)=\Phi_{\mathbf C_1}(t,\mathbf x_0)-\Phi_{\mathbf C_2}(t,\mathbf x_0)$. By adding and subtracting $\mathbf f_{\mathbf C_1}(\Phi_{\mathbf C_2},t)$ and using~\eqref{eq:method_library_bounds},
	\begin{equation*}
		\|\mathbf e(t)\|_2\leq\int_{t_0}^t
		\left[L\|\mathbf e(s)\|_2+B_b\|\mathbf C_1-\mathbf C_2\|_F\right]\,\mathrm ds.
	\end{equation*}
	Since the two solutions have the same initial state, Gr\"onwall's inequality yields~\eqref{eq:method_dependence}. \hfill$\square$
	
	\paragraph{Proof of Theorem~\ref{thm:method_sparse_convergence}}
	We first bound the variation of the integral matrix. By Lemma~\ref{lem:method_dependence}, for each row,
	\begin{equation*}
		\begin{aligned}
			\lVert \mathbf A_{i,:}(\mathbf C_1)-\mathbf A_{i,:}(\mathbf C_2)\rVert_2
			&\leq L_b\int_{t_0}^{T}
			\lVert \Phi_{\mathbf C_1}(t,\mathbf x_0^{(i)})
			-\Phi_{\mathbf C_2}(t,\mathbf x_0^{(i)})\rVert_2\,\mathrm dt \\[4pt]
			&\leq L_bB_b\int_0^\tau G_L(s)\,\mathrm ds\,
			\lVert \mathbf C_1-\mathbf C_2\rVert_F.
		\end{aligned}
	\end{equation*}
	Summing the squared row estimates gives
	\begin{equation}\label{eq:app_method_A_lipschitz}
		\|\mathbf A(\mathbf C_1)-\mathbf A(\mathbf C_2)\|_F
		\leq L_A\|\mathbf C_1-\mathbf C_2\|_F.
	\end{equation}
	
	Let $\mathbf E$ denote the matrix of terminal perturbations, so that $\Delta\mathbf X_{\mathrm{obs}}=\Delta\mathbf X+\mathbf E$ and $\|\mathbf E\|_F=\sqrt N\eta_N$. Suppose at iteration $k$ that $S_j^\star\subseteq S_j^{(k)}$ for every $j$, and $e_k=\|\mathbf C^{(k)}-\mathbf C^\star\|_F\leq R$. For a nonempty current support $S_j=S_j^{(k)}$, write
	\begin{equation*}
		\mathbf B_j=\mathbf A_{h,S_j}(\mathbf C^{(k)}),\quad
		\mathbf B_j^\star=\mathbf A_{S_j}(\mathbf C^\star),\quad
		\lambda=\lambda_{\mathrm{int}}.
	\end{equation*}
	Let $\mathbf c_j^\star$ be the restriction of the $j$th true coefficient column to $S_j$. Because $S_j$ contains the true support, the clean increments satisfy $\Delta\mathbf X_{:,j}=\mathbf B_j^\star\mathbf c_j^\star$. The ridge update~\eqref{eq:method_integral_regression} has the unique solution
	\begin{equation*}
		\widetilde{\mathbf c}_j=(\mathbf B_j^\top\mathbf B_j+\lambda I)^{-1}
		\mathbf B_j^\top(\mathbf B_j^\star\mathbf c_j^\star+\mathbf E_{:,j}).
	\end{equation*}
	Subtracting the true coefficient column yields
	\begin{equation*}
		\widetilde{\mathbf c}_j-\mathbf c_j^\star
		= (\mathbf B_j^\top\mathbf B_j+\lambda I)^{-1}\mathbf B_j^\top
		\bigl[(\mathbf B_j^\star-\mathbf B_j)\mathbf c_j^\star+\mathbf E_{:,j}\bigr]
		-\lambda(\mathbf B_j^\top\mathbf B_j+\lambda I)^{-1}\mathbf c_j^\star.
	\end{equation*}
	By~\eqref{eq:method_integral_rank} and the singular value decomposition,
	\begin{equation*}
		\begin{aligned}
			\|(\mathbf B_j^\top\mathbf B_j+\lambda I)^{-1}\mathbf B_j^\top\|_{\mathrm{op}}
			&\leq1/\sigma_A,\\[4pt]
			\|\lambda(\mathbf B_j^\top\mathbf B_j+\lambda I)^{-1}\|_{\mathrm{op}}
			&\leq\lambda/(\sigma_A^2+\lambda).
		\end{aligned}
	\end{equation*}
	For an empty current support, the true column is zero and no update is needed. For all nonempty supports,~\eqref{eq:method_integral_consistency} and~\eqref{eq:app_method_A_lipschitz} give
	\begin{equation*}
		\|\mathbf B_j^\star-\mathbf B_j\|_{\mathrm{op}}\leq L_Ae_k+C_Ah^q.
	\end{equation*}
	Combining the column estimates using the Euclidean triangle inequality and filling excluded entries with zeros gives
	\begin{equation}\label{eq:app_method_prethreshold}
		\|\widetilde{\mathbf C}^{(k+1)}-\mathbf C^\star\|_F
		\leq \rho e_k+\beta.
	\end{equation}
	For every true active entry,~\eqref{eq:method_sparse_invariance} ensures
	\begin{equation*}
		|\widetilde C_{\ell j}^{(k+1)}|
		\geq c_{\min}-(\rho e_k+\beta)>\varepsilon_{\mathrm{sp}}.
	\end{equation*}
	Thus thresholding removes no true term. Setting any removed false term to zero cannot increase the Frobenius error with respect to $\mathbf C^\star$, so
	\begin{equation*}
		e_{k+1}\leq\rho e_k+\beta\leq\rho R+\beta\leq R.
	\end{equation*}
	The initial support and radius conditions provide the base case. Induction therefore establishes the support inclusion and the invariant radius for all iterations. Iteration of the scalar recurrence yields~\eqref{eq:method_sparse_error}. Taking $k\to\infty$ gives the stated error floor; when $\beta=0$, the error converges geometrically to zero. \hfill$\square$
	
	\paragraph{Proof of Corollary~\ref{cor:method_support}}
	Equation~\eqref{eq:app_method_prethreshold} together with~\eqref{eq:method_sparse_error} gives
	\begin{equation*}
		\|\widetilde{\mathbf C}^{(k+1)}-\mathbf C^\star\|_F
		\leq \rho^{k+1}e_0+\frac{1-\rho^{k+1}}{1-\rho}\beta.
	\end{equation*}
	Under~\eqref{eq:method_support_margin}, the right-hand side is strictly smaller than $\varepsilon_{\mathrm{sp}}$ for all sufficiently large $k$. Thus every remaining false coefficient is below the threshold, whereas Theorem~\ref{thm:method_sparse_convergence} ensures that every true term survives. The recovered support is therefore exact and remains unchanged. \hfill$\square$
	
	\paragraph{Proof of Theorem~\ref{thm:method_uniform}}
	Let $\Phi=\Phi_{\mathbf C}$ for a fixed admissible coefficient matrix and define
	\begin{equation*}
		\mathbf g(t,\mathbf x_0)=
		\begin{cases}
			[\Phi(t,\mathbf x_0)-\mathbf x_0]/(t-t_0),&t>t_0,\\
			\mathbf f_{\mathbf C}(\mathbf x_0,t_0),&t=t_0.
		\end{cases}
	\end{equation*}
	The ODE integral identity gives the nonsingular representation
	\begin{equation*}
		\mathbf g(t,\mathbf x_0)=\int_0^1
		\mathbf f_{\mathbf C}(\Phi(t_0+s(t-t_0),\mathbf x_0),t_0+s(t-t_0))\,\mathrm ds.
	\end{equation*}
	The $C^1$ regularity of $\mathbf f_{\mathbf C}$ and differentiable dependence of the flow on time and initial state imply that $\mathbf g$ is $C^1$ on a neighborhood of $Q_{\mathrm{ext}}$. Here local extension of the solution maps follows from the open-neighborhood regularity, continuous dependence and compactness of the initial-state and time domains. In particular, the quotient extends differentiably to $t=t_0$.
	
	By the universal approximation theorem for functions and their derivatives~\cite{hornik1990universal}, for any $a>0$ there is a sufficiently wide $\tanh$ network satisfying
	\begin{equation*}
		\|\mathbf n_\theta-\mathbf g\|_{\infty,Q_{\mathrm{ext}}}
		+\|\partial_t\mathbf n_\theta-\partial_t\mathbf g\|_{\infty,Q_{\mathrm{ext}}}<a.
	\end{equation*}
	Using~\eqref{eq:method_hard_ic}, we obtain
	\begin{equation*}
		\begin{aligned}
			\|\mathbf u_\theta-\Phi\|_{\infty,Q_{\mathrm{ext}}}&\leq Ha,\\
			\|\partial_t\mathbf u_\theta-\partial_t\Phi\|_{\infty,Q_{\mathrm{ext}}}&\leq (1+H)a.
		\end{aligned}
	\end{equation*}
	Taking $a<\varepsilon/(1+2H)$ proves~\eqref{eq:method_uniform_approximation}. Since the exact solution image is compact and lies in the interior of $D$, sufficiently accurate approximants also take values in $D$. Using the residual definition and the exact ODE,
	\begin{equation*}
		\begin{aligned}
			\|\mathbf r_{\theta,\mathbf C}\|_{\infty,Q_{\mathrm{ext}}}
			&\leq\|\partial_t\mathbf u_\theta-\partial_t\Phi\|_{\infty,Q_{\mathrm{ext}}}
			+L\|\mathbf u_\theta-\Phi\|_{\infty,Q_{\mathrm{ext}}}\\[4pt]
			&\leq(1+L)\|\mathbf u_\theta-\Phi\|_{C_t^1(Q_{\mathrm{ext}})}.
		\end{aligned}
	\end{equation*}
	This gives~\eqref{eq:method_residual_approximation}. 
	The approximation also holds for any fixed number of additional hidden layers, since $z\mapsto\tanh(az)/a$ converges to the identity in $C^1$ on compact sets as $a\downarrow0$. For the homogeneous linear systems in Section~\ref{sec3}, approximating the entries of the continuously extended quotient $(F_{\mathbf C}(t)-I)/(t-t_0)$ and their time derivatives gives the same result for $\mathbf n_\theta(t,\mathbf x_0)=\mathbf M_\theta(t)\mathbf x_0$, since $K_{\mathrm{ext}}$ is bounded, where $F_{\mathbf C}(t)$ denotes the state transition matrix satisfying $\Phi_{\mathbf C}(t,\mathbf x_0) =F_{\mathbf C}(t)\mathbf x_0$.
	\hfill$\square$

	\paragraph{Proof of Lemma~\ref{lem:method_residual_sampling}}
	Fix $q\in\Omega$ and set $B_q=\overline B(q,s)\cap\Omega$. For every $q'\in B_q$,
	\begin{equation*}
		\|\mathbf r(q)\|_2\leq L_rs+\|\mathbf r(q')\|_2.
	\end{equation*}
	Integrating this inequality against $\nu_n$ on $B_q$, dividing by its positive mass, and applying Cauchy--Schwarz give
	\begin{equation*}
		\begin{aligned}
			\|\mathbf r(q)\|_2
			&\leq L_rs+\left(\frac{\int_{B_q}\|\mathbf r(q')\|_2^2\,\mathrm d\nu_n(q')}{\nu_n(B_q)}\right)^{1/2}\\[4pt]
			&\leq L_rs+\sqrt{\ell_n(\mathbf r)/\alpha_n(s)}.
		\end{aligned}
	\end{equation*}
	Taking the supremum proves~\eqref{eq:method_residual_sampling}. For each fixed $s>0$, the sampling assumption and $\ell_n(\mathbf r_n)\to0$ imply $\limsup_{n\to\infty}\|\mathbf r_n\|_{\infty,\Omega}\leq L_rs$. Letting $s\downarrow0$ gives uniform residual convergence. \hfill$\square$
	
	\paragraph{Proof of Theorem~\ref{thm:method_joint_stability}}
	For a general differentiable trajectory representation $\mathbf u_\theta$, let $\mathbf e(t)=\mathbf u_\theta(t,\mathbf x_0)-\Phi_{\mathbf C}(t,\mathbf x_0)$. From~\eqref{eq:method_residual},
	\begin{equation*}
		\partial_t\mathbf e=\mathbf r_{\theta,\mathbf C}(t,\mathbf x_0)
		+\mathbf f_{\mathbf C}(\mathbf u_\theta,t)-\mathbf f_{\mathbf C}(\Phi_{\mathbf C},t).
	\end{equation*}
	Writing $r=\|\mathbf r_{\theta,\mathbf C}\|_{\infty,\Omega}$ on a product domain $\Omega=[t_0,t_0+b]\times K'$ and $i=\|\mathbf u_\theta(t_0,\cdot)-\operatorname{Id}\|_{\infty,K'}$, Gr\"onwall's inequality yields
	\begin{equation}\label{eq:app_method_residual_stability}
		\|\mathbf u_\theta-\Phi_{\mathbf C}\|_{\infty,\Omega}
		\leq e^{Lb}i+G_L(b)r.
	\end{equation}
	In particular, for $\Omega=Q$ and the joint estimate, the right-hand side is $e^{L\tau}i_J+G_L(\tau)r_J$.
	
	Let $\mathcal U_N(\theta_J)=N^{-1/2}(\mathbf u_{\theta_J}(T,\mathbf x_0^{(i)}))_{i=1}^N$ denote the stacked terminal predictions and let $\mathcal X_{N,\mathrm{obs}}=N^{-1/2}(\mathbf x_{T,\mathrm{obs}}^{(i)})_{i=1}^N$. By the definition of the data loss, $\|\mathcal U_N(\theta_J)-\mathcal X_{N,\mathrm{obs}}\|_2=d_J$, and $\|\mathcal X_{N,\mathrm{obs}}-\mathcal E_N(\mathbf C^\star)\|_2=\eta_N$. Hence the triangle inequality and~\eqref{eq:app_method_residual_stability} imply
	\begin{equation*}
		\begin{aligned}
			&\|\mathcal E_N(\widehat{\mathbf C}^{\mathrm{est}})-\mathcal E_N(\mathbf C^\star)\|_2\\
			&\quad\leq\|\mathcal E_N(\widehat{\mathbf C}^{\mathrm{est}})-\mathcal U_N(\theta_J)\|_2+d_J+\eta_N\\
			&\quad\leq e^{L\tau}i_J+G_L(\tau)r_J+d_J+\eta_N.
		\end{aligned}
	\end{equation*}
	Applying the lower bound~\eqref{eq:method_identifiability} proves~\eqref{eq:method_joint_stability}. \hfill$\square$
	
	\paragraph{Proof of Theorem~\ref{thm:method_trajectory_error}}
	Set $\mathbf e(t)=\widehat{\mathbf u}(t,\mathbf x_0)-\mathbf x(t;\mathbf x_0)$. Its derivative satisfies
	\begin{equation*}
		\begin{aligned}
			\partial_t\mathbf e={}&\mathbf r_{\widehat\theta,\widehat{\mathbf C}^{\mathrm{est}}}(t,\mathbf x_0)
			+\widehat{\mathbf f}(\widehat{\mathbf u},t)-\mathbf f(\widehat{\mathbf u},t)\\
			&+\mathbf f(\widehat{\mathbf u},t)-\mathbf f(\mathbf x,t).
		\end{aligned}
	\end{equation*}
	It follows that
	\begin{equation*}
		\|\mathbf e(t)\|_2\leq\delta_0+\int_{t_0}^t
		\left[\delta_r+\delta_f+L\|\mathbf e(s)\|_2\right]\,\mathrm ds.
	\end{equation*}
	Gr\"onwall's inequality gives the time-dependent estimate
	\begin{equation}\label{eq:app_method_time_error}
		\|\mathbf e(t)\|_2\leq e^{L(t-t_0)}\delta_0+G_L(t-t_0)(\delta_f+\delta_r).
	\end{equation}
	Since $L\geq0$, taking the supremum over the extended domain proves~\eqref{eq:method_trajectory_error}. Under exact library representability,
	\begin{equation*}
		\delta_f=\sup_{\mathbf x,t}\| (\widehat{\mathbf C}^{\mathrm{est}}-\mathbf C^\star)^\top\mathbf b(\mathbf x,t)\|_2
		\leq B_b\|\widehat{\mathbf C}^{\mathrm{est}}-\mathbf C^\star\|_F.
	\end{equation*}
	Substitution of~\eqref{eq:method_joint_stability} with $i_J=0$ and use of the hard initial condition $\delta_0=0$ prove~\eqref{eq:method_overall_error}. \hfill$\square$
	
	\paragraph{Proof of Theorem~\ref{thm:method_overall_convergence}}
	Index the sequence of runs by $n$. The number $k_n$ of sparse iterations tends to infinity and the perturbation $\beta_n$ tends to zero, so~\eqref{eq:method_sparse_error} gives $\|\widehat{\mathbf C}^{\mathrm{id}}_n-\mathbf C^\star\|_F\to0$. Moreover, the prethreshold bound in~\eqref{eq:app_method_prethreshold} at iteration $k_n-1$ tends to zero uniformly along the sequence, so the final threshold recovers every true support exactly for all sufficiently large $n$. Thus the true coefficients are feasible in joint estimation.
	
	Let $a_{J,n}$ and $a_{E,n}$ denote the $C_t^1$ approximation errors of chosen hard-constrained comparison networks for the true solution map on $Q$ and $Q_{\mathrm{ext}}$, respectively. By Theorem~\ref{thm:method_uniform}, these can be chosen to tend to zero as the network widths increase. For sufficiently large $n$, the comparison trajectories lie in $D$. Let $\epsilon_{J,n}$ and $\epsilon_{E,n}$ be the respective objective gaps between the returned values and the infima of the joint and extended-domain objectives; both tend to zero by hypothesis.
	
	Under the hard initial condition, the joint objective is $\mathcal J_J=\lambda_d\mathcal L_{\mathrm{data}}+\lambda_p\mathcal L_{\mathrm{phys}}$. Evaluating it at the joint-stage comparison network and the feasible true coefficients gives
	\begin{equation}\label{eq:app_method_joint_objective_bound}
		\mathcal J_J(\theta_{J,n},\widehat{\mathbf C}^{\mathrm{est}}_n)
		\leq\lambda_d(a_{J,n}+\eta_N)^2+\lambda_p(1+L)^2a_{J,n}^2+\epsilon_{J,n}.
	\end{equation}
	All quantities referring to the observations are understood at run $n$. The terminal error bound follows from the normalized Euclidean triangle inequality, and the residual bound follows from the proof of Theorem~\ref{thm:method_uniform}. Because the loss weights are fixed and positive, the data loss and the empirical residual loss separately tend to zero. By Lemma~\ref{lem:method_residual_sampling}, $r_{J,n}\to0$, and $d_{J,n}\to0$. Theorem~\ref{thm:method_joint_stability}, with $i_{J,n}=0$ and a common $\kappa$, then gives
	\begin{equation*}
		e_{C,n}:=\|\widehat{\mathbf C}^{\mathrm{est}}_n-\mathbf C^\star\|_F\longrightarrow0.
	\end{equation*}
	In addition,~\eqref{eq:app_method_residual_stability} and Lemma~\ref{lem:method_dependence} give
	\begin{equation*}
		\|\mathbf u_{\theta_{J,n}}-\mathbf x\|_{\infty,Q}
		\leq G_L(\tau)(r_{J,n}+B_be_{C,n})\longrightarrow0.
	\end{equation*}
	
	Next, consider the extended-domain objective $\mathcal J_E$ of~\eqref{eq:method_surrogate_objective}, with coefficients fixed at $\widehat{\mathbf C}^{\mathrm{est}}_n$. For the extended-domain comparison network $\mathbf v_n$ approximating the true solution map,
	\begin{equation*}
		\|\partial_t\mathbf v_n-\mathbf f_{\widehat{\mathbf C}^{\mathrm{est}}_n}(\mathbf v_n,t)\|_{\infty,Q_{\mathrm{ext}}}\leq (1+L)a_{E,n}+B_be_{C,n}.
	\end{equation*}
	This follows by adding and subtracting the true field evaluated at $\mathbf v_n$. Evaluating the extended-domain objective at this comparison network and using the objective gap yields
	\begin{equation}\label{eq:app_method_extended_objective_bound}
		\begin{aligned}
			\mathcal J_E(\widehat\theta_n)
			&\leq\lambda_d(a_{E,n}+\eta_N)^2+\epsilon_{E,n}\\
			&\quad+2\lambda_p[(1+L)a_{E,n}+B_be_{C,n}]^2.
		\end{aligned}
	\end{equation}
	The factor of two reflects the two separately averaged residual losses on $\mathcal P_o$ and $\mathcal P_a$. The right-hand side tends to zero, so both empirical physics losses tend to zero. Their equally weighted mixture is precisely the empirical measure used in Lemma~\ref{lem:method_residual_sampling} for the extended domain. Consequently, $\delta_{r,n}\to0$. Finally,~\eqref{eq:method_trajectory_error}, $\delta_{0,n}=0$, and the coefficient-dependent field error give
	\begin{equation*}
		\|\widehat{\mathbf u}_n-\mathbf x\|_{\infty,Q_{\mathrm{ext}}}
		\leq G_L(H)(B_be_{C,n}+\delta_{r,n})\longrightarrow0.
	\end{equation*}
	This establishes all the stated conclusions. \hfill$\square$
	\bibliographystyle{elsarticle-num} 
	\bibliography{BB_ODE}
	
	%\begin{thebibliography}{99}
	%\end{thebibliography}
	
\end{document}